\documentclass[10pt,twocolumn,letterpaper]{article}

\usepackage[pagenumbers]{cvpr} %

\usepackage{cuted} %

\usepackage{currfile} %

\usepackage{caption} %

\usepackage{multirow}
\usepackage{colortbl}
\usepackage{arydshln}  %

\usepackage{bibunits}
\usepackage{placeins}
\usepackage{etoolbox}
\makeatletter
\patchcmd{\@startbibunit}{\endlinechar-1}{\endlinechar-1\makeatletter}{}{}
\patchcmd{\@finishstartedbibunit}{\endlinechar-1}{\endlinechar-1\makeatletter}{}{}
\makeatother

\definecolor{dgreen}{RGB}{0,150,0}
\definecolor{gray}{RGB}{127,127,127}
\definecolor{orange}{RGB}{255,120,0}
\definecolor{posgain}{RGB}{0,150,136}   %
\definecolor{negdrop}{RGB}{214,96,77}   %

\newif\ifdraft
\draftfalse  %

\ifdraft
  \newcommand{\JC}[1]{{\color{red}{\bf JC: #1}}}
  
  \newcommand{\TM}[1]{{\color{dgreen}{\bf [Tianming: #1]}}}
  
  \newcommand{\NB}[1]{{\color{green}{\bf NB: #1}}}
  
  \newcommand{\YH}[1]{{\color{blue}{\bf YH: #1}}}
  
  \newcommand{\LAM}[1]{{\color{magenta}{\bf [Lam: #1]}}}
  \newcommand{\Max}[1]{{\color{cyan}{\bf [Max: #1]}}}   
                  
\else
  \newcommand{\JC}[1]{}
  
  \newcommand{\NB}[1]{}
  
  \newcommand{\YH}[1]{}
  
  \newcommand{\LAM}[1]{}
  \newcommand{\Max}[1]{}
  
  \newcommand{\TM}[1]{}
  
\fi

\newcommand{\parag}[1]{\vspace{-3mm}\paragraph{#1}}

\newcommand{\method}{ULTRA\xspace}  %
\newcommand{\methodct}{ULTRA-CT\xspace}
\newcommand{\methodctr}{ULTRA-CT\textsuperscript{R}\xspace}
\newcommand{\methodbase}{ULTRA-Base\xspace}
\newcommand{\methodvlm}{ULTRA-VLM\xspace}

\newcommand{\cm}{\checkmark}                                       %
\newcommand{\xm}{\ensuremath{\times}}                               %

\newcommand{\ucsf}{UCSF} %

\usepackage{amsmath,amsfonts,bm}

\def\1{\bm{1}}

\DeclareMathAlphabet{\mathsfit}{\encodingdefault}{\sfdefault}{m}{sl}
\SetMathAlphabet{\mathsfit}{bold}{\encodingdefault}{\sfdefault}{bx}{n}

\definecolor{cvprblue}{rgb}{0.21,0.49,0.74}
\usepackage[pagebackref,breaklinks,colorlinks,allcolors=cvprblue]{hyperref}

\def\confName{CVPR}
\def\confYear{2027}

\title{ULTRA: A Unified Lifted Transformer\\for 3D CT Vision-Language Pretraining with 2D X-rays}

\author{
Yinghong Yu\textsuperscript{1,2} \quad Tianming Du\textsuperscript{1,2} \quad Simon Ging\textsuperscript{3} \quad Maximilian Henkel\textsuperscript{1,2} \quad Wenxuan Li\textsuperscript{4}\\
Lam Ngo\textsuperscript{1,2} \quad Pedro R. A. S. Bassi\textsuperscript{4} \quad Xinze Zhou\textsuperscript{4} \quad Wei Zhao\textsuperscript{5} \quad Jiazhen Pan\textsuperscript{6,7}\\
Zongwei Zhou\textsuperscript{4} \quad Behzad Bozorgtabar\textsuperscript{8} \quad Daniel Rueckert\textsuperscript{7,9} \quad Jiancheng Yang\textsuperscript{1,2,*}\\[3pt]
{\footnotesize \textsuperscript{1}ELLIS Institute Finland \quad \textsuperscript{2}Aalto University \quad \textsuperscript{3}Albert-Ludwigs-Universit\"at Freiburg \quad \textsuperscript{4}Johns Hopkins University \quad \textsuperscript{5}Central South University}\\
{\footnotesize \textsuperscript{6}Stanford University \quad \textsuperscript{7}Technical University of Munich \quad \textsuperscript{8}Aarhus University \quad \textsuperscript{9}Imperial College London}
}

\newif\ifwithsupp \withsupptrue %
\usepackage{capt-of}
\begin{document}
\maketitle
{\let\thefootnote\relax\footnotetext{\textsuperscript{*}Corresponding author: \texttt{jiancheng.yang@aalto.fi}}}%
\addtocontents{toc}{\protect\setcounter{tocdepth}{-1}}

\begin{abstract}

Medical vision-language models are limited by data, particularly for 3D CT: approximately 100K public CT-report pairs exist, compared with over 10$\times$ as many for chest X-rays. Since chest CT and X-ray reports largely describe the same findings, we aim to train on both modalities with as many shared parameters as possible. We introduce the Unified Lifted Transformer (ULTRA), which uses a single transformer to encode both 2D X-ray images and 3D CT volumes. ULTRA builds on PlaneCycle, a training-free lifting operator that cycles 2D attention over the three orthogonal planes. Using this operator, ULTRA encodes the full CT volume at high resolution at the computational cost of 2D attention. It is initialized from DINOv3 and shares weights across modalities, allowing X-ray reports to supervise CT representations without paired CT and X-ray images. The design is simple: one encoder trained in a single stage, without additional fusion modules or CT self-supervised pretraining. Trained on CT-RATE alone, ULTRA already surpasses prior models, and it scales with data: with more CT data and X-ray co-training, it exceeds the prior state of the art in text-to-image R@5 by 10.9 points. On 4 multinational external test sets, our models consistently lead in zero-shot retrieval and classification. ULTRA also transfers to CT report generation, outperforming most existing methods even with its image encoder frozen. These results support ULTRA as a simple, unified and scalable framework for CT vision-language pretraining. Code and model weights will be released.

\end{abstract}

\section{Introduction}
\label{sec:intro}

\begin{figure}[t]
\centering
\includegraphics[width=0.90\columnwidth]{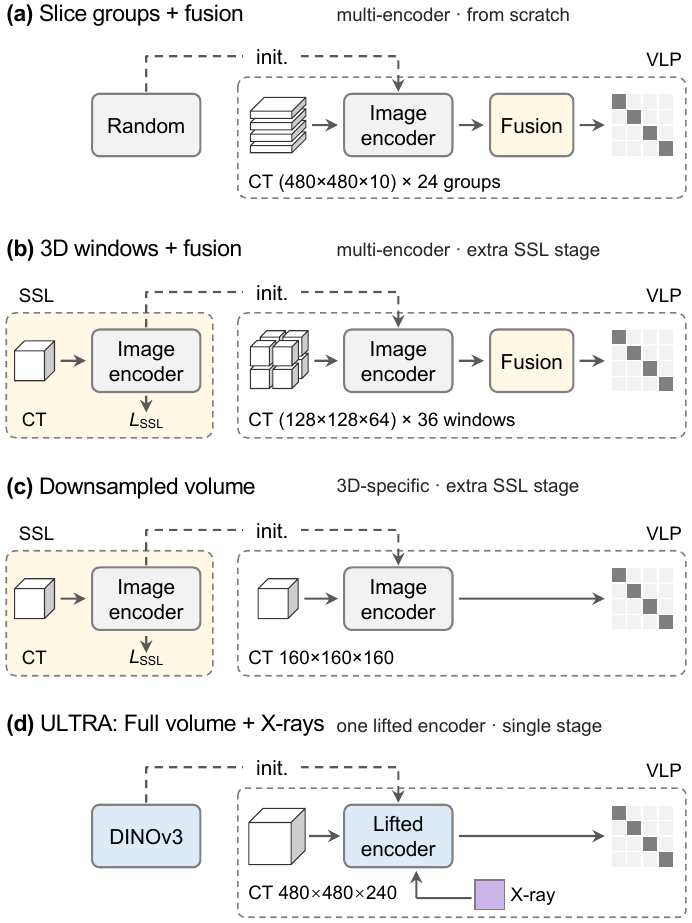}%
\caption{
\textbf{One Lifted Encoder for CT and X-rays.} Representative CT vision-language pretraining (VLP) designs: (a)~CT-CLIP~\cite{hamamci2026generalist} fuses separately encoded slice groups; (b)~SPECTRE~\cite{claessens2026scaling} adds a CT self-supervised learning (SSL) stage and fuses 3D window features; (c)~COLIPRI~\cite{wald2026comprehensive} adds an SSL stage and downsamples the volume. (d)~\method lifts DINOv3 to 3D and encodes the full CT volume at high resolution and X-rays (purple) with the same encoder in a single stage, without CT-X-ray pairing. Yellow: not needed by \mbox{\method}. Dashed arrows: initialization; matrices: image-report alignment (text encoders omitted).
}
\label{fig:teaser}
\end{figure}

Vision-language pretraining (VLP) aligns medical images with their reports. 
Reports accumulate naturally in clinical practice and provide rich supervision without additional manual annotation. Pretraining on these reports enables models to transfer to multiple downstream tasks.
While VLP has proven effective for chest X-rays~\cite{wang2026chexficient} and other 2D images~\cite{lu2024visual,ding2025multimodal}, extending it to 3D computed tomography (CT) faces three challenges: (1)~the scarcity of CT-report pairs, (2)~the high computational cost of large volumes, and (3)~the lack of strong 3D foundation models (FMs).

First, CT-report pairs are scarce. The largest public datasets~\cite{hamamci2026generalist,huang2023inspect,blankemeier2026merlin} together contain fewer than 100K pairs.
Second, self-attention, the core of most FMs, scales quadratically with the number of tokens, and a high-resolution chest CT yields tens of thousands of them. Existing models reduce the cost in two ways (\cref{tab:encoder_comparison}). Multi-encoder designs~\cite{claessens2026scaling,ging2026learning,hamamci2026generalist} encode slices (\cref{fig:teaser}a) or 3D windows (\cref{fig:teaser}b) separately and fuse their features with a second encoder, so different parts of the volume interact only through the fusion. Alternatively, 3D-specific designs~\cite{agrawal2025pillar0,khlaut2026jolia,wald2026comprehensive} attend over the whole volume but typically downsample it (\cref{fig:teaser}c), which may discard fine-grained detail~\cite{suprijadi2026resolution}. 
Third, 3D imaging lacks FMs as strong as 2D ones, so CT encoders are typically trained from scratch (\cref{fig:teaser}a) or undergo a costly CT self-supervision stage (\cref{fig:teaser}b, c) before report alignment~\cite{claessens2026scaling,li2026universal,wald2026comprehensive}.

Chest X-rays offer a far larger source of image-report pairs. CT exposes patients to more radiation and is ordered for specific clinical questions, whereas the chest X-ray is often the first imaging test~\cite{klein2019systematic,gefter2023commonly}. Public chest X-ray-report pairs already outnumber CT-report pairs by over 10$\times$~\cite{johnson2019mimic,chambon2024chexpert,zhang2025rexgradient,wang2026chexficient}. Both modalities image the chest, and their reports share many findings and a common vocabulary~\cite{he2024unified}, so X-ray reports can supervise CT.
Existing methods that link CT and X-rays, however, rely on X-rays rendered from CT volumes~\cite{xie2024unimissplus,you2025x2ctclip}, 2D slices selected from each CT volume~\cite{he2024unified}, or a pretrained X-ray teacher~\cite{cao2024bootstrapping}.

\begin{figure*}[t]
\centering
\includegraphics[width=0.9\textwidth]{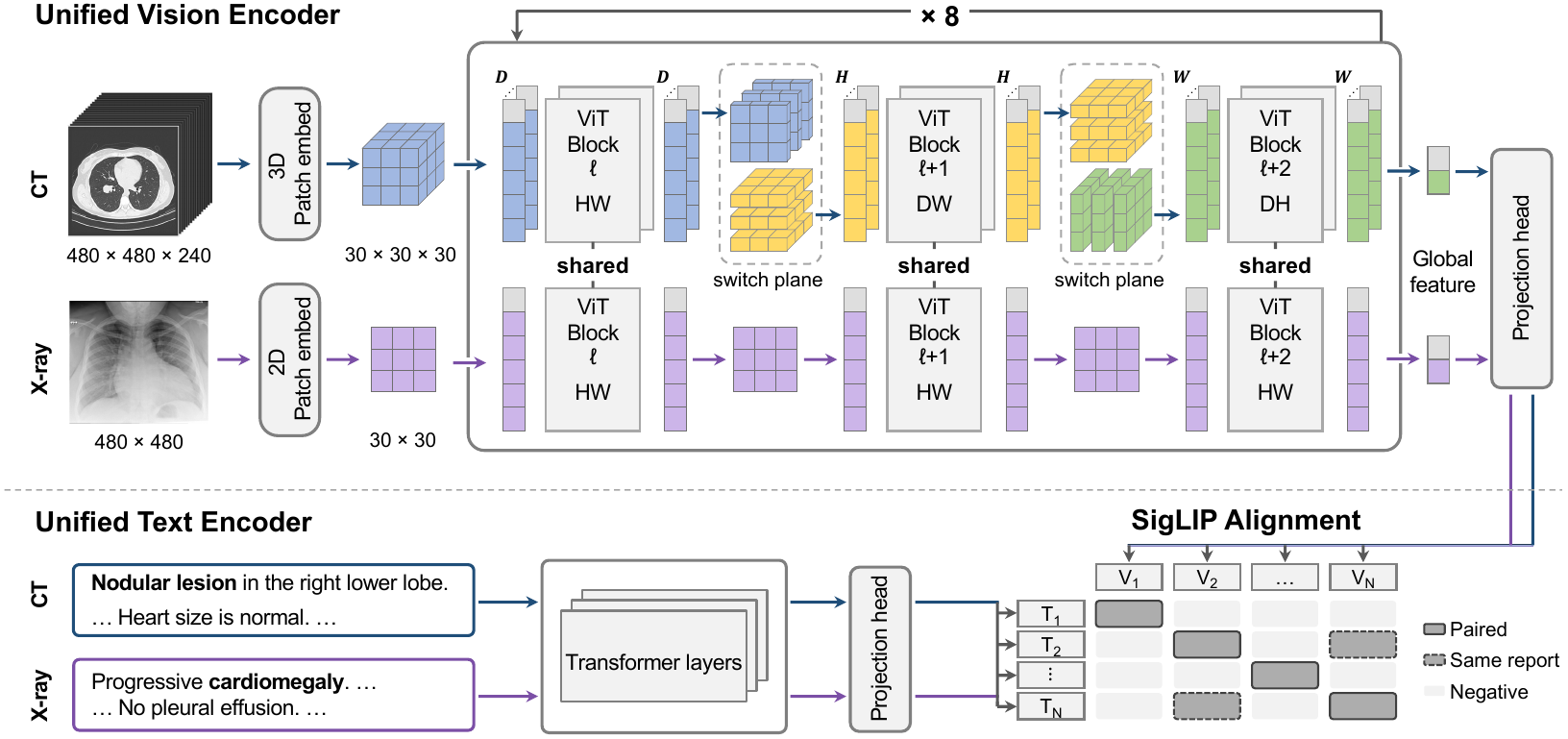}
\caption{\textbf{Pretraining Pipeline of \method.} A unified image tower lifted from DINOv3 ViT-L/16 encodes full CT volumes and 2D chest X-rays with shared transformer weights. For CT, blocks $\ell$, $\ell{+}1$ and $\ell{+}2$ attend within the HW, DW and DH planes for $\ell = 1, 4, \dots, 22$, as in PlaneCycle~\cite{yu2026planecycle}, so the plane cycle repeats eight times over the 24 blocks; X-rays stay in the HW plane. Gray top cells: the class token and four register tokens. A shared text tower encodes the reports of both modalities. The global feature of each image is aligned only with reports of its own modality by SigLIP, without CT-X-ray image pairing; identical reports count as additional positives (dashed cells). Abnormality prompts~\cite{ging2026learning}, applied to both CT and X-rays, are omitted for clarity.}

\label{fig:framework}
\end{figure*}

These challenges call for efficient reuse of 2D foundation models and more abundant image-report data.
We thus introduce the Unified Lifted Transformer (ULTRA), which uses PlaneCycle~\cite{yu2026planecycle} to lift DINOv3~\cite{simeoni2025dinov3} into a shared transformer with a 2D mode for X-rays and a 3D mode for CT (\cref{fig:framework}).
DINOv3 provides pretrained representations, while shared weights let X-ray reports supervise CT without paired CT and X-ray images.
For CT, the transformer cycles 2D attention across the three orthogonal planes to encode \emph{the full volume at high resolution} ($480\times480\times240$ voxels at $0.75\times0.75\times1.5$\,mm) at the computational cost of 2D attention.
The design is simple, with one image encoder and one training stage; unified across CT and X-rays; and scalable, improving with more CT and X-ray data.
Trained on CT-RATE alone, ULTRA already surpasses prior models, and more CT and X-ray data widen the lead.

\begin{table}[tb]
\centering
\caption{\textbf{CT Vision-Language Pretraining (VLP) Designs.} Details in \cref{tab:encoder_tokens}. 2D FM init.: image encoder initialized directly from public 2D FM weights. Training stages: stages up to and including VLP, as counted in each paper. Fusion encoder: an extra encoder fusing separately encoded CT regions. Encoder input: CT region encoded per pass ($\times n$: number of regions per volume in training; $N$: scan-dependent). \textsuperscript{\dag}Initialized from SPECTRE~\cite{claessens2026scaling}.}

\label{tab:encoder_comparison}
\footnotesize
\setlength{\tabcolsep}{3pt}
\begin{tabular}{@{}lcccr@{$\times$}c@{$\times$}l@{\,}l@{}}
\toprule
 & 2D FM & Training & Fusion & \multicolumn{4}{c@{}}{Encoder input} \\
Method & init. & stages & encoder & \multicolumn{4}{c@{}}{(voxels)} \\
\midrule
CT-CLIP~\cite{hamamci2026generalist} & \xm & 1 & \cm & 480 & 480 & 10 & ($\times$24) \\
Jolia~\cite{khlaut2026jolia} & \xm & 1 & \xm & 192 & 192 & 192 & \\
Pillar-0~\cite{agrawal2025pillar0} & \xm & 2 & \xm & 256 & 256 & 256 & \\
SPECTRE~\cite{claessens2026scaling} & \xm & 2 & \cm & 128 & 128 & 64 & ($\times$36) \\
RadFinder~\cite{ging2026learning} & \xm & 1\textsuperscript{\dag} & \cm & 128 & 128 & 32 & ($\times N$) \\
FlexiCT~\cite{li2026universal} & \xm & 3 & \xm & 160 & 160 & 160 & \\
COLIPRI~\cite{wald2026comprehensive} & \xm & 2 & \xm & 160 & 160 & 160 & \\
\midrule
\method{} (ours) & \cm & 1 & \xm & 480 & 480 & 240 & \\
\bottomrule
\end{tabular}
\end{table}

Our contributions are fourfold. 
(1)~\emph{A unified model, simple yet scalable:} ULTRA runs one pretrained transformer on the full CT volume at high resolution and is trained in a single stage jointly with X-rays, without fusion modules or CT self-supervised pretraining. 
(2)~\emph{X-rays as an additional data source for CT pretraining:} we bring X-ray-report pairs into CT pretraining and show that, with ULTRA, they improve CT retrieval without paired images or a teacher. 
(3)~\emph{Extensive evaluation:} 
ULTRA leads in CT-report retrieval on CT-RATE, and our models also lead in zero-shot evaluation on 4 external test sets from 4 countries. Even with its image encoder frozen, ULTRA outperforms most CT report generators.
(4)~\emph{Fully open:} ULTRA achieves state-of-the-art results with public data alone, and we will release code, weights and training recipes.

\section{Related Work}
\label{sec:related}
\begin{table*}[t]
\centering
\providecommand{\ci}[1]{{\tiny\,$\pm$#1}}
\newcommand{\cim}[1]{{\tiny\textcolor{black!55}{\,#1}}}%
\caption{\textbf{Internal Evaluation on CT-RATE} (1{,}564 scans, one reconstruction per scan). All models are evaluated by us; results over all 3{,}039 reconstructions are in \cref{tab:main_full}. T$\to$I / I$\to$T: text-to-image / image-to-text retrieval, Recall@K (\%); AUC: prompt classification, macro AUROC (\%), over 18 abnormalities. Small grey numbers: half-width of the 95\% confidence interval (bootstrap over patients, \cref{sec:suppl_metrics}). Preprint: first arXiv version (yy.mm; v2 for COLIPRI). Params: vision encoder incl.\ fusion, without projection head (M) / text encoder (B); see \cref{sec:suppl_abbrev}. Training data: \cm{} marks a dataset used, a number gives the CT volumes or X-ray images used, and a blank means not used. No reports: CT volumes without reports, used for CT self-supervision (NLST~\cite{nlst2011reduced} and other public datasets). \textsuperscript{\dag}Data used to train the SPECTRE initialization. \textsuperscript{\ddag}Pillar0-ChestCT checkpoint. The last block holds our models, trained on public data only: \methodct excludes the X-ray-report pairs, and superscript R restricts the CT data to CT-RATE (\cref{tab:abl_recipe}). Best in \textbf{bold}, best prior model \underline{underlined}.}
\label{tab:main}
\scriptsize
\setlength{\tabcolsep}{1.5pt}  %
\resizebox{\textwidth}{!}{%
\begin{tabular}{@{}l@{\hspace{2pt}}c@{\hspace{2pt}}c@{\hspace{2pt}}c@{\hspace{4pt}}c@{\hspace{4pt}}c@{\hspace{4pt}}c@{\hspace{4pt}}c@{\hspace{3pt}}c@{\hspace{1pt}}c@{\hspace{3pt}}c*{8}{c}@{}}
\toprule
 & & Params & \multicolumn{6}{c}{Public training data} & Private & \multicolumn{9}{c}{CT-RATE} \\
\cmidrule(lr){4-9}\cmidrule(lr){10-10}\cmidrule(lr){11-19}
 & & Vision / Text & \multicolumn{3}{c}{CT-report pairs} & \multicolumn{2}{c}{No reports} & X-ray- & CT- & \multicolumn{4}{c}{T$\to$I} & \multicolumn{4}{c}{I$\to$T} & \\
\cmidrule(lr){4-6}\cmidrule(lr){7-8}\cmidrule(lr){11-14}\cmidrule(lr){15-18}
Method & Preprint & (M / B) & CT-RATE & INSPECT & Merlin & NLST & Other & report & report & R@1 & R@5 & R@10 & R@50 & R@1 & R@5 & R@10 & R@50 & AUC \\
\midrule
CT-CLIP~\cite{hamamci2026generalist} & 24.03 & 30 / 0.11 & \cm &  &  &  &  &  &  & 1.47\cim{0.6} & 5.12\cim{1.2} & 9.08\cim{1.5} & 28.32\cim{2.4} & 0.83\cim{0.5} & 4.92\cim{1.1} & 8.12\cim{1.4} & 27.69\cim{2.3} & 72.77\cim{1.0} \\
Jolia-[CLS]~\cite{khlaut2026jolia} & 26.06 & 22 / 8 & \cm & \cm & \cm &  &  &  &  & 1.47\cim{0.6} & 4.86\cim{1.1} & 8.50\cim{1.5} & 21.80\cim{2.2} & 2.05\cim{0.7} & 6.52\cim{1.2} & 10.61\cim{1.6} & 27.88\cim{2.4} & 67.17\cim{1.3} \\
Pillar-0\textsuperscript{\ddag}~\cite{agrawal2025pillar0} & 25.11 & 80 / 8 &  &  &  &  &  &  & 86K & 5.95\cim{1.2} & 14.32\cim{1.9} & 19.57\cim{2.2} & 40.35\cim{2.7} & 9.21\cim{1.5} & 23.27\cim{2.2} & 30.50\cim{2.5} & 52.11\cim{2.7} & 74.56\cim{1.0} \\
SPECTRE~\cite{claessens2026scaling} & 25.11 & 397 / 0.6 & \cm & \cm & \cm & \cm & 11K &  &  & 5.69\cim{1.2} & 17.58\cim{1.9} & 24.87\cim{2.2} & 47.95\cim{2.6} & 4.86\cim{1.1} & 15.28\cim{1.8} & 23.91\cim{2.2} & 45.59\cim{2.5} & 54.34\cim{1.2} \\
RadFinder~\cite{ging2026learning} & 26.03 & 397 / 0.6 & \cm & \cm & \cm & \cm\textsuperscript{\dag} & 11K\textsuperscript{\dag} &  & 78K & 14.71\cim{1.8} & 31.65\cim{2.5} & 40.54\cim{2.7} & 63.75\cim{2.6} & 13.62\cim{1.8} & 30.63\cim{2.4} & 39.19\cim{2.6} & 63.36\cim{2.5} & \underline{83.61}\cim{0.8} \\
FlexiCT~\cite{li2026universal} & 26.05 & 144 / 0.6 & \cm & \cm & \cm & \cm & 37K &  &  & 18.80\cim{2.0} & 37.34\cim{2.6} & 46.74\cim{2.7} & 65.28\cim{2.5} & 17.84\cim{1.9} & 35.81\cim{2.4} & 44.44\cim{2.6} & 66.50\cim{2.5} & 80.20\cim{0.8} \\
COLIPRI~\cite{wald2026comprehensive} & 26.01\textsuperscript{v2} & 144 / 0.11 & \cm &  &  & \cm &  &  &  & \underline{24.74}\cim{2.1} & \underline{45.84}\cim{2.6} & \underline{55.50}\cim{2.6} & \underline{75.96}\cim{2.2} & \underline{22.19}\cim{2.1} & \underline{46.80}\cim{2.6} & \underline{55.18}\cim{2.6} & \underline{75.83}\cim{2.2} & 80.53\cim{0.8} \\
\midrule
\methodctr & - & 316 / 0.6 & \cm &  &  &  &  &  &  & 25.32\cim{2.2} & 49.81\cim{2.5} & 59.78\cim{2.5} & 80.43\cim{2.0} & 26.09\cim{2.2} & 48.66\cim{2.5} & 59.46\cim{2.6} & 79.73\cim{2.0} & 86.25\cim{0.7} \\
\methodct & - & 316 / 0.6 & \cm & \cm & \cm &  &  &  &  & 29.48\cim{2.2} & 52.81\cim{2.6} & 62.15\cim{2.5} & 81.97\cim{2.0} & 28.01\cim{2.2} & 51.15\cim{2.6} & 61.38\cim{2.6} & 81.78\cim{2.0} & 87.21\cim{0.7} \\
\method & - & 316 / 0.6 & \cm & \cm & \cm &  &  & 823K &  & \textbf{33.25}\cim{2.3} & \textbf{56.71}\cim{2.6} & \textbf{65.09}\cim{2.5} & \textbf{83.12}\cim{1.9} & \textbf{31.65}\cim{2.3} & \textbf{56.20}\cim{2.5} & \textbf{65.03}\cim{2.5} & \textbf{83.31}\cim{1.9} & \textbf{87.45}\cim{0.6} \\
\bottomrule
\end{tabular}}

\vspace{8pt}
\centering
\caption{\textbf{Zero-Shot Evaluation on the Four External Test Sets} (\cref{tab:eval_datasets}); RAD-ChestCT has no reports (classification only). RefCT and \ucsf{} in-house are evaluated by the institutions that hold them. Metrics and models as in \cref{tab:main}; the AUC on RAD-ChestCT is over 16 abnormalities. Grey: 95\% confidence intervals (public sets only). \textsuperscript{\S}On RefCT, RadFinder uses its public weights, trained without RefCT. Pillar-0 is not reported on \ucsf{} in-house, which is in-domain for it (pretrained on \ucsf{} data). \textsuperscript{\P}From the checkpoint trained with the 18 coarse prompts only (\cref{sec:suppl_design_ablations}). Best in \textbf{bold}, best prior model \underline{underlined}.}
\label{tab:external}
\scriptsize
\setlength{\tabcolsep}{1.5pt}
\resizebox{\textwidth}{!}{%
\begin{tabular}{lc*{7}{c}@{\hspace{6pt}}*{7}{c}@{\hspace{6pt}}*{7}{c}}
\toprule
 & \begin{tabular}{@{}c@{}}RAD-\\ChestCT\end{tabular} & \multicolumn{7}{c}{CancerVerse-Chest~\cite{li2026cancerverse}} & \multicolumn{7}{c}{RefCT~\cite{ging2026learning}} & \multicolumn{7}{c}{\ucsf{} in-house} \\
\cmidrule(lr){3-9}\cmidrule(lr){10-16}\cmidrule(lr){17-23}
 & \cite{draelos2021machine} & \multicolumn{3}{c}{T$\to$I} & \multicolumn{3}{c}{I$\to$T} & & \multicolumn{3}{c}{T$\to$I} & \multicolumn{3}{c}{I$\to$T} & & \multicolumn{3}{c}{T$\to$I} & \multicolumn{3}{c}{I$\to$T} & \\
\cmidrule(lr){3-5}\cmidrule(lr){6-8}\cmidrule(lr){10-12}\cmidrule(lr){13-15}\cmidrule(lr){17-19}\cmidrule(lr){20-22}
Method & AUC & R@5 & R@10 & R@50 & R@5 & R@10 & R@50 & AUC & R@5 & R@10 & R@50 & R@5 & R@10 & R@50 & AUC & R@5 & R@10 & R@50 & R@5 & R@10 & R@50 & AUC \\
\midrule
CT-CLIP~\cite{hamamci2026generalist} & 61.61\cim{0.7} & 1.42\cim{0.5} & 3.15\cim{0.7} & 11.05\cim{1.3} & 1.87\cim{0.6} & 3.06\cim{0.7} & 10.18\cim{1.3} & 59.39\cim{1.7} & 0.90 & 1.88 & 7.56 & 1.08 & 2.17 & 7.97 & 61.14 & 6.71 & 10.96 & 32.21 & 5.37 & 11.86 & 31.10 & 65.99 \\
Jolia-[CLS]~\cite{khlaut2026jolia} & 61.83\cim{0.7} & 1.60\cim{0.5} & 2.83\cim{0.7} & 10.32\cim{1.3} & 1.92\cim{0.6} & 3.01\cim{0.7} & 10.27\cim{1.3} & 61.98\cim{1.7} & 1.88 & 3.12 & 10.55 & 1.73 & 3.15 & 10.55 & 59.02 & 7.16 & 12.53 & 34.45 & 7.16 & 13.65 & 32.21 & 62.47 \\
Pillar-0~\cite{agrawal2025pillar0} & 65.65\cim{0.6} & 14.29\cim{1.5} & 20.55\cim{1.7} & 42.65\cim{2.1} & 17.81\cim{1.6} & 25.48\cim{1.8} & 47.72\cim{2.1} & 60.82\cim{1.8} & \underline{22.94} & \underline{30.76} & \underline{53.99} & \underline{26.55} & \underline{35.56} & \underline{59.51} & 63.84 & - & - & - & - & - & - & - \\
SPECTRE~\cite{claessens2026scaling} & 56.94\cim{0.6} & 7.03\cim{1.1} & 10.96\cim{1.3} & 28.58\cim{1.9} & 8.90\cim{1.2} & 13.01\cim{1.4} & 29.50\cim{1.9} & 58.97\cim{1.4} & 6.04 & 9.94 & 23.51 & 5.81 & 8.90 & 21.83 & 56.66 & 11.19 & 15.66 & 42.51 & 10.29 & 17.45 & 39.82 & 52.33 \\
RadFinder~\cite{ging2026learning} & \underline{76.24}\cim{0.6} & \underline{20.27}\cim{1.7} & \underline{27.90}\cim{1.9} & \underline{50.87}\cim{2.1} & \underline{19.95}\cim{1.6} & \underline{27.08}\cim{1.9} & \underline{50.18}\cim{2.1} & \underline{77.92}\cim{1.3} & 9.21\textsuperscript{\S} & 13.68\textsuperscript{\S} & 31.02\textsuperscript{\S} & 8.88\textsuperscript{\S} & 13.55\textsuperscript{\S} & 30.27\textsuperscript{\S} & 71.11\textsuperscript{\S} & 31.32 & 41.16 & 66.00 & \underline{33.56} & \underline{41.61} & 65.77 & \underline{80.66} \\
FlexiCT~\cite{li2026universal} & 75.71\cim{0.5} & 14.38\cim{1.5} & 20.00\cim{1.7} & 39.27\cim{2.0} & 14.25\cim{1.5} & 20.78\cim{1.7} & 38.68\cim{2.0} & 73.28\cim{1.4} & 15.72 & 21.68 & 40.70 & 17.24 & 23.82 & 45.34 & \underline{72.35} & \underline{32.89} & \underline{42.73} & 66.67 & 29.08 & 35.79 & 62.42 & 77.63 \\
COLIPRI~\cite{wald2026comprehensive} & 73.99\cim{0.6} & 11.74\cim{1.4} & 16.62\cim{1.6} & 36.76\cim{2.0} & 11.96\cim{1.3} & 16.99\cim{1.6} & 36.94\cim{2.0} & 67.84\cim{1.5} & 15.15 & 21.86 & 42.92 & 14.76 & 21.83 & 43.74 & 71.32 & 30.43 & 39.15 & \underline{68.01} & 30.43 & 38.70 & \underline{66.44} & 78.76 \\
\midrule
\methodctr & 78.22\cim{0.5} & 8.81\cim{1.2} & 14.43\cim{1.5} & 32.97\cim{2.0} & 9.54\cim{1.2} & 14.29\cim{1.5} & 34.34\cim{2.0} & 75.27\cim{1.2} & 10.22\textsuperscript{\P} & 15.54\textsuperscript{\P} & 34.89\textsuperscript{\P} & 9.83\textsuperscript{\P} & 14.89\textsuperscript{\P} & 34.35\textsuperscript{\P} & 74.56\textsuperscript{\P} & 22.60\textsuperscript{\P} & 31.54\textsuperscript{\P} & 59.28\textsuperscript{\P} & 25.28\textsuperscript{\P} & 35.35\textsuperscript{\P} & 60.18\textsuperscript{\P} & \textbf{82.24}\textsuperscript{\P} \\
\methodct & 79.47\cim{0.5} & 20.41\cim{1.7} & 26.76\cim{1.8} & 49.18\cim{2.1} & 21.64\cim{1.7} & 29.22\cim{1.9} & 53.11\cim{2.1} & \textbf{79.50}\cim{1.2} & 19.43 & 27.25 & 50.50 & 20.65 & 29.34 & 52.49 & 74.86 & 33.33 & 43.40 & 65.10 & 35.57 & 46.09 & 69.13 & 79.96 \\
\method & \textbf{79.81}\cim{0.5} & \textbf{23.01}\cim{1.8} & \textbf{31.55}\cim{1.9} & \textbf{53.93}\cim{2.1} & \textbf{23.74}\cim{1.8} & \textbf{31.78}\cim{1.9} & \textbf{55.39}\cim{2.1} & 78.16\cim{1.3} & \textbf{25.99} & \textbf{34.74} & \textbf{57.94} & \textbf{27.48} & \textbf{36.13} & \textbf{60.52} & \textbf{75.76} & \textbf{38.48} & \textbf{45.64} & \textbf{69.57} & \textbf{39.60} & \textbf{48.32} & \textbf{70.92} & 79.42 \\
\bottomrule
\end{tabular}}

\end{table*}

\paragraph{Visual Encoders for 3D Volumes.}
Existing CT encoders often use multiple training stages, fusion modules or 3D-specific architectures (\cref{tab:encoder_comparison}).
Some first pretrain on CT with self-supervision, at a high compute cost~\cite{claessens2026scaling,wald2026comprehensive,li2026universal}.
Others encode slice groups or windows separately and fuse their features~\cite{hamamci2026generalist,claessens2026scaling,ging2026learning}.
3D-specific architectures apply full 3D attention~\cite{wald2026comprehensive} or multi-scale attention~\cite{khlaut2026jolia,agrawal2025pillar0}, which forces a downsampled volume (\cref{tab:encoder_tokens}), and are rarely initialized from an FM; volumes reduced to about 2\,mm perform worse than higher-resolution inputs~\cite{suprijadi2026resolution}.

Avoiding these designs requires a 3D encoder obtained from a 2D model, which prior work does in several ways.
Inflation~\cite{carreira2017quo} and ACS convolutions~\cite{yang2021reinventing} lift CNN kernels and do not apply to ViT attention.
For ViTs, slice-wise encoding~\cite{li2025meddinov3,liu2025revisiting} attends within one slice at a time, whereas full 3D attention~\cite{arnab2021vivit} has a quadratic cost and must be retrained in 3D.
PlaneCycle~\cite{yu2026planecycle} cycles the unchanged 2D attention across the three orthogonal planes and reaches the full volume at the cost of 2D attention, without training.
PlaneCycle has been evaluated only on downstream tasks with small datasets of small cropped volumes~\cite{medmnistv2}; \method uses it for large-scale vision-language pretraining.

\parag{Vision-Language Pretraining.}
\label{sec:related_pretraining}

Vision-language pretraining learns transferable representations from paired images and text, as demonstrated by CLIP~\cite{radford2021learning} and its sigmoid variant SigLIP~\cite{zhai2023sigmoid}.
CT methods align the full volume globally with its report~\cite{hamamci2026generalist,wald2026comprehensive,li2026universal,claessens2026scaling,ging2026learning}.
Many add finer supervision through organ-level alignment~\cite{shui2025fvlm,blankemeier2026merlin,khlaut2026jolia}, disease labels~\cite{li2025mpsct,li2026greenrfm} or abnormality prompts that state whether a finding is present~\cite{wald2026comprehensive,ging2026learning}.

Co-training on chest X-rays and CT, or transfer between them, has also been explored.
Some methods turn X-rays into 3D pseudo-volumes for a 3D ViT~\cite{wu2025towards} or a video model~\cite{fora2026}, others reduce CT to 2D slices without 3D context across slices~\cite{jiang2025hulumed,jiang2025omnivmed}, and a transformer with a switchable 2D/3D patch embedding keeps both dimensions but is trained from scratch without text~\cite{xie2022unimiss}.
Several methods construct 2D-3D pairs: X-rays rendered from the CT volume~\cite{xie2024unimissplus,you2025x2ctclip}, the slices of a CT volume most relevant to its report, together with a self-distillation objective~\cite{he2024unified}, or the X-ray with the most similar report, used to distill a pretrained X-ray expert into the CT model~\cite{cao2024bootstrapping}.
\method instead encodes both modalities with one lifted 2D FM, without constructed pairs, self-distillation or a teacher.

\parag{Report Generation.}
\label{sec:related_report_generation}
CT report generators attach a text decoder, usually a large language model, to a 3D~\cite{hamamci2026generalist,myronenko2026nvreason,wang2026astra,hamamci2024ct2rep,hamamci2025better,harsy2026nnfoundation,shi2026uvlm,wang2024copilotcad} or slice-wise 2D~\cite{suprijadi2026resolution,fang2026unleashing} image encoder, with or without vision-language pretraining.
Many add finer supervision: abnormality lists~\cite{fang2026unleashing,liu2026mimicking,mayelasserre2026generating}, region grounding or prompts~\cite{chen2025reg2rg,tian2026diffvp}, retrieved reports~\cite{liang2026beyond} or reasoning traces~\cite{myronenko2026nvreason}, and some use reinforcement learning~\cite{liu2026mimicking,wang2026astra,myronenko2026nvreason}.
We use the pretrained \method encoder both frozen and fine-tuned with the language model.

\section{Method}
\label{sec:method}

\method has two parts, one for each of our contributions:
a unified lifted transformer that encodes 3D CT volumes and 2D X-rays with the same weights (\cref{sec:encoder}),
and single-stage vision-language pretraining in which X-ray-report pairs provide additional CT supervision (\cref{sec:pretraining}).
The pretrained image encoder then serves report generation (\cref{sec:method_report_generation}).
\Cref{fig:framework} gives an overview.

\subsection{Unified Lifted Transformer}
\label{sec:encoder}
\paragraph{Preliminary: PlaneCycle.}

PlaneCycle~\cite{yu2026planecycle} lifts a pretrained 2D ViT to 3D without modifying or retraining its weights.
A volume is represented as a $D\times H\times W$ grid of patch tokens.
Successive blocks apply the original 2D attention within $H\times W$, $D\times W$ and $D\times H$ planes, repeating this three-block cycle.
Attention stays within each plane, yet information reaches the entire volume after one cycle.
The token-wise MLP layers remain unchanged.

\parag{Lifting DINOv3.}

We lift DINOv3 ViT-L~\cite{simeoni2025dinov3} to 3D using PlaneCycle.
The pretrained weights remain frozen, while LoRA~\cite{hu2022lora} adapters in every attention and MLP layer adapt the model to CT.
CT pretraining therefore builds on DINOv3's representations rather than learning them from scratch.
We align the lifted model directly with reports, without additional CT self-supervised pretraining, unlike prior work that uses two CT self-supervised stages~\cite{li2026universal}.
The encoder processes the full volume at high resolution, without separately encoding and fusing slices or windows (\cref{sec:simple_design}). 
A $480\times480\times240$-voxel CT volume at $0.75\times0.75\times1.5$\,mm spacing is tokenized into a $30\times30\times30$ grid using a $16\times16\times8$-voxel 3D patch embedding.
Each token covers a $12\times12\times12$\,mm$^3$ cube.
Following I3D~\cite{carreira2017quo}, we initialize the 3D patch embedding by repeating DINOv3's 2D kernel along depth and dividing by the number of repetitions to preserve its output scale.

\parag{2D and 3D Modes.}
CT and X-rays share all 24 blocks and their LoRA weights but use separate, trainable patch embeddings and different attention layouts.
In 3D mode, a CT volume enters through the 3D patch embedding and follows the plane cycle eight times over the 24 blocks.
In 2D mode, an X-ray of $480\times480$ pixels enters through the original $16\times16$ patch embedding as $30\times30$ tokens, and every block applies full 2D attention, the original forward pass of DINOv3.
Because the weights are shared, X-ray reports also train the encoder that encodes CT (\cref{sec:pretraining}).

\subsection{CT Vision-Language Pretraining with X-rays}
\label{sec:pretraining}
\method uses X-ray-report pairs without constructing CT-X-ray pairs or distilling from a teacher.
In both modes, the image feature is formed by concatenating the mean [CLS] token with the mean patch token, then projected into a shared image-report embedding space for alignment.
CT and X-rays share the image encoder, the text encoder and the projection heads, so X-ray-report pairs update the same text encoder and embedding space as CT-report pairs (\cref{sec:suppl_pretraining}).

\label{sec:global_alignment}
Each modality $m\in\mathcal{M}=\{\text{CT}, \text{X-ray}\}$ is aligned with its own reports: a step draws one batch $\mathcal{B}_m$ per modality, and each image is contrasted only with the reports of its batch.
We use the SigLIP loss~\cite{zhai2023sigmoid}, which scores every image-report pair independently with the logit $\ell_{ij}=e^{\tau_m}\langle v_i, t_j\rangle + b_m$ of the $\ell_2$-normalized image and report embeddings $v_i$ and $t_j$, with a temperature $\tau_m$ and bias $b_m$ per modality.
Scoring pairs independently makes the loss less sensitive to the small batches of 3D volumes~\cite{zhai2023sigmoid} and suits many-to-many clinical image-report data~\cite{claessens2026scaling}.

\label{sec:fn_reduction}
SigLIP has one flaw for clinical data: with the paired report as the only positive, it pushes apart images whose reports are identical.
In CT-RATE~\cite{hamamci2026generalist}, the reconstructions of a scan share one report, and normal scans of different patients share template reports (\cref{tab:identical_pairs,tab:false_negatives}).
We therefore sample CT by scan and X-ray by study, drawing one reconstruction or view each time. For image $i$, the positive set $\mathcal{P}_i$ contains the indices of all matching reports in the batch, including those shared by reconstructions of the same scan, identical reports from different patients, and reports that become identical after augmentation:
{\small %
\begin{equation}
\begin{split}
\mathcal{L}^{m}_{\text{sig}} = -\tfrac{1}{|\mathcal{B}_m|}\textstyle\sum_{i\in\mathcal{B}_m}\big(&\textstyle\tfrac{1}{|\mathcal{P}_i|}\sum_{j\in\mathcal{P}_i}\log\sigma(\ell_{ij})\\
&+\textstyle\sum_{j\notin\mathcal{P}_i}\log\sigma(-\ell_{ij})\big),
\end{split}
\label{eq:siglip_dup}
\end{equation}}
where $\sigma$ is the logistic sigmoid, and averaging over $\mathcal{P}_i$ normalizes the positives of each image.

\label{sec:disease_prompts}
Even with the positives corrected, whole-report alignment supervises individual abnormalities only implicitly.
It also leaves a domain shift between long training reports and the short prompts used for classification.
We therefore supervise each abnormality explicitly with prompt sentences in the embedding space, as RadFinder~\cite{ging2026learning} does for CT, and extend this supervision to X-rays.
For each abnormality $k$, a positive and a negative prompt sentence (\eg ``Pleural effusion is present.'' and ``No pleural effusion is identified.'') are encoded by the text encoder.
The image is scored by the difference of their logits, and a weighted binary cross-entropy against the report label gives a loss $\mathcal{L}_g$ per group $g$: coarse classes or fine-grained RATE questions~\cite{agrawal2025pillar0}.

\label{sec:loss}
The alignment and prompt losses of both modalities are optimized together in one stage:
{\small
\begin{equation}
\mathcal{L} = \textstyle\sum_{m\in\mathcal{M}}\big(\mathcal{L}^{m}_{\text{sig}} + \sum_{g\in\mathcal{G}^{m}}\lambda_g\,\mathcal{L}_g\big),
\label{eq:total_loss}
\end{equation}}
where $\mathcal{G}^{m}$ is the set of abnormality groups of modality $m$ and $\lambda_g$ balances groups that label different numbers of samples (\cref{sec:suppl_pretraining}).
A new modality or dataset only adds terms.

\subsection{Report Generation}
\label{sec:method_report_generation}
To extend \method to CT report generation, we connect its pretrained image encoder to a large language model (LLM), Qwen3.5-9B~\cite{qwen2026qwen35}, through a visual connector, forming \methodvlm.
The connector normalizes the patch tokens of the full volume, concatenates each $2\times2\times2$ neighborhood and projects it with a two-layer MLP into the input space of the LLM, reducing the number of visual tokens eightfold, from 27{,}000 to 3{,}375.
The global image feature used for alignment, the mean [CLS] token concatenated with the mean patch token, passes through the same connector as one additional visual token placed first.
The visual tokens fill the image placeholder and keep their 3D positions in the multimodal RoPE~\cite{su2024roformer}.

We train the report generator in two stages using next-token cross-entropy on the target text only.
The first stage trains the connector with the image encoder and LLM frozen.
The second stage trains the connector and LLM LoRA adapters while keeping the image encoder frozen.
We also evaluate full fine-tuning of the image encoder and, additionally, the LLM. The base target is the report. In an alternative recipe, we prepend its positive abnormality labels for the reports that have official labels (\cref{sec:suppl_report_gen_setup}), so the model lists abnormalities before the report.
The generated list is removed before evaluation.
All variants use supervised fine-tuning only (\cref{tab:training_settings}).

\section{Experimental Setup}
\label{sec:experiments}
\label{sec:setup}
We evaluate ULTRA on CT-report retrieval and prompt classification, and its transfer to report generation.
\subsection{Training and Evaluation Datasets}
\label{sec:setup_pretraining}
\label{sec:training_data}
\label{sec:evaluation_sets}
\begin{table}[t]
\centering
\caption{\textbf{Training and Evaluation Data.} All CT is chest CT except Merlin (abdominal). Country: CH Switzerland, DE Germany, TR Turkey, US United States; the external test sets span 4 countries, 2 of them absent from training. Scans/Stud.: CT scans or X-ray studies; Vol./Img.: CT reconstructions or X-ray images; Contrast: contrast-enhanced share of CT scans; $K_{\text{coarse}}$\,/\,$K_{\text{fine}}$: coarse / fine-grained abnormality labels. \textsuperscript{\dag}Extracted from the reports by us (\cref{sec:suppl_labels,sec:suppl_eval_labels}). \textsuperscript{a}No reports. \textsuperscript{b}Private, evaluated by its holder. \textsuperscript{c}Our chest CT subset of the public CancerVerse (\cref{sec:suppl_datasets}).}
\label{tab:training_datasets}\label{tab:eval_datasets}
\scriptsize
\setlength{\tabcolsep}{2pt}
\begin{tabular}{@{}lccccc@{}}
\multicolumn{6}{c}{\textit{(a) Training data}} \\
\toprule
Dataset & Country & Scans/Stud. & Vol./Img. & Contrast & $K_{\text{coarse}}$\,/\,$K_{\text{fine}}$ \\
\midrule
\multicolumn{6}{@{}l}{\textit{CT-report pairs}} \\
CT-RATE~\cite{hamamci2026generalist} & TR & 24{,}128 & 47{,}146 & 0\% & 18\,/\,93\textsuperscript{\dag} \\
INSPECT~\cite{huang2023inspect} & US & 18{,}901 & 18{,}901 & 100\% & 18\textsuperscript{\dag}\,/\,93\textsuperscript{\dag} \\
Merlin~\cite{blankemeier2026merlin} & US & 15{,}306 & 15{,}306 & 94\% & -\,/\,120\textsuperscript{\dag} \\
\midrule
CT total & & 58{,}335 & 81{,}353 & 57\% &  \\
\midrule
\multicolumn{6}{@{}l}{\textit{Chest X-ray-report pairs}} \\
MIMIC-CXR~\cite{johnson2019mimic} & US & 222{,}745 & 368{,}939 & - & 14\,/\,49\textsuperscript{\dag} \\
CheXpert Plus~\cite{chambon2024chexpert} & US & 186{,}406 & 221{,}794 & - & 14\,/\,49\textsuperscript{\dag} \\
ReXGradient~\cite{zhang2025rexgradient} & US & 139{,}589 & 232{,}345 & - & 14\textsuperscript{\dag}\,/\,49\textsuperscript{\dag} \\
\midrule
X-ray total & & 548{,}740 & 823{,}078 &  &  \\
\bottomrule
\addlinespace[10pt]
\multicolumn{6}{c}{\textit{(b) Internal and external evaluation data}} \\
\toprule
Dataset & Country & Scans & Volumes & Contrast & $K_{\text{coarse}}$\,/\,$K_{\text{fine}}$ \\
\midrule
\multicolumn{6}{@{}l}{\textit{Internal evaluation}} \\
CT-RATE valid~\cite{hamamci2026generalist} & TR & 1{,}564 & 3{,}039 & 0\% & 18\,/\,93\textsuperscript{\dag} \\
\midrule
\multicolumn{6}{@{}l}{\textit{External evaluation}} \\
RAD-ChestCT\textsuperscript{a}~\cite{draelos2021machine} & US & 3{,}630 & 3{,}630 & 0\% & 16\,/\,- \\
RefCT test\textsuperscript{b}~\cite{ging2026learning} & DE & 3{,}875 & 3{,}875 & 71\% & 18\textsuperscript{\dag}\,/\,93\textsuperscript{\dag} \\
CancerVerse-Chest\textsuperscript{c}~\cite{li2026cancerverse} & CH, TR & 2{,}190 & 2{,}190 & 85\% & 18\textsuperscript{\dag}\,/\,- \\
\ucsf{} in-house\textsuperscript{b} & US & 447 & 447 & 69\% & 18\textsuperscript{\dag}\,/\,- \\
\bottomrule
\end{tabular}
\end{table}

We train on the train splits of three public CT-report and three chest X-ray-report datasets (\cref{tab:training_datasets}). The 58K CT scans come from CT-RATE~\cite{hamamci2026generalist}, INSPECT~\cite{huang2023inspect} and Merlin~\cite{blankemeier2026merlin}, which differ in body region and contrast phase; more than half are contrast-enhanced. The 823K X-ray images come from MIMIC-CXR~\cite{johnson2019mimic}, CheXpert Plus~\cite{chambon2024chexpert} and ReXGradient-160K~\cite{zhang2025rexgradient}. We use the Findings and Impression sections where a report has them (\cref{sec:suppl_datasets}). The abnormality prompts (\cref{sec:disease_prompts}) use coarse labels (18 CT-RATE abnormalities for CT, 14 CheXpert observations for X-rays) and fine-grained RATE questions~\cite{agrawal2025pillar0} (\cref{tab:training_datasets}; selection in \cref{sec:suppl_labels}; details in \cref{sec:suppl_datasets}).

CT-RATE has no test split, so, as in prior work, we select checkpoints on its 1{,}564 validation scans and report results there. Four external test sets, none used for training or model selection, test zero-shot transfer across hospitals, scanners, contrast phases, report languages and 4 countries, 2 of them absent from the training data (\cref{tab:eval_datasets}): the public RAD-ChestCT~\cite{draelos2021machine} (classification only), CancerVerse-Chest, our chest CT subset of the public CancerVerse~\cite{li2026cancerverse} (\cref{sec:suppl_datasets}), and the private RefCT~\cite{ging2026learning} and \ucsf{} in-house, which are evaluated by the institutions that hold them with our code, weights and metric script. 
The report generator is trained on the pretraining CT-report pairs and evaluated on the CT-RATE validation volumes.

\subsection{Metrics}
\label{sec:metrics}
\label{sec:setup_report_generation}
Text-to-image (T$\to$I) and image-to-text (I$\to$T) retrieval are measured by Recall@K, with only the paired item counted as positive.
Prompt classification uses macro AUROC following RadFinder~\cite{ging2026learning} (details in \cref{sec:suppl_metrics}).
To cover both prior CT-RATE protocols, we evaluate retrieval on one reconstruction per scan (1{,}564 volumes)~\cite{claessens2026scaling} and on all 3{,}039 reconstructions~\cite{hamamci2026generalist,ging2026learning}.
The main text uses 1{,}564 volumes; \cref{tab:main_full} reports all 3{,}039, with other reconstructions sharing the same report counted as negatives.

Generated reports are evaluated on all 3{,}039 validation volumes by macro clinical-efficacy (CE) precision, recall and F1 over 18 abnormalities using the official RadBERT labeler, plus BLEU-4 and ROUGE-L (\cref{sec:suppl_report_gen_setup}).

\subsection{Baselines}
\label{sec:baselines}

We compare with seven CT vision-language models with public weights (\cref{tab:encoder_comparison}): CT-CLIP~\cite{hamamci2026generalist}, SPECTRE~\cite{claessens2026scaling} and RadFinder~\cite{ging2026learning}, which fuse separately encoded regions; and Jolia~\cite{khlaut2026jolia}, Pillar-0~\cite{agrawal2025pillar0} (Pillar0-ChestCT), FlexiCT~\cite{li2026universal} and COLIPRI~\cite{wald2026comprehensive}, which encode downsampled volumes. Several baselines use multiple training stages~\cite{claessens2026scaling,agrawal2025pillar0,li2026universal,wald2026comprehensive}.
We use official baseline weights and code, check reproduction where the original protocol allows, and evaluate all models under a common protocol (\cref{sec:suppl_reproduction}).

For report generation, we re-run CT-CHAT~\cite{hamamci2026generalist}, Astra~\cite{wang2026astra} and NV-Reason-CT~\cite{myronenko2026nvreason} with official weights and code; the others cannot be run on the official CT-RATE validation set (\cref{sec:suppl_report_gen_setup}), so we list paper numbers.

\subsection{Implementation}
\label{sec:implementation}
\method is trained on the CT-report pairs of CT-RATE~\cite{hamamci2026generalist}, INSPECT~\cite{huang2023inspect} and Merlin~\cite{blankemeier2026merlin} and the 823K chest X-ray-report pairs, with abnormality prompts for both modalities; \methodct is the same model trained without the X-ray pairs, and \methodctr is \methodct trained on CT-RATE alone.
Our ablations (\cref{tab:xray_sharing,tab:abl_recipe}) start from \methodbase, \methodctr without abnormality prompts.

Each step uses 128 CT volumes and 512 X-rays, whose losses are summed (\cref{eq:total_loss}). We train with AdamW and a cosine schedule for up to 30 epochs on 128 AMD MI250X GCDs; all settings are in \cref{sec:suppl_pretraining} and \cref{tab:training_settings}.
The report generator's LLM is Qwen3.5-9B~\cite{qwen2026qwen35} (\cref{sec:method_report_generation}; settings in \cref{sec:suppl_report_gen_setup}).

\section{Results}
\label{sec:results}

\subsection{ULTRA Leads on CT-RATE}
\label{sec:main_results}

\textit{\method outperforms all evaluated prior models on CT-RATE, with a substantial margin in CT-report retrieval} (\cref{tab:main}).
On the 1{,}564 CT-RATE~\cite{hamamci2026generalist} validation scans, \method ranks first on every CT-report retrieval metric and in prompt classification.
Its text-to-image R@5 exceeds the strongest prior model~\cite{wald2026comprehensive} by 10.9 points.
This advantage extends to retrieval over all 3{,}039 reconstructions (\cref{tab:main_full}) and to image-to-image retrieval (\cref{tab:retrieval_v2v}).

\begin{table}[tb]
\centering
\caption{\textbf{X-ray Co-training with Shared Towers} (encoder and projection head): text-to-image Recall@K (\%). All runs start from \methodbase (\cref{tab:abl_recipe}) and, except None shared, add the X-ray-report pairs; w/o rows train that tower separately for each modality. Best in \textbf{bold}.}
\label{tab:xray_sharing}
\footnotesize
\setlength{\tabcolsep}{2.7pt}
\begin{tabular}{@{}lcccccc@{}}
\toprule
 & \multicolumn{3}{c}{CT-RATE} & \multicolumn{3}{c}{CancerVerse-Chest} \\
\cmidrule(lr){2-4}\cmidrule(lr){5-7}
 & R@1 & R@5 & R@10 & R@1 & R@5 & R@10 \\
\midrule
Both towers shared & \textbf{29.03} & \textbf{53.39} & \textbf{63.75} & \textbf{4.20} & \textbf{11.74} & \textbf{17.63} \\
w/o shared image tower & 26.60 & 51.47 & 61.70 & 3.06 & 8.77 & 14.66 \\
w/o shared text tower & 25.19 & 49.62 & 59.21 & 2.60 & 10.18 & 14.52 \\
None shared (\methodbase) & 24.55 & 48.40 & 59.14 & 2.74 & 8.22 & 13.47 \\
\bottomrule
\end{tabular}
\par\vspace{6pt}
\includegraphics[width=\linewidth]{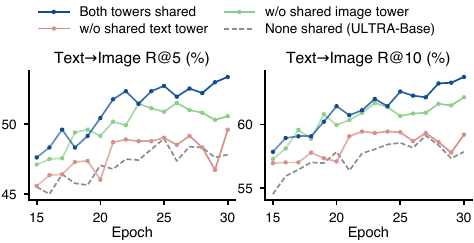}
\captionof{figure}{\textbf{Shared Towers over Training.} CT-RATE text-to-image R@5 and R@10 per epoch (epochs 15-30) for the runs of \cref{tab:xray_sharing}.}
\label{fig:xray_sharing_epochs}
\end{table}

\subsection{ULTRA Generalizes across External Datasets}
\label{sec:external_results}

\textit{\method ranks first on every reported retrieval metric of the three external sets with reports} (\cref{tab:external}).
All four external sets differ from the training data in hospital, scanner and report style (\cref{tab:eval_datasets}).
Our models also reach the highest classification AUROC on all four external sets: \method leads on RAD-ChestCT~\cite{draelos2021machine} and RefCT~\cite{ging2026learning}, while its CT-only variants lead on CancerVerse-Chest~\cite{li2026cancerverse} and \ucsf{} in-house (\cref{tab:external}; per-abnormality AUROC on RefCT in \cref{tab:refct_per_class_radbert,tab:refct_per_class_rate}).
\ucsf{} in-house also contains photon-counting CT, whose results are reported separately (\cref{tab:ucsf_pcct,sec:suppl_ucsf}).

\subsection{X-ray Co-training Benefits CT Pretraining}
\label{sec:xray_supervision}

\textit{Abundant 2D X-ray-report pairs strengthen 3D CT-report alignment} (\cref{tab:main,tab:external}).
Adding 823K X-ray-report pairs (\method versus \methodct) raises the text-to-image and image-to-text R@5 on CT-RATE~\cite{hamamci2026generalist} by 3.9 and 5.1 points, respectively.
The corresponding gains are 2.6 and 2.1 on CancerVerse-Chest~\cite{li2026cancerverse}, 6.6 and 6.8 on RefCT~\cite{ging2026learning}, and 5.2 and 4.0 on \ucsf{} in-house.
These gains require no patient-level CT-X-ray pairing.
Each training step adds 512 X-ray-report pairs to its 128 CT volumes, which increases the training time of \method by 55\% over \methodct; without abnormality prompts, the X-ray pairs alone add 31\% (\cref{tab:training_time}).

\textit{Both shared towers contribute to the retrieval gains from X-ray supervision} (\cref{tab:xray_sharing}).
Starting from \methodbase, we add the X-ray-report pairs and compare sharing both towers (encoder and projection head) with training either tower separately for CT and X-rays.
On both the internal and the external set, separating either tower lowers retrieval.
Separating the image tower lowers the text-to-image R@5 and R@10 by 1.9 and 2.1 points on CT-RATE, and by 3.0 and 3.0 on CancerVerse-Chest.
Separating the text tower lowers them by 3.8 and 4.5 points on CT-RATE, and by 1.6 and 3.1 on CancerVerse-Chest.
The advantage persists over training: sharing both towers yields the highest CT-RATE R@5 and R@10 at every epoch from 20 to 30 (\cref{fig:xray_sharing_epochs}).

\textit{With abnormality prompts, X-ray co-training improves classification for most CT abnormalities, including CT-specific findings} (\cref{tab:zs_per_class_final}).
Thirteen of the 18 CT-RATE abnormalities gain, including six of the seven CT-specific ones, which are absent from the X-ray labels and rarely stated in X-ray reports.
In contrast, lung nodule and emphysema, which look different on CT and X-ray, drop most.
Their CT and X-ray prompts name the same finding without stating the modality, so X-rays may bias these prompts.
A modality tag shrinks both drops (\cref{sec:suppl_zs_per_class}).

\subsection{Encoding and Training Design}
\label{sec:simple_design}

\textit{Trained in a single stage on CT-RATE alone, \methodctr outperforms all evaluated prior models on the CT-RATE validation set} (\cref{tab:main}).
On CT-RATE~\cite{hamamci2026generalist}, it reaches a text-to-image R@5 and R@10 of 49.8 (+4.0) and 59.8 (+4.3) over the strongest prior model~\cite{wald2026comprehensive}, and a macro AUROC of 86.3 (+2.6) over the best prior model in classification~\cite{ging2026learning}.
Several prior models additionally use other CT datasets, with or without reports, private paired data or a separate CT self-supervised stage (\cref{tab:encoder_comparison,tab:main}).
\methodctr uses only public CT-RATE pairs and one training stage.

\begin{table}[tb]
\centering
\caption{\textbf{Design Ablations} relative to \methodbase (first row), \mbox{\methodctr} without abnormality prompts; indented rows modify the row above. FN: false negative; Random init.: random weights instead of DINOv3; Full fine-tuning: updating all image encoder weights instead of LoRA. Metrics as in \cref{tab:main,tab:external}; all metrics and further ablations in \cref{tab:abl_full_ctrate}.}
\label{tab:abl_recipe}
\footnotesize
\setlength{\tabcolsep}{1.5pt}
\begin{tabular}{@{}l*{7}{c}@{}}
\toprule
 & \multicolumn{3}{c}{CT-RATE} & \begin{tabular}{@{}c@{}}RAD-\\ChestCT\end{tabular} & \multicolumn{3}{c}{CancerVerse-Chest} \\
\cmidrule(lr){2-4}\cmidrule(lr){5-5}\cmidrule(lr){6-8}
Change & R@5 & R@10 & AUC & AUC & R@5 & R@10 & AUC \\
\midrule
\methodbase & 48.40 & 59.14 & 73.03 & 65.90 & 8.22 & 13.47 & 66.62 \\
\midrule
\multicolumn{8}{@{}l}{\textit{Initialization}} \\
Random init. & 13.81 & 20.59 & 63.68 & 58.23 & 1.83 & 3.47 & 56.84 \\
\midrule
\multicolumn{8}{@{}l}{\textit{2D slices, full axial plane}} \\
Fusion transformer & 48.98 & 59.85 & 72.88 & 63.24 & 7.44 & 12.42 & 62.18 \\
Averaged, no fusion & 48.27 & 58.63 & 69.06 & 62.77 & 8.22 & 12.60 & 61.96 \\
\midrule
\multicolumn{8}{@{}l}{\textit{Split into windows, fused by a second transformer}} \\
2D slices & 42.65 & 54.35 & 69.38 & 63.38 & 8.58 & 12.97 & 63.18 \\
3D attention & 45.01 & 55.37 & 69.78 & 64.40 & 9.00 & 13.01 & 64.78 \\
PlaneCycle & 46.23 & 56.39 & 71.61 & 63.38 & 7.81 & 12.15 & 64.52 \\
\midrule
\multicolumn{8}{@{}l}{\textit{Training recipe, components removed or replaced}} \\
w/o FN reduction & 47.31 & 57.03 & 70.53 & 64.31 & 8.08 & 12.92 & 63.93 \\
Full fine-tuning & 46.29 & 57.54 & 72.68 & 64.98 & 6.62 & 10.96 & 66.68 \\
w/o report rewrites & 45.52 & 55.95 & 68.88 & 60.50 & 5.94 & 9.32 & 61.95 \\
\midrule
\multicolumn{8}{@{}l}{\textit{Abnormality prompts, added cumulatively}} \\
+ 18 coarse prompts & 49.49 & 59.59 & 85.91 & 77.11 & 7.76 & 13.01 & 74.83 \\
\quad + 93 fine prompts & 49.81 & 59.78 & 86.25 & 78.22 & 8.81 & 14.43 & 75.27 \\
\bottomrule
\end{tabular}
\end{table}
\begin{table}[tb]
\centering
\caption{\textbf{Report Generation on CT-RATE} as reported in the papers, and our evaluation of \methodvlm on all 3{,}039 validation volumes (last row; our ablation in \cref{tab:abl_report_generation}). This row fine-tunes the image encoder and the LLM; with the image encoder frozen, the CE-F1 is 53.5 (\cref{tab:abl_report_generation}). Evaluation protocols differ across rows. F: Findings; I: Impression; Region: region-level findings. n/r: not reported. CE-F1: macro by default; \textsuperscript{m}micro; \textsuperscript{u}not stated in the paper (macro or micro for CE-F1, n-gram order for BLEU). \textsuperscript{a}Additional test-time inputs or modified reference reports (\cref{sec:suppl_report_gen_setup}). \textsuperscript{b}Computed from the per-class F1.}
\label{tab:report_generation}
\footnotesize
\setlength{\tabcolsep}{2.5pt}
\resizebox{\columnwidth}{!}{%
\newcolumntype{H}{@{}>{\setbox0\hbox\bgroup}c<{\egroup}}
\begin{tabular}{@{}llllccHc@{}}
\toprule
Method & \shortstack{Post-\\training} & \shortstack{Eval.\\volumes} & \shortstack{Report\\format} & BLEU-4 & ROUGE-L & METEOR & CE-F1 \\
\midrule
CT2Rep~\cite{hamamci2024ct2rep} & - & n/r & F & 36.9 & 45.9 & 29.5 & 53.4 \\
CT-CHAT~\cite{hamamci2026generalist} & - & $\approx$3k & F+I & - & 33.4 & 21.7 & 18.4 \\
Mimicking Rad.\textsuperscript{a}~\cite{liu2026mimicking} & GRPO & 1{,}564 & F & 30.5 & 39.6 & 48.1 & 41.5\textsuperscript{u} \\
DiffVP\textsuperscript{a}~\cite{tian2026diffvp} & - & 1{,}564 & Region & 34.3 & 32.3 & 47.4 & 42.1\textsuperscript{m} \\
nnFoundation-ViT~\cite{harsy2026nnfoundation} & - & n/r & n/r & 31.7\textsuperscript{u} & - & - & 43.7\textsuperscript{u} \\
AbSteer~\cite{fang2026unleashing} & DPO & 3{,}039 & n/r & 23.6 & 40.5 & 44.1 & 47.7 \\
AdaRAG-CT~\cite{liang2026beyond} & - & 2{,}987 & F+I & 24.2 & 35.4 & 24.6 & 41.5\textsuperscript{b} \\
CLarGen~\cite{mayelasserre2026generating} & - & n/r & F+I & 20.8 & 29.8 & 33.5 & 48.6 \\
Astra\textsuperscript{a}~\cite{wang2026astra} & GRPO & 1{,}564 & F & 25.0 & 44.1 & 24.0 & 55.0\textsuperscript{m} \\
Res.\ Meets Red.~\cite{suprijadi2026resolution} & - & 1{,}564 & F & 20.3 & 28.0 & 23.5 & 49.5 \\
NV-Reason-CT~\cite{myronenko2026nvreason} & GRPO & 3{,}002 & F+I & 11.5 & 21.4 & 19.2 & 59.2 \\
\midrule
\methodvlm & - & 3{,}039 & F+I & 25.7 & 36.5 & 23.5 & 60.2 \\
\bottomrule
\end{tabular}}
\end{table}
\begin{table}[tb]
\centering
\caption{\textbf{Report Generation under Our Protocol} on all 3{,}039 CT-RATE validation volumes (one reconstruction per scan in \cref{tab:abl_report_generation_1564}). Lower block: each row builds on the row above (\cref{sec:suppl_report_gen_setup}). CE: macro clinical-efficacy precision, recall and F1 (\%). \textsuperscript{\dag}Trained on normalized reports, which lowers its BLEU-4 and ROUGE-L against the original reports (\cref{sec:suppl_report_gen_setup}). Best in \textbf{bold}, second best \underline{underlined}.}
\label{tab:abl_report_generation}
\footnotesize
\setlength{\tabcolsep}{3pt}
\resizebox{\columnwidth}{!}{%
\newcolumntype{H}{@{}>{\setbox0\hbox\bgroup}c<{\egroup}}
\begin{tabular}{@{}llccccHc@{}}
\toprule
 & & \multicolumn{3}{c}{CE} & & & \\
\cmidrule(lr){3-5}
Method & \shortstack{Post-\\training} & Precision & Recall & F1 & BLEU-4 & METEOR & ROUGE-L \\
\midrule
\multicolumn{8}{l}{\textit{Evaluated by us}} \\
CT-CHAT~\cite{hamamci2026generalist} & - & 38.8 & 14.2 & 16.7 & 21.4 & 19.8 & 34.9 \\
Astra\textsuperscript{\dag}~\cite{wang2026astra} & GRPO & 57.8 & 44.7 & 48.7 & 4.1 & 10.2 & 14.7 \\
NV-Reason-CT~\cite{myronenko2026nvreason} & GRPO & \textbf{67.4} & 59.3 & \textbf{62.7} & 12.4 & 16.9 & 22.0 \\
\midrule
\multicolumn{8}{l}{\textit{\methodvlm, supervised fine-tuning}} \\
Frozen image encoder & - & 57.0 & 50.6 & 53.5 & 23.2 & 22.5 & 34.2 \\
+ Abnormality list & - & 58.6 & 60.5 & 59.1 & 25.1 & 22.9 & 35.6 \\
+ Encoder fine-tuning & - & 58.3 & \underline{60.7} & 59.1 & \textbf{26.1} & \textbf{23.5} & \textbf{36.8} \\
+ Full LLM fine-tuning & - & \underline{59.0} & \textbf{62.1} & \underline{60.2} & \underline{25.7} & \textbf{23.5} & \underline{36.5} \\
\bottomrule
\end{tabular}}
\end{table}
\textit{Initializing the encoder from a 2D foundation model substantially improves retrieval, without requiring a separate CT self-supervised stage} (\cref{tab:abl_recipe}).
Our ablations start from \methodbase.
With random initialization and full fine-tuning instead of DINOv3, the text-to-image R@10 falls from 59.1 to 20.6.
A CT self-supervised stage before alignment, which prior methods add to bridge the domain gap~\cite{claessens2026scaling,wald2026comprehensive,li2026universal}, did not help in an earlier window-based recipe (\cref{tab:ct_ssl_early}).

\textit{Full-volume encoding yields the strongest classification among the evaluated designs, without fusion} (\cref{tab:abl_recipe}).
Encoding $160\times160\times80$-voxel windows independently and then fusing their features~\cite{claessens2026scaling} lowers CT-RATE retrieval and the AUROC on all three datasets across all evaluated window encoders.
With PlaneCycle used in both designs, full-volume encoding improves every reported retrieval and classification metric.
Encoding axial slices independently and then fusing~\cite{hamamci2026generalist} or averaging their features preserves comparable CT-RATE retrieval but lowers the AUROC, particularly on the external datasets.
Full-volume encoding has a per-step cost comparable to that of the split designs (2.45\,s against 2.14-2.47\,s), whereas full 3D attention takes 13.44\,s (\cref{tab:training_cost_step}).

\textit{The recipe further improves both tasks} (\cref{tab:abl_recipe}).
Without false-negative reduction, the AUROC of \methodbase drops on all three sets and its retrieval on both sets with reports.
Visual LoRA outperforms full fine-tuning, and the report augmentation improves both retrieval and classification.
Coarse and fine-grained abnormality prompts further improve classification on all three sets, with smaller gains in retrieval.
Further ablations with all metrics are in \cref{tab:abl_full_ctrate}.

\subsection{ULTRA Transfers to Report Generation}
\label{sec:report_generation}

Report generation tests whether the pretrained representations of \method transfer to a downstream task, with the image encoder connected to an LLM.
\Cref{tab:report_generation} places \methodvlm among published CT report generators, using their paper-reported results.
\Cref{tab:abl_report_generation} re-evaluates three of them under one protocol and ablates \methodvlm.

\textit{With its image encoder frozen, \methodvlm achieves a higher recall than all evaluated baselines by generating abnormalities before the report} (\cref{tab:abl_report_generation}).
With only the connector and the LLM LoRA trained, it reaches a macro recall of 60.5 and a macro CE-F1 of 59.1.
Without the abnormality list, the CE-F1 is 53.5, already above most baselines.

\textit{Further fine-tuning improves recall} (\cref{tab:abl_report_generation}).
The final model, which fine-tunes the image encoder and the LLM, reaches a macro recall of 62.1 and exceeds all evaluated baselines in recall, BLEU-4 and ROUGE-L.
Its macro CE-F1 of 60.2 is within 2.5 points of the strongest prior generator~\cite{myronenko2026nvreason}, which additionally uses reasoning traces and GRPO post-training.
The ranking is the same on the 1{,}564 volumes (\cref{tab:abl_report_generation_1564,tab:report_generation_1564}).
\Cref{fig:report_examples} compares example reports of \methodvlm and NV-Reason-CT~\cite{myronenko2026nvreason} with the reference reports.
\Cref{sec:suppl_readout} examines how much abnormality information in the frozen image features is reflected in the generated reports.

\subsection{Further Analysis}
\label{sec:insights}
\label{sec:ablation}

\textit{CT-RATE-only pretraining yields weak retrieval on external datasets dominated by contrast-enhanced scans} (Tabs.~\labelcref{tab:external} and~\labelcref{tab:eval_datasets}).
\methodctr outperforms every prior model on CT-RATE (\cref{tab:main}) and RAD-ChestCT~\cite{draelos2021machine}, but falls far behind in retrieval on the three external sets with reports.
Adding the mostly contrast-enhanced INSPECT~\cite{huang2023inspect} and Merlin~\cite{blankemeier2026merlin} pairs (\methodct) modestly improves CT-RATE retrieval but substantially improves retrieval on these sets.

\textit{Without abnormality supervision, prompt classification deteriorates during training and further with X-ray co-training, while linear-probe performance on the image embeddings remains stable} (\cref{tab:linear_probe,fig:auroc_drop_epochs,fig:linear_probe_epochs}).
We observe this in \methodbase, with a further decline when CT and X-rays share both towers.
The stable linear probe indicates that abnormality information remains accessible in the image embeddings.
Reports also remain aligned with images, but the short prompts become less effective at identifying abnormalities in the reports (\cref{sec:suppl_probe}).
Adding abnormality prompt supervision prevents this decline.

\section{Conclusion}
\label{sec:conclusion}
ULTRA offers a simple, unified design for full-volume CT vision-language pretraining, with gains from X-ray co-training and effective transfer to report generation.
Starting from a 2D foundation model, it trains in one stage without CT self-supervised pretraining or fusion modules.
Its strong external performance motivates exploring this design for other 3D modalities.

Despite these results, evaluation remains limited to chest CT, and global image-report supervision may limit small-lesion sensitivity and localization.
Future work will extend ULTRA to more datasets and 3D modalities, and explore lesion localization and visually grounded reasoning.

\section*{Acknowledgments}
This study was supported by ELLIS Institute Finland and School of Electrical Engineering, Aalto University.
We acknowledge CSC -- IT Center for Science, Finland, for providing access to LUMI, owned by the EuroHPC Joint Undertaking and hosted by CSC Finland in collaboration with the LUMI consortium. We also acknowledge the computational resources provided by Aalto Science-IT through the Triton cluster.

\section*{LLM Usage Statement}

LLMs were used as research components and as writing and coding tools. As research components, as described in the paper: Qwen2.5-32B-Instruct generates the report rewrites used for augmentation (\cref{sec:suppl_rewrite}); Qwen3-30B-A3B answers the RATE questions that give the fine-grained abnormality labels (\cref{sec:suppl_labels}); Qwen3-Embedding-0.6B is the text encoder; and Qwen3.5-9B is the LLM of the report generator.

As tools, an LLM-based coding agent (Claude, Anthropic) was used interactively by the authors to draft and edit text in all sections of the paper and the supplementary material, to format tables and edit figure layouts, and to write scripts for data processing, evaluation and result aggregation.
The authors directed each change, reviewed and revised all text, checked every reported number against the experiment outputs, and verified every reference against its published source.
The research questions, method, experiments and conclusions are the authors' own, and the authors take full responsibility for the content.

{
    \small
    \bibliographystyle{ieeenat_fullname}
    \bibliography{hintbib/string,hintbib/reference}
}

\ifwithsupp
\clearpage
\setcounter{page}{1}
\hypersetup{pageanchor=false}
\makeatletter\setlength{\@fptop}{0pt}\setlength{\@dblfptop}{0pt}\makeatother
\maketitlesupplementary
\appendix
\setcounter{table}{0}\renewcommand{\thetable}{S\arabic{table}}
\setcounter{figure}{0}\renewcommand{\thefigure}{S\arabic{figure}}
\renewcommand{\topfraction}{0.9}\renewcommand{\bottomfraction}{0.8}\renewcommand{\textfraction}{0.05}\renewcommand{\floatpagefraction}{0.85}
\renewcommand{\dbltopfraction}{0.9}\renewcommand{\dblfloatpagefraction}{0.85}
\setcounter{topnumber}{4}\setcounter{bottomnumber}{2}\setcounter{totalnumber}{6}\setcounter{dbltopnumber}{3}
\addtocontents{toc}{\protect\setcounter{tocdepth}{2}}
{\makeatletter\renewcommand*\l@section{\@dottedtocline{1}{0em}{1.6em}}\renewcommand*\l@subsection{\@dottedtocline{2}{1.6em}{2.3em}}\makeatother\small\tableofcontents}

\begin{bibunit}[ieeenat_fullname]
\makeatletter
\def\hyper@natlinkstart#1{\hyper@linkstart{cite}{citeS.#1}\def\hyper@nat@current{#1}}
\def\hyper@natlinkbreak#1#2{\hyper@linkend#1\hyper@linkstart{cite}{citeS.#2}}
\def\hyper@natanchorstart#1{\Hy@raisedlink{\hyper@anchorstart{citeS.#1}}}
\makeatother

\section{Datasets and Abnormality Labels}
\label{sec:suppl_datasets}
\subsection{Training Data}
The CT-report pairs come from three sources that differ in body region and contrast phase.

\noindent\textbf{CT-RATE}~\cite{hamamci2026generalist} contains non-contrast chest CT from Istanbul Medipol University (2015-2023), with reports translated from Turkish into English and checked by bilingual medical students; a scan has several reconstructions, and we use 47{,}146 volumes of 24{,}128 scans (three volumes without slice spacing are dropped) and sample one reconstruction per scan in each epoch.

\noindent\textbf{INSPECT}~\cite{huang2023inspect} contains CT pulmonary angiography from Stanford (2000-2021), released with the Impression only; we use one volume per study and remove 44 studies with truncated, duplicate or corrupted volumes, leaving 18{,}901 studies.

\noindent\textbf{Merlin}~\cite{blankemeier2026merlin} contains abdominal CT from Stanford (2012-2018); its release stores each full report in one field, which we split into Findings and Impression, removing section headers and administrative sentences, and after removing duplicate, conflicting and empty reports 15{,}306 studies remain.

CT-RATE is non-contrast, %
INSPECT is contrast-enhanced by design, and over 90\% of the Merlin scans are contrast-enhanced (mostly portal venous phase).
Across the three datasets, more than half of the CT training scans are therefore contrast-enhanced (\cref{tab:training_datasets}).
The three sources are shuffled together, so every CT batch mixes them in proportion to their size (41\% CT-RATE, 32\% INSPECT, 26\% Merlin).

The chest X-ray-report pairs come from three sources, of which we use all views (frontal and lateral) of the studies that have a report.

\noindent\textbf{MIMIC-CXR}~\cite{johnson2019mimic} (JPG version) comes from the emergency department of Beth Israel Deaconess Medical Center, Boston (2011-2016), with 368{,}939 images of 222{,}745 studies.

\noindent\textbf{CheXpert Plus}~\cite{chambon2024chexpert} comes from Stanford, with reports parsed into sections; almost every report has an Impression but only a quarter have Findings (221{,}794 images of 186{,}406 studies).

\noindent\textbf{ReXGradient-160K}~\cite{zhang2025rexgradient} comes from three US health systems (79 sites); we keep the 232{,}345 chest radiographs (CR, DX and DR frames of the chest) of 139{,}589 studies and drop other frames.

The abnormality prompts (\cref{sec:disease_prompts}) are supervised by labels at two levels of detail: they use as coarse abnormalities the 18 CT-RATE~\cite{hamamci2026generalist} abnormalities of the RadBERT~\cite{yan2022radbert} classifier~\cite{hamamci2026generalist} for chest CT and the 14 CheXpert observations of the CheXpert and CheXbert labelers~\cite{irvin2019chexpert,smit2020combining} for X-ray, %
and as fine-grained abnormalities, following the RATE protocol~\cite{agrawal2025pillar0}, all 93 chest CT questions, and 120 of its 226 abdominal CT and 49 of its 52 X-ray questions (\cref{tab:training_datasets}; selection and extraction in \cref{sec:suppl_labels}).

\subsection{Evaluation Data}
\noindent\textbf{CT-RATE}~\cite{hamamci2026generalist} has no test split, so its validation set is the internal evaluation set: 3{,}039 reconstructions of 1{,}564 scans, evaluated against the original reports.

External set statistics are in \cref{tab:eval_datasets}, and the abnormality labels used for classification in \cref{sec:suppl_eval_labels}.
No checkpoint, prompt or preprocessing choice of ours is made on any external set. All models are evaluated zero-shot with fixed weights, official preprocessing and one metric script.
Two of the external sets are public and two are private; the private sets are evaluated by the institutions that hold them with our code, weights and metric script.

\noindent\textbf{RAD-ChestCT}~\cite{draelos2021machine} (3{,}630 scans) is released with abnormality labels but without reports, so only classification is evaluated.
It covers 16 of the 18 CT-RATE classes: it has no label for mosaic attenuation, and arterial wall and coronary artery calcification share one calcification label (\cref{sec:suppl_eval_labels}).

\noindent\textbf{CancerVerse-Chest}~\cite{li2026cancerverse} is a chest CT subset that we select from the public CancerVerse dataset~\cite{li2026cancerverse} (JHU BodyMaps, v3.5.1, 24{,}422 CT volumes of cancer patients; never used for training). We keep volumes with standard chest coverage, as in CT-RATE~\cite{hamamci2026generalist} (from TotalSegmentator~\cite{wasserthal2023totalsegmentator} vertebrae: top at C5-C7, bottom at T12-L3, no brain or pelvis; 2{,}457 volumes), whose report describes the chest (218 removed), one reconstruction per exam (28 removed) and axial reconstructions only (21 coronal or sagittal reformats removed). This gives 2{,}190 exams; %
85\% are contrast-enhanced, and about 70\% of the reports have only an Impression. Its reports describe whole examinations, so sentences about structures outside the image are removed by LLM sentence labeling without rewriting.

\noindent\textbf{RefCT}~\cite{ging2026learning} is the in-house chest CT test set of RadFinder~\cite{ging2026learning}: 3{,}875 chest-only studies in LAS orientation from 2{,}640 patients, 71\% contrast-enhanced.
RefCT was collected during routine clinical practice at a single hospital.
Each study uses the single largest axial series and a report containing detailed findings and a summary impression.
Reports are anonymized and translated from German to English, and the data are split by patient.

\noindent\textbf{\ucsf{} in-house} is a private chest CT test set collected at \ucsf{} and evaluated by the institution that holds it, without changes: 447 studies with their reports, 69\% contrast-enhanced, one axial series per study, the same for all models. Its photon-counting CT subset is analyzed in \cref{sec:suppl_ucsf}.
\textit{Scans.} 155 studies are dedicated chest CT, 135 of them photon-counting CT. The other 292 are abdominal (107), abdomen-pelvis (61) or abdomen-pelvis PET/CT (44) scans, or have no exam description (80).
These 292 scans are cropped to the lungs plus 20\,mm above the apex and 30\,mm below the bases, and the lung apex lies inside every image.
308 studies are contrast-enhanced, 123 unenhanced and 16 undetermined, judged from the exam description for the dedicated chest CT and from the median attenuation in the aorta for the cropped scans (above 120\,HU enhanced, below 70\,HU unenhanced). The slice spacing is at most 1.5\,mm in 252 studies, 1.5-3\,mm in 44 and above 3\,mm (up to 10\,mm) in 151.
\textit{Reports.} The report text is copied unchanged, without an LLM, after splitting each report at its own section headers.
For the dedicated chest CT, Findings and Impressions are the whole FINDINGS and IMPRESSION sections. For the abdominal and PET/CT reports, only the chest part is kept: the chest region or the chest sub-sections (\eg LUNGS in structured PET/CT reports), otherwise the chest sentences, and only the chest items of the impression.
115 studies, 110 of them cropped scans, have no impression and are evaluated with the findings alone.

\subsection{Prompt-Loss Labels}
\label{sec:suppl_labels}
The prompt loss uses coarse abnormality labels from report labelers and fine-grained labels, obtained by answering the yes/no questions of the RATE protocol of Pillar-0~\cite{agrawal2025pillar0} with Qwen3-30B-A3B~\cite{yang2025qwen3}.
$K_{\text{coarse}}$ and $K_{\text{fine}}$ are the numbers of labels kept at each level.
Each sample is supervised only by the groups of its own dataset and anatomical region, since findings outside the field of view cannot be labeled absent; missing labels are masked, not treated as negative.
Each finding has three pairs of a positive and a negative statement, taken from RadFinder~\cite{ging2026learning} for CT and written in the same style for X-rays; one pair is drawn at random for each sample and step.

For CT, CT-RATE~\cite{hamamci2026generalist} releases 18 coarse abnormality labels extracted with a RadBERT~\cite{yan2022radbert} classifier, and we run the same classifier on INSPECT~\cite{huang2023inspect}.
Both datasets use all 93 chest CT questions.
The abdominal Merlin~\cite{blankemeier2026merlin} has fine-grained labels only: of its 226 abdominal CT questions, 123 have at least 50 positive training reports and hold 98.6\% of all positive answers.
We keep these, since rarer questions give an almost purely negative signal, and remove three duplicates, leaving 120.

For chest X-rays, the 14 coarse CheXpert observations are released for MIMIC-CXR~\cite{johnson2019mimic} by the CheXpert labeler~\cite{irvin2019chexpert} and for CheXpert Plus~\cite{chambon2024chexpert} by CheXbert~\cite{smit2020combining}, and we run CheXbert on ReXGradient~\cite{zhang2025rexgradient}.
Uncertain and unmentioned observations are masked.
Of the 52 chest X-ray questions, we drop two about patient history and the lung-lesion question, whose answers conflict with the CheXpert label, leaving 49.

\subsection{Abnormality Labels of the Evaluation Sets}
\label{sec:suppl_eval_labels}
CT-RATE~\cite{hamamci2026generalist} releases official labels of 18 abnormalities, extracted from the reports with a RadBERT~\cite{yan2022radbert} classifier.
CancerVerse-Chest~\cite{li2026cancerverse}, RefCT~\cite{ging2026learning} and \ucsf{} in-house have no official abnormality labels, so we apply the same classifier to their reports; for RefCT and \ucsf{} in-house, this is done by the institutions that hold them.

For RAD-ChestCT~\cite{draelos2021machine}, we follow the label processing of CT-CLIP~\cite{hamamci2026generalist}, which leaves 16 of the 18 classes: mosaic attenuation has no label, and arterial wall and coronary artery calcification share one calcification label, for which the higher of the two predicted scores is taken.

We also check how the results depend on the labeler, with RATE-mapped labels: Qwen3-30B-A3B~\cite{yang2025qwen3} answers the 93 yes/no chest questions of the RATE protocol of Pillar-0~\cite{agrawal2025pillar0} for each report, and the answers are mapped to the 18 classes with the question-to-class mapping of RadFinder (results on RefCT in \cref{sec:suppl_refct}).

\FloatBarrier
\section{Model Variants, Pretraining Settings and Training Cost}
\label{sec:suppl_model_training}

\subsection{Model Variants and Parameter Counts}
\label{sec:suppl_abbrev}
\noindent\textbf{Models.} Jolia-[CLS] is Jolia~\cite{khlaut2026jolia} with its global [CLS] embedding only, and Pillar-0~\cite{agrawal2025pillar0} is its chest CT checkpoint, Pillar0-ChestCT (\cref{sec:suppl_reproduction}).

\noindent\textbf{Parameters.} The Params column of \cref{tab:main} counts, for every model, the image encoder in its released weights, without the image projection head and without the text encoder. \Cref{tab:params} lists the encoder, the image projection head and their sum.

\begin{table}[tb]
\centering
\caption{\textbf{Image Encoder Parameters} (M), counted from the released weights. Encoder: the value in the Params column of \cref{tab:main}; Head: image projection head.}
\label{tab:params}
\footnotesize
\setlength{\tabcolsep}{6pt}
\begin{tabular}{@{}lccc@{}}
\toprule
 & Encoder & Head & Encoder + head \\
\midrule
CT-CLIP & 30.1 & 151.0 & 181.1 \\
Jolia & 21.8 & - & 21.8 \\
Pillar-0 & 80.4 & - & 80.4 \\
SPECTRE & 396.9 & 9.3 & 406.2 \\
RadFinder & 397.0 & 9.3 & 406.3 \\
FlexiCT & 144.0 & 1.8 & 145.8 \\
COLIPRI & 144.1 & 3.0 & 147.1 \\
\method & 315.8 & 9.1 & 324.9 \\
\bottomrule
\end{tabular}
\end{table}

\noindent The parts of each model are as follows.
\begin{itemize}
\item \textit{CT-CLIP.} The encoder is the CT-ViT module, which includes its codebook (4.2M) and a pixel decoder (2.3M). The head is one linear layer from the 294{,}912 flattened token dimensions to 512 (151.0M).
\item \textit{Jolia.} The released checkpoint holds 27.1M: the image encoder (21.8M), two text projection heads (4.7M) and an organ query module (0.6M). It has no image projection head.
\item \textit{Pillar-0.} The released checkpoint holds 94.1M: the image encoder (80.4M) and a text projection head (13.8M). It has no image projection head.
\item \textit{SPECTRE and RadFinder.} The encoder consists of the local ViT (338M) and the fusion encoder (58-60M).
\item \textit{FlexiCT.} The encoder holds 16 blocks of 9.0M each and a 0.4M patch embedding.
\item \textit{COLIPRI.} The encoder is the backbone (144.1M); the head consists of a projector (0.7M) followed by an attention pooler (2.4M), which outputs the global embedding.
\item \textit{\method.} The encoder holds the DINOv3 backbone (303.2M), the LoRA adapters (6.3M) and the 3D patch embedding (6.3M). The LoRA adapters are additive low-rank updates of linear layers, so they can be merged into the backbone weights after training, which leaves 309.5M.
\end{itemize}
The text encoder sizes are those stated for each text model, not recounted here, and exclude the text projection heads (at most 13.8M).

\subsection{Pretraining Settings}
\label{sec:suppl_pretraining}
\Cref{tab:training_settings} summarizes the training settings of pretraining and report generation.
\begin{table*}[tb]
\centering
\caption{\textbf{Training Settings} of \method pretraining and of the two stages of report generation (\methodvlm). Stage 2 lists the frozen-encoder recipe; the two fine-tuning variants of \cref{tab:abl_report_generation} are described in \cref{sec:suppl_report_gen_setup}. Each MI250X GPU has two graphics compute dies (GCDs), so 64 MI250X are 128 GCDs. LR: learning rate.}
\label{tab:training_settings}
\scriptsize
\setlength{\tabcolsep}{5pt}
\renewcommand{\arraystretch}{1.1}
\begin{tabular}{@{}p{0.16\textwidth}p{0.27\textwidth}@{\hspace{0.04\textwidth}}p{0.20\textwidth}p{0.27\textwidth}@{}}
\toprule
 & Vision-language pretraining & \multicolumn{2}{@{}l}{Report generation} \\
\cmidrule{3-4}
 & & Stage 1 & Stage 2 \\
\midrule
Global batch & 128 CT volumes + 512 X-rays & 128 volumes & 128 volumes \\
Epochs & 30 & 1 & 10 \\
Steps & 13{,}650 & 630 & 6{,}300 \\
Trained & Image encoder: LoRA\newline Patch embeddings\newline Text encoder: LoRA\newline Projection heads; SigLIP $\tau_m$, $b_m$ & Connector & Connector and LLM LoRA \\
LoRA rank, $\alpha$ & Image encoder: 16, 32\newline Text encoder: 16, 64 & - & LLM: 16, 32 \\
Optimizer & AdamW ($\beta_1{=}0.9$, $\beta_2{=}0.95$) & AdamW ($\beta_1{=}0.9$, $\beta_2{=}0.999$) & AdamW ($\beta_1{=}0.9$, $\beta_2{=}0.999$) \\
Weight decay & 0.01 & 0.01 & 0.01 \\
Gradient clipping & 1.0 & 1.0 & 1.0 \\
Peak LR & $5{\times}10^{-5}$\newline Visual LoRA: $5{\times}10^{-4}$\newline Patch embeddings: $10^{-5}$, layer-wise decay 0.9 & $10^{-4}$ & Connector: $5{\times}10^{-5}$\newline LLM LoRA: $10^{-4}$ \\
LR schedule & Cosine to $10^{-6}$, set for 50 epochs\newline Training stopped after epoch 30 & Cosine, 1 epoch & Cosine, set for 10 epochs \\
Warm-up & 5 epochs (image encoder frozen) & 3\% of steps & 3\% of steps \\
Hardware & 64 MI250X & 32 MI250X & 32 MI250X \\
\bottomrule
\end{tabular}
\end{table*}

\paragraph{Input Preprocessing.}
CT volumes are clipped to $[-1000, 1000]$\,HU, scaled to $[0,1]$ and resampled to $0.75\times0.75\times1.5$\,mm.
During training, they are center-cropped or padded to $512\times512\times320$ voxels and then randomly cropped to $480\times480\times240$ voxels (a 360\,mm cube).
At evaluation, they are center-cropped directly to $480\times480\times240$ voxels.
The same preprocessing is used for the abdominal Merlin~\cite{blankemeier2026merlin} scans.
X-rays are resized to 480 pixels on the short side and center-cropped to $480\times480$.

\parag{Sampling and Training Schedule.}
An epoch is defined on the CT data: it is one pass over the 58K CT training scans (455 steps), with one volume sampled per scan (\cref{tab:training_datasets}).
In the same 455 steps the model sees 233K X-ray images, one per study, or 42\% of the X-ray studies.
During training, CT reports are augmented with LLM rewrites and section dropout, and X-ray reports with section dropout only (\cref{sec:suppl_rewrite}); evaluation always uses the original reports.
During the five warm-up epochs, the image encoder is frozen and only the text-encoder LoRA, the projection heads and the SigLIP temperatures and biases are trained.
From epoch 6, the visual LoRA and the patch embeddings are trained as well, starting directly at their peak learning rates and following the same cosine decay (\cref{tab:training_settings}).
The cosine schedule is set for 50 epochs, but training stops after epoch 30.

\parag{Text Encoder and Projection Heads.}
The text encoder, Qwen3-Embedding-0.6B~\cite{zhang2025qwen3embedding}, encodes both reports and abnormality-prompt sentences and uses the hidden state of the last token as the text feature.
It is adapted with LoRA~\cite{hu2022lora} on its attention projections (\cref{tab:training_settings}).
DINO-style heads~\cite{caron2021emerging}, each an MLP followed by a weight-normalized linear layer, project image and text features into a shared 512-dimensional space.
CT and X-rays share the text encoder and both heads.

\parag{SigLIP Implementation.}
The loss is defined in \cref{eq:siglip_dup} and reduces to the standard SigLIP loss~\cite{zhai2023sigmoid} when $\mathcal{P}_i=\{i\}$.
The embeddings $v_i$ and $t_j$ are $\ell_2$-normalized, so $\langle v_i, t_j\rangle\in[-1,1]$ is their cosine similarity.
The temperature $\tau_m$ and bias $b_m$ are initialized with the SigLIP defaults~\cite{zhai2023sigmoid}.
For each modality, the global batch is spread over GPUs; each GPU keeps its images and gathers the text embeddings of all GPUs, so each image meets all reports of the global batch.

\parag{False-Negative Reduction.}
In CT-RATE~\cite{hamamci2026generalist}, a scan has on average two reconstructions (up to 11), all sharing one report.
Identical reports also occur across patients: one template report is shared by 120 patients.
Among the training scans whose report is identical to that of another patient, 91\% have none of the 18 abnormalities.
\Cref{tab:false_negatives} counts the false negatives per batch when every reconstruction is sampled and only the paired report is positive; \cref{tab:identical_pairs} counts them in the whole training set.

Doubling the batch from 128 to 256 volumes roughly quadruples the false negatives (\cref{tab:false_negatives}).
Dropping report sections adds more, as identical Impressions are about 11 times as common as identical full reports (\cref{tab:identical_pairs}).
\Cref{tab:false_negatives} illustrates this effect with a simulation that drops the Findings section of 30\% of the reports, as SPECTRE~\cite{claessens2026scaling} does; the section dropout used in training is described in \cref{sec:suppl_rewrite}.
About 80\% of the false negatives occur across scans and the rest within a scan (\cref{tab:identical_pairs}).

\method removes both kinds: sampling one reconstruction per scan removes the false negatives within a scan, and treating identical reports as positives removes those across scans, leaving none (\cref{tab:false_negatives}).
Formally, the positives of image $i$ in \cref{eq:siglip_dup} are
\begin{equation}
\mathcal{P}_i = \{\, j\in\mathcal{B}_m : j=i \ \text{or}\ q_j=q_i \ \text{or}\ \tilde{q}_j=\tilde{q}_i \,\},
\label{eq:positive_set}
\end{equation}
where $q_i$ is the original report of sample $i$ and $\tilde{q}_i$ the text fed to the text encoder after augmentation.
Each sample carries two 64-bit hashes, one per text, which are gathered across GPUs with the text embeddings; matching hashes mark identical texts.
The median step time is 3.11\,s with the hashing and 3.06\,s without.

\begin{table}[tb]
\centering
\caption{\textbf{False Negatives per Batch} on CT-RATE: image-report pairs whose reports are identical but are treated as negatives (10{,}000 simulated batches), counted as ordered $(i,j)$ entries of the logit matrix, so that two volumes with the same report give two false negatives. Findings dropout 30\%: the setting of SPECTRE~\cite{claessens2026scaling}, not the dropout used in our training (\cref{sec:suppl_rewrite}).}
\label{tab:false_negatives}
\footnotesize
\begin{tabular}{llc}
\toprule
Batch & Sampling & False negatives per batch \\
\midrule
\multirow{2}{*}{128} & Every reconstruction & 1.78 \\
 & \quad + findings dropout 30\% & 2.34 \\
\midrule
\multirow{2}{*}{256} & Every reconstruction & 7.04 \\
 & \quad + findings dropout 30\% & 9.44 \\
\midrule
Any & \method & 0 \\
\bottomrule
\end{tabular}

\vspace{1em}
\caption{\textbf{False Negatives in the CT-RATE Training Set}, counted on the reports of all 47{,}149 released training volumes. The three volumes that training drops for missing slice spacing (\cref{sec:suppl_datasets}) have reports and are counted here. Impressions given as ``Not given.'' are treated as missing.}
\label{tab:identical_pairs}
\begin{tabular}{lr}
\toprule
Training scans & 24{,}128 \\
Training volumes $N$ & 47{,}149 \\
Non-matching image-report pairs $N(N-1)$ & $2.22\times10^{9}$ \\
\quad false negatives & 241{,}092 \\
\qquad within a scan & 49{,}442 \\
\qquad across scans & 191{,}650 \\
Share of false negatives & $1.08\times10^{-4}$ \\
\midrule
\multicolumn{2}{@{}l}{\textit{Two training scans with identical text}} \\
\quad full report & $9.2\times10^{-5}$ \\
\quad Impression only & $1.05\times10^{-3}$ \\
\bottomrule
\end{tabular}
\end{table}

\parag{Prompt Loss.}
For a sample $i$ of the batch and an abnormality $k$ of group $g$ (a set of coarse classes or fine-grained questions, \cref{sec:disease_prompts}), let $y_{ik}\in\{0,1\}$ indicate whether the report of the sample states the abnormality as present, and let $t_{ik}^{+}$ and $t_{ik}^{-}$ be the embeddings of the positive and negative prompts of the abnormality.
Following RadFinder~\cite{ging2026learning}, the image is scored by the difference of their logits,
\begin{equation}
s_{ik} = e^{\tau_m}\big(\langle v_i, t_{ik}^{+}\rangle - \langle v_i, t_{ik}^{-}\rangle\big),
\label{eq:prompt_logit}
\end{equation}
where $m$ is the modality of sample $i$ and $e^{\tau_m}$ is the logit scale of \cref{eq:siglip_dup}.
For group $g$, a weighted binary cross-entropy is averaged over the labeled (sample, abnormality) pairs $\mathcal{V}_g$ of the batch:
\begin{equation}
\mathcal{L}_{g} = \tfrac{1}{|\mathcal{V}_g|}\sum_{(i,k)\in\mathcal{V}_g}\mathrm{BCE}_{ik},
\label{eq:prompt_loss}
\end{equation}
\begin{equation}
\mathrm{BCE}_{ik} = -w_k\,y_{ik}\log\sigma(s_{ik}) -(1-y_{ik})\log\big(1-\sigma(s_{ik})\big),
\label{eq:bce}
\end{equation}
where $w_k=\min(N_k^{-}/N_k^{+},\,20)$, with $N_k^{-}$ and $N_k^{+}$ the numbers of negative and positive training labels of abnormality $k$.

\parag{Group Weights.}
As \cref{eq:prompt_loss} averages each group separately, a sample weighs more in a group that labels fewer samples.
The abdominal Merlin~\cite{blankemeier2026merlin} group labels about a third as many samples as each chest CT group, so we set $\lambda_g=0.35$ for it and $\lambda_g=1$ for all other groups (\cref{eq:total_loss}).

\subsection{Report Rewriting}
\label{sec:suppl_rewrite}
\begin{table}[tb]
\centering
\caption{\textbf{LLM Rewrites for Report Augmentation} in the CT-only recipe (details in \cref{sec:suppl_rewrite}). Errors: share of rewritten sections with a substantive clinical error; Overlap: word overlap with the original Findings (F) and Impressions (I), lower = more rewritten; Length: Findings length relative to the original; $\Delta$R@10: change in CT-RATE text-to-image R@10 against the Qwen2.5 rewrites (46.04).}
\label{tab:rewrite_llms}
\footnotesize
\setlength{\tabcolsep}{3.2pt}
\begin{tabular}{@{}lcccrr@{}}
\toprule
 & & \multicolumn{2}{c}{Overlap} & & \\
\cmidrule(lr){3-4}
Rewriting LLM & Errors & F & I & Length & $\Delta$R@10 \\
\midrule
Qwen2.5-32B (used) & 57\% & 0.36 & 0.44 & 0.73 & - \\
Qwen3.8-27B & 36\% & 0.38 & 0.50 & - & $-$0.51 \\
GPT-6 (Luna, corrected by Sol) & 9\% & 0.50 & 0.60 & 0.89 & - \\
Mix of Qwen2.5-32B and GPT-6 & - & - & - & - & $+$0.75 \\
\bottomrule
\end{tabular}
\end{table}

This subsection describes the report rewriting used in training and compares rewriting LLMs: more accurate rewrites do not necessarily improve retrieval, and the comparison suggests that variation in phrasing also contributes to the benefit of the augmentation (\cref{tab:rewrite_llms}).

\parag{Report Augmentation.}
During training, each section of a CT report is replaced by one of two LLM rewrites with probability 0.5.
When a report has both Findings and Impressions, one of the two sections, chosen at random, is dropped with probability 0.5.
X-ray reports use the same section dropout without rewrites, as rewriting them gave no clear gain in an earlier experiment.
Evaluation always uses the original reports.
The rewrites are generated once, offline, by Qwen2.5-32B-Instruct~\cite{qwen2024qwen25} (temperature 0.7), followed by light rule-based cleaning.
Each section is rewritten twice with the prompts of the SPECTRE code~\cite{claessens2026scaling}, whose Findings prompt asks for a shorter summary.

\parag{Comparison of Rewriting Models.}
We also tried newer LLMs (\cref{tab:rewrite_llms}): Qwen3.8-27B with the same prompt, and GPT-6 with a conservative prompt, where GPT-6 Luna rewrites and GPT-6 Sol checks and corrects.
The errors are judged by GPT-6 Sol on the same 25 reports (100 rewritten sections); for GPT-6, they are the errors of the Luna rewrites before Sol's correction.
The change in R@10 is over all 3{,}039 reconstructions, as a mean over epochs 10-30.
In this recipe, we did not train on the GPT-6 rewrites alone, so their row has no $\Delta$R@10.
We trained on them only in the mix with the Qwen2.5 rewrites, where each training sample draws its rewrite from one of the two sets at random.
Qwen3.8 makes fewer substantive errors than Qwen2.5 but keeps the Impressions closer to the original; GPT-6 makes far fewer still, but stays much closer to the original wording and length.

The Qwen3.8 rewrites lower retrieval despite fewer errors, whereas mixing the Qwen2.5 and GPT-6 rewrites improves it.
The mix raises the number of rewrites per section from two to four, so its gain is consistent with more varied phrasing.
As this gain is small, the final model keeps the Qwen2.5 rewrites only.

\subsection{Training Cost}
\label{sec:suppl_cost}
\begin{table}[tb]
\centering
\caption{\textbf{Per-Step Cost} of the encodings in \cref{tab:abl_recipe} for one $480{\times}480{\times}240$ CT volume with the DINOv3 ViT-L encoder. Seq.\ len.: tokens per attention operation. FLOPs: floating-point operations ($\times10^{12}$) of the forward pass of the 24 transformer blocks, in total (All) and for the attention operations alone (Attn.), excluding the patch embedding layer and the fusion transformer. Time: forward and backward time of one step (s) of the image side, without the text encoder. Peak memory is similar in all rows (54.5-57.5\,GiB, no activation checkpointing). Full 3D attention was timed but not trained.}
\label{tab:training_cost_step}
\footnotesize
\setlength{\tabcolsep}{9pt}
\begin{tabular}{@{}lrrrr@{}}
\toprule
Encoding & Seq.\ len. & \multicolumn{2}{c}{FLOPs} & Time \\
\cmidrule(lr){3-4}
 & & All & Attn. & \\
\midrule
\methodbase & 905 & 18.8 & 2.4 & 2.45 \\
\midrule
\multicolumn{5}{@{}l}{\textit{2D slices, full axial plane}} \\
Fusion transformer & 905 & 18.8 & 2.4 & 2.42 \\
Averaged, no fusion & 905 & 18.8 & 2.4 & 2.47 \\
\midrule
\multicolumn{5}{@{}l}{\textit{Split into windows, fused by a second transformer}} \\
2D slices & 105 & 17.4 & 0.3 & 2.14 \\
3D attention & 1{,}005 & 19.1 & 2.7 & 2.39 \\
PlaneCycle & 105 & 17.4 & 0.3 & 2.14 \\
\midrule
\multicolumn{5}{@{}l}{\textit{Full volume, timing only (not trained)}} \\
Full 3D attention & 27{,}005 & 88.0 & 71.7 & 13.44 \\
\bottomrule
\end{tabular}
\end{table}

\begin{table}[tb]
\centering
\caption{\textbf{Training Schedule and Compute} as reported by each method (ep.: epochs; it.: iterations; -: not reported). Stages: as in \cref{tab:encoder_comparison}. Pre-VLP: training of the image encoder before VLP (none: no such stage; SSL: CT self-supervised learning). MI250X: AMD GPU with two graphics compute dies (GCDs); we train on 128 GCDs. Hardware differs, so the times are not directly comparable. \textsuperscript{a}Starts from the SPECTRE weights; the SPECTRE stages are not counted. \textsuperscript{b}The VLP batch is described for a single 8$\times$H100 node; the ImageNet classification stage uses 32 H100 GPUs (33.5\,h).}
\label{tab:training_cost}
\footnotesize
\setlength{\tabcolsep}{4pt}
\resizebox{\columnwidth}{!}{%
\begin{tabular}{@{}lcllll@{}}
\toprule
Method & Stages & Hardware & Pre-VLP & VLP & Time \\
\midrule
CT-CLIP~\cite{hamamci2026generalist} & 1 & 4 A100 & none & 100K it. & 72\,h \\
COLIPRI~\cite{wald2026comprehensive} & 2 & 4 A100 & MAE & 125K it. & - \\
SPECTRE~\cite{claessens2026scaling} & 2 & 24 B200 & SSL, 150 ep. (83K it.) & 100 ep. (59K it.) & - \\
FlexiCT~\cite{li2026universal} & 3 & 16 B200 & SSL, 1.1M + 1M it. & 0.5M it. & - \\
RadFinder~\cite{ging2026learning} & 1\textsuperscript{a} & 1 H100 & none & 10 ep. & 32\,h \\
Jolia~\cite{khlaut2026jolia} & 1 & 8 H100 & none & 120K it. & - \\
Pillar-0~\cite{agrawal2025pillar0} & 2 & 8 H100\textsuperscript{b} & ImageNet, 320 ep. & - & - \\
\midrule
\methodbase & 1 & 64 MI250X & none & 30 ep. (5.6K it.) & 4.4\,h \\
\methodctr & 1 & 64 MI250X & none & 30 ep. (5.6K it.) & 6.8\,h \\
\method & 1 & 64 MI250X & none & 30 ep. (13.7K it.) & 21.0\,h \\
\bottomrule
\end{tabular}}
\end{table}

\begin{table}[tb]
\centering
\caption{\textbf{Training Time} of our runs with and without X-rays (30 epochs on 128 MI250X GCDs). X-ray pairs: 512 X-ray-report pairs per step besides the 128 CT volumes. $\Delta$: relative to the first row of each block.}
\label{tab:training_time}
\footnotesize
\setlength{\tabcolsep}{10pt}
\begin{tabular}{@{}lrr@{}}
\toprule
Run & Time (h) & $\Delta$ \\
\midrule
\multicolumn{3}{@{}l}{\textit{CT-RATE alone, without abnormality prompts}} \\
\methodbase & 4.42 & - \\
\quad with X-ray pairs & 5.78 & +31\% \\
\midrule
\multicolumn{3}{@{}l}{\textit{CT-RATE, INSPECT and Merlin, with CT abnormality prompts}} \\
\methodct & 13.57 & - \\
\method: with X-ray pairs and X-ray prompts & 21.03 & +55\% \\
\bottomrule
\end{tabular}
\end{table}

Training cost depends on both the cost per step and the number of training steps.
We compare per-step costs across encoding designs, summarize the full training schedules, and measure the additional cost of X-ray co-training (\cref{tab:training_cost_step,tab:training_cost,tab:training_time}).

\parag{Cost per Step.}
\methodbase, which applies PlaneCycle~\cite{yu2026planecycle} to the full volume, has a per-step cost comparable to that of slice- and window-based encoders (\cref{tab:training_cost_step}).
These designs process about 27{,}000 tokens per volume, so their dominant linear-layer costs are similar; they mainly differ in attention.
Their measured times range from 2.1 to 2.5\,s per step, whereas full 3D attention, which also fits in memory, is $5.5\times$ slower than \methodbase, so we did not train it.
\methodbase therefore covers the full volume without the cost of full 3D attention or an additional fusion encoder.

Timing uses one MI250X GCD and the training settings (fp32, visual LoRA, no activation checkpointing).
A step is one forward and backward pass of the image encoder, the fusion transformer and the projection head for one volume, as on each GCD in training; the text encoder is not included.
We report the median time of ten steps after three warm-up steps, and the peak memory that PyTorch allocates during these ten steps.

\parag{Total Training Cost.}
\method avoids additional CT self-supervised pretraining and trains in a single stage (\cref{tab:training_cost}).
On 128 MI250X GCDs, 30 epochs take 4.4\,h for \methodbase, 6.8\,h for \methodctr and 21.0\,h for the full \method.
Prior methods include additional CT self-supervised stages~\cite{claessens2026scaling,li2026universal,wald2026comprehensive}, while the reported training time of RadFinder~\cite{ging2026learning} excludes its SPECTRE initialization.
Hardware differs across methods and complete training times are often unavailable, so these figures describe training requirements rather than directly comparable runtimes.

\parag{Cost of X-ray Co-training.}
The X-ray pairs alone increase training time by 31\%, although each step adds 512 X-ray-report pairs to its 128 CT volumes (\cref{tab:training_time}).
We measure this cost on CT-RATE without abnormality prompts, where the X-ray pairs are the only change.
The full \method also trains on the coarse and fine-grained X-ray abnormality prompts, and encoding their sentences with the text encoder takes additional time in every step.
The X-ray pairs and X-ray prompts together increase training time by 55\% over \methodct; \cref{sec:xray_supervision} quotes both figures.
The prompt embeddings cannot be cached, because the text encoder is updated during training; each prompt sentence is encoded once per step, with the work distributed across GCDs.

\FloatBarrier
\section{Evaluation Metrics, Prompts and Baseline Reproduction}
\label{sec:suppl_eval_protocol}

\subsection{Evaluation Metrics}
\label{sec:suppl_metrics}
\noindent\textbf{Retrieval.} Text$\to$image (T$\to$I) and image$\to$text (I$\to$T) retrieval are measured by Recall@K, $K \in \{1,5,10,50,100\}$, where only the paired item counts as a positive.

Identical reports cap Recall@K below 100\%: as queries they give the same ranking, and as candidates they are tied.
If $G$ volumes of the pool share one report, at most $\min(K,G)$ of them can be matched within the top $K$.
Over all 3{,}039 reconstructions of the CT-RATE~\cite{hamamci2026generalist} validation set, where the reconstructions of a scan share its report, this caps R@1 at 49.9\%.
With one reconstruction per scan (1{,}564 volumes) the cap is 96.9\%, as 63 of the validation scans still share their full report with another validation scan.
For $K \geq 5$ the caps are above 98\% in both pools.

\noindent\textbf{Prompt Classification.} We report the macro AUROC with the prompt protocol of RadFinder~\cite{ging2026learning}.
The positive and the negative prompt embeddings of a class are each averaged over the 7 CT-RATE templates, and the class is scored by a softmax over their cosine similarities with the volume embedding, which is each model's retrieval embedding.
CT-RATE~\cite{hamamci2026generalist} has 18 classes and RAD-ChestCT~\cite{draelos2021machine} 16.

\noindent\textbf{Confidence Intervals.} \Cref{tab:main,tab:main_full} give a 95\% confidence interval for every cell, and \cref{tab:external} for the RAD-ChestCT~\cite{draelos2021machine} and CancerVerse-Chest~\cite{li2026cancerverse} cells; intervals are not computed for RefCT and \ucsf{} in-house, which are evaluated by the institutions that hold them.
Each interval is a percentile bootstrap over 10{,}000 resamples of the test cases with a fixed candidate pool.
On CT-RATE we resample patients, as the scans and reconstructions of a patient are not independent (the 1{,}564 scans come from 1{,}304 patients); the external sets have one volume per study, so we resample studies.
The intervals in the tables are those of each model alone.
Comparing models on the same resamples, \method is significantly better than the best prior model in every comparison except classification on CancerVerse-Chest, where its gain over RadFinder~\cite{ging2026learning} is not significant.
These intervals quantify the uncertainty from the sampling of test cases, not the variation across training runs.

\subsection{Classification Prompts}
\label{sec:suppl_prompt_format}
Prompt classification depends on the prompt format, so results should only be compared under a fixed prompt protocol.
All classification results in \cref{tab:main} use the unmodified prompts of RadFinder~\cite{ging2026learning}.

\subsection{Baseline Reproduction}
\label{sec:suppl_reproduction}
We run every baseline ourselves with its official weights, preprocessing and inference code (\cref{sec:baselines}).
For a fair comparison, all models, \method included, are evaluated on identical test sets, candidate pools and metrics (\cref{sec:evaluation_sets,sec:suppl_metrics}), which can differ from those in the original papers.
All models are evaluated with the Findings and Impressions of each report; COLIPRI, FlexiCT, Jolia and Pillar-0 are trained on Findings only, but score mostly higher with both sections than with Findings alone (\cref{tab:main_full}), so this choice does not disadvantage them.

Two models need specific settings.
Jolia-[CLS] uses Jolia's global embedding only, as in its own [CLS]-only setting, since its organ-concept scores require each test report to be split into organ sections by a GPT-5.2 pipeline that is not part of the released code.
For RadFinder we evaluate the full model with one shared head; as its training data include RefCT~\cite{ging2026learning}, on RefCT we use the variant trained only on CT-RATE~\cite{hamamci2026generalist}, INSPECT~\cite{huang2023inspect} and Merlin~\cite{blankemeier2026merlin}.

Before adopting this common protocol, we checked each released model against the CT-RATE numbers of its own paper.
CT-CLIP, SPECTRE and RadFinder are checked under their own settings.
For FlexiCT and COLIPRI the candidate pool cannot be reproduced exactly, so their checks are approximate, and Jolia and Pillar-0 report no recall over a full pool.
Separately, we ran the CT-RATE evaluation of the baselines on both AMD GPUs (the reported numbers) and NVIDIA GPUs; the two agree within 0.4 points. The evaluation code is released with the paper, with the baseline weights taken from their official releases.

\noindent\textbf{CT-CLIP}~\cite{hamamci2026generalist} reports text-to-image R@5/10/50/100 of 2.9/5.0/18.0/28.7 over all 3{,}039 reconstructions with Findings and Impressions; we obtain 2.90/4.97/18.03/28.73, within 0.03 points.

\noindent\textbf{SPECTRE}~\cite{claessens2026scaling} reports 17.5/25.5/48.9/59.9 on 1{,}564 scans at $0.5\times0.5\times1.0$\,mm; with its official reconstruction selection (1{,}552 volumes with paired embeddings) and spacing we obtain 17.59/25.77/49.42/60.37, within 0.5 points, and we keep this spacing for all SPECTRE results.

\noindent\textbf{RadFinder}~\cite{ging2026learning} reports a text-to-image R@10 of 31.5\,$\pm$\,1.6 over all 3{,}039 reconstructions; we obtain 31.26 (\cref{tab:main_full}).
With one shared head for retrieval and classification, its released full-data weights reach a macro AUROC of 83.61 on CT-RATE and 76.24 on RAD-ChestCT (model card: 83.6 and 77.0), and its released public-data weights 83.16 and 73.38 (model card: 83.2 and 73.7).

\noindent\textbf{FlexiCT}~\cite{li2026universal} reports image-to-text R@5/R@10 of 37.8/46.2 on a deduplicated pool whose exact composition is not given in the paper or the released code, with its own Findings-only text; with one reconstruction per scan and Findings only we obtain 35.7/45.1, within 2.1 points.

\noindent\textbf{COLIPRI}~\cite{wald2026comprehensive} (v2 of the preprint, as v1 reports retrieval only on its own development split of CT-RATE) reports text-to-image R@1/5/10 of 15.3/35.1/46.0 on a report-deduplicated pool of 1{,}493 scans with Findings only; over all 3{,}039 reconstructions with Findings only, a harder pool, we obtain 13.5/37.7/47.3, so our R@5 and R@10 exceed the reported values, although the different pools prevent a direct comparison.

\noindent\textbf{Jolia}~\cite{khlaut2026jolia} reports CT-RATE retrieval only over random pools of 100 studies and \textbf{Pillar-0}~\cite{agrawal2025pillar0} reports no CT-RATE retrieval, so neither can be checked against a full-pool recall; both are run through their released encoding pipelines (Jolia: its RAS-to-array transform and [CLS] embedding; Pillar-0: its chest CT checkpoint, Pillar0-ChestCT, with the official rate-evals pipeline).

\section{CT-RATE Results on All Reconstructions and Image-to-Image Retrieval}
\label{sec:suppl_ctrate_results}

\begin{table*}[tbp]
\centering
\providecommand{\cim}[1]{{\tiny\textcolor{black!55}{\,#1}}}%
\caption{\textbf{Results over All 3{,}039 Reconstructions} of the 1{,}564 CT-RATE validation scans; \cref{tab:main} uses one reconstruction per scan. T$\to$I / I$\to$T: text-to-image / image-to-text Recall@K (\%); AUC: prompt classification, macro AUROC (\%). Small grey numbers: half-width of the 95\% confidence interval (percentile bootstrap, 10{,}000 resamples of the patients with a fixed candidate pool). Non-indented rows use Findings + Impressions; indented rows evaluate the same model with Findings only, following its original report setting, and repeat the AUC of the row above, as classification uses only the image embeddings and the prompts, not the reports. Last block: our models. Best in \textbf{bold}, best prior model \underline{underlined}.}
\label{tab:main_full}
\scriptsize
\setlength{\tabcolsep}{2.5pt}
\begin{tabular}{@{}p{2.2cm}*{5}{>{\centering\arraybackslash}p{\dimexpr(\textwidth-2.45cm-28pt)/11-2\tabcolsep\relax}}@{\hspace{\dimexpr2\tabcolsep+14pt\relax}}*{5}{>{\centering\arraybackslash}p{\dimexpr(\textwidth-2.45cm-28pt)/11-2\tabcolsep\relax}}@{\hspace{\dimexpr2\tabcolsep+14pt\relax}}>{\centering\arraybackslash}p{\dimexpr(\textwidth-2.45cm-28pt)/11-2\tabcolsep\relax}@{}}
\toprule
 & \multicolumn{5}{c}{T$\to$I} & \multicolumn{5}{c}{I$\to$T} & \\
\cmidrule(lr){2-6}\cmidrule(lr){7-11}
Method & R@1 & R@5 & R@10 & R@50 & R@100 & R@1 & R@5 & R@10 & R@50 & R@100 & AUC \\
\midrule
CT-CLIP~\cite{hamamci2026generalist} & 0.66\cim{0.3} & 2.90\cim{0.8} & 4.97\cim{1.0} & 18.03\cim{1.9} & 28.73\cim{2.2} & 0.39\cim{0.2} & 2.70\cim{0.7} & 4.77\cim{1.0} & 18.30\cim{1.8} & 28.86\cim{2.2} & 72.79\cim{1.0} \\
Jolia-[CLS]~\cite{khlaut2026jolia} & 0.76\cim{0.3} & 2.83\cim{0.7} & 4.54\cim{1.0} & 14.81\cim{1.8} & 22.51\cim{2.2} & 1.09\cim{0.4} & 4.41\cim{0.9} & 6.94\cim{1.2} & 19.55\cim{2.0} & 28.76\cim{2.3} & 66.56\cim{1.3} \\
\quad Findings only & 0.59\cim{0.3} & 2.60\cim{0.7} & 4.15\cim{0.9} & 12.90\cim{1.7} & 19.91\cim{2.0} & 0.92\cim{0.3} & 4.21\cim{0.9} & 6.91\cim{1.2} & 19.61\cim{2.0} & 27.71\cim{2.3} & 66.56\cim{1.3} \\
Pillar-0~\cite{agrawal2025pillar0} & 2.86\cim{0.6} & 10.13\cim{1.4} & 15.07\cim{1.8} & 30.93\cim{2.4} & 40.47\cim{2.5} & 5.00\cim{0.9} & 17.34\cim{1.8} & 23.96\cim{2.1} & 42.51\cim{2.6} & 53.21\cim{2.6} & 74.42\cim{1.0} \\
\quad Findings only & 2.17\cim{0.5} & 7.77\cim{1.3} & 11.71\cim{1.6} & 25.57\cim{2.4} & 34.19\cim{2.5} & 4.41\cim{0.8} & 13.49\cim{1.7} & 20.20\cim{2.1} & 39.62\cim{2.7} & 49.16\cim{2.6} & 74.42\cim{1.0} \\
SPECTRE~\cite{claessens2026scaling} & 3.59\cim{0.7} & 11.32\cim{1.5} & 17.97\cim{1.8} & 38.27\cim{2.4} & 49.03\cim{2.5} & 3.16\cim{0.8} & 10.50\cim{1.4} & 16.42\cim{1.7} & 37.05\cim{2.4} & 46.50\cim{2.4} & 54.39\cim{1.2} \\
RadFinder~\cite{ging2026learning} & 7.57\cim{0.9} & 23.49\cim{2.1} & 31.26\cim{2.3} & 53.11\cim{2.6} & 64.40\cim{2.5} & 7.31\cim{1.1} & 22.38\cim{2.0} & 30.57\cim{2.3} & 52.95\cim{2.6} & 64.26\cim{2.4} & \underline{83.43}\cim{0.8} \\
FlexiCT~\cite{li2026universal} & 10.30\cim{1.0} & 30.04\cim{2.3} & 39.19\cim{2.5} & 58.90\cim{2.6} & 67.13\cim{2.4} & 9.84\cim{1.3} & 29.02\cim{2.2} & 37.35\cim{2.4} & 58.54\cim{2.5} & 68.38\cim{2.4} & 80.15\cim{0.8} \\
\quad Findings only & 9.51\cim{1.0} & 28.59\cim{2.2} & 37.48\cim{2.5} & 57.82\cim{2.5} & 66.37\cim{2.4} & 9.71\cim{1.2} & 28.04\cim{2.2} & 37.28\cim{2.4} & 60.51\cim{2.5} & 70.62\cim{2.3} & 80.15\cim{0.8} \\
COLIPRI~\cite{wald2026comprehensive} & \underline{13.59}\cim{1.1} & 37.22\cim{2.3} & \underline{47.52}\cim{2.4} & 69.17\cim{2.3} & 76.83\cim{2.1} & \underline{12.70}\cim{1.3} & \underline{37.28}\cim{2.4} & \underline{48.31}\cim{2.5} & 68.97\cim{2.3} & 77.06\cim{2.1} & 80.51\cim{0.9} \\
\quad Findings only & 13.46\cim{1.1} & \underline{37.68}\cim{2.2} & 47.32\cim{2.4} & \underline{69.23}\cim{2.3} & \underline{77.59}\cim{2.1} & 11.85\cim{1.3} & 36.92\cim{2.3} & 47.09\cim{2.4} & \underline{69.73}\cim{2.3} & \underline{77.30}\cim{2.1} & 80.51\cim{0.9} \\
\midrule
\methodctr & 13.36\cim{1.1} & 39.68\cim{2.4} & 50.08\cim{2.5} & 72.23\cim{2.2} & 81.24\cim{1.9} & 13.75\cim{1.4} & 38.73\cim{2.4} & 49.92\cim{2.4} & 72.13\cim{2.3} & 80.68\cim{1.9} & 86.08\cim{0.7} \\
\methodct & 14.91\cim{1.2} & 42.22\cim{2.5} & 53.60\cim{2.6} & 73.87\cim{2.2} & 82.36\cim{1.9} & 14.68\cim{1.4} & 42.94\cim{2.5} & 52.35\cim{2.6} & 74.37\cim{2.3} & 82.23\cim{2.0} & 87.06\cim{0.7} \\
\method & \textbf{17.28}\cim{1.2} & \textbf{46.79}\cim{2.5} & \textbf{56.86}\cim{2.5} & \textbf{76.97}\cim{2.1} & \textbf{84.07}\cim{1.9} & \textbf{16.19}\cim{1.5} & \textbf{46.17}\cim{2.5} & \textbf{56.89}\cim{2.5} & \textbf{76.60}\cim{2.2} & \textbf{84.11}\cim{1.8} & \textbf{87.35}\cim{0.6} \\
\bottomrule
\end{tabular}
\end{table*}

\subsection{Results over All Reconstructions}
\label{sec:suppl_main_full}
\method keeps its lead in retrieval and classification when all 3{,}039 reconstructions of the CT-RATE~\cite{hamamci2026generalist} validation scans are used (\cref{tab:main_full}).
Recall is lower than with one reconstruction per scan (\cref{tab:main}), because the other reconstructions of a scan share the query report but still count as negatives.
The AUROC of every model changes by less than 0.7 points between the two pools, as classification has no candidate pool and the added reconstructions repeat the labels of their scan.

\parag{Effect of Report Sections.}
COLIPRI, FlexiCT, Jolia and Pillar-0 are trained on Findings only; the indented rows evaluate them with Findings alone.
Findings + Impressions gives the higher recall in 32 of their 40 cells, so evaluating with both sections does not disadvantage these models.

\subsection{Image-to-Image Retrieval}
\label{sec:suppl_retrieval}
Image$\to$image (I$\to$I) retrieval follows RadFinder~\cite{ging2026learning}: MAP@K, $K\in\{5,10,50\}$, on CT-RATE~\cite{hamamci2026generalist} with one reconstruction per scan and the 1{,}383 abnormal volumes as queries.
A retrieved volume is relevant if it shares at least one of the 18 abnormality labels with the query.
\method leads on all three metrics and reaches 79.33 MAP@5 (\cref{tab:retrieval_v2v}).

This relevance criterion is broad: random ranking already reaches 54.2 MAP@5, and all models lie between 64 and 80.
It also differs from the original CT-RATE protocol of CT-CLIP~\cite{hamamci2026generalist}, which scores the mean label overlap (IoU) of the top-$K$ volumes over all reconstructions.
Results from the two protocols are therefore not comparable, and we report I$\to$I retrieval here rather than in \cref{tab:main}.

\begin{table}[tb]
\centering
\caption{\textbf{Image-to-Image (I$\to$I) Retrieval}, MAP@K (\%), on CT-RATE (one reconstruction per scan; 1{,}383 abnormal query volumes). Baselines as in \cref{tab:main}; of our models, only \method is shown. Best in \textbf{bold}, best prior model \underline{underlined}.}
\label{tab:retrieval_v2v}
\footnotesize
\renewcommand{\arraystretch}{1.45}
\setlength{\tabcolsep}{4pt}
\begin{tabular}{@{}p{2.3cm}*{3}{>{\centering\arraybackslash}p{\dimexpr(0.84\columnwidth-2.3cm-\tabcolsep)/3-2\tabcolsep\relax}}@{}}
\toprule
Method & MAP@5 & MAP@10 & MAP@50 \\
\midrule
CT-CLIP~\cite{hamamci2026generalist} & 64.18 & 61.28 & 57.21 \\
Jolia-[CLS]~\cite{khlaut2026jolia} & 74.56 & 72.46 & 67.70 \\
Pillar-0~\cite{agrawal2025pillar0} & 76.22 & 73.91 & 70.00 \\
SPECTRE~\cite{claessens2026scaling} & 76.76 & 74.75 & 69.88 \\
RadFinder~\cite{ging2026learning} & 78.23 & 76.09 & \underline{72.30} \\
FlexiCT~\cite{li2026universal} & 77.28 & 75.14 & 71.68 \\
COLIPRI~\cite{wald2026comprehensive} & \underline{78.28} & \underline{76.17} & 71.76 \\
\midrule
\method & \textbf{79.33} & \textbf{77.21} & \textbf{72.96} \\
\bottomrule
\end{tabular}
\end{table}

\section{External Results by Label Set and Scanner Type}
\label{sec:suppl_private_sets}

\subsection{RefCT: Classification with Alternative Labels}
\label{sec:suppl_refct}
The classification lead of \method on RefCT~\cite{ging2026learning} holds with all three label sets evaluated here (\cref{tab:refct_labels}).
Besides the 18 RadBERT labels used in \cref{tab:external} (\cref{sec:suppl_eval_labels}), we evaluate the 18 classes mapped from the answers to the 93 chest CT questions of RATE, and the RATE questions themselves.
For the mapped labels, a class is positive if any question mapped to it is; the questions are scored with the fine-grained prompts of \cref{sec:suppl_labels}, over the 79 questions with at least ten positive studies.
All labels are produced by the institution that holds the data.
On RefCT, the \methodctr entries of \cref{tab:external} come from the checkpoint trained with the 18 coarse prompts only (\cref{sec:suppl_design_ablations}).

With the RATE labels, \method leads the best baseline, FlexiCT~\cite{li2026universal}, by 3.1 points on the 18 classes and by 4.8 points on the RATE questions (\cref{tab:refct_labels}).
These labels raise the AUROCs by up to 3.6 points over the RadBERT labels, without changing the order of the five best models.

\begin{table}[tb]
\centering
\caption{\textbf{RefCT Classification with Alternative Labels.} Macro AUROC (\%) of prompt classification on RefCT. 18 classes: labels from RadBERT (as in \cref{tab:external}) or mapped from the RATE answers. RATE questions: the 79 of the 93 fine-grained questions with at least ten positive studies. Models as in \cref{tab:external}, except \methodctr. \textsuperscript{\S}RadFinder: public weights, trained without RefCT. Best in \textbf{bold}, best prior model \underline{underlined}.}
\label{tab:refct_labels}
\footnotesize
\renewcommand{\arraystretch}{1.45}
\setlength{\tabcolsep}{3pt}
\begin{tabular}{@{}p{2.2cm}*{3}{>{\centering\arraybackslash}p{\dimexpr(0.82\columnwidth-2.2cm-\tabcolsep)/3-2\tabcolsep\relax}}@{}}
\toprule
 & \multicolumn{2}{c}{18 classes, labels from} & RATE questions \\
\cmidrule(lr){2-3}\cmidrule(lr){4-4}
Method & RadBERT & RATE & (79) \\
\midrule
CT-CLIP~\cite{hamamci2026generalist}   & 61.14 & 62.21 & 59.36 \\
Jolia-[CLS]~\cite{khlaut2026jolia}     & 59.02 & 62.61 & 60.72 \\
Pillar-0~\cite{agrawal2025pillar0}     & 63.84 & 65.80 & 62.46 \\
SPECTRE~\cite{claessens2026scaling}    & 56.66 & 56.89 & 58.07 \\
RadFinder\textsuperscript{\S}~\cite{ging2026learning} & 71.11 & 72.91 & 74.98 \\
FlexiCT~\cite{li2026universal}         & \underline{72.35} & \underline{75.28} & \underline{75.13} \\
COLIPRI~\cite{wald2026comprehensive}   & 71.32 & 73.55 & 74.88 \\
\midrule
\methodct                              & 74.86 & 77.74 & 79.22 \\
\method                                & \textbf{75.76} & \textbf{78.36} & \textbf{79.97} \\
\bottomrule
\end{tabular}
\end{table}

\Cref{tab:refct_per_class_radbert,tab:refct_per_class_rate} give the AUROC of every abnormality with the two 18-class label sets.
\Cref{tab:refct_rate93_a,tab:refct_rate93_b} give the AUROC of every RATE question with at least ten positive studies; of our models, only \method is shown.
\begin{table}[tb]
\centering
\caption{\textbf{Per-Abnormality AUROC on RefCT, RadBERT Labels} (\%) of prompt classification on RefCT (3{,}875 studies), labels from the CT-RATE RadBERT classifier (as in \cref{tab:external}). \textsuperscript{\S}RadFinder: public weights, trained without RefCT. Best in \textbf{bold}, second best \underline{underlined}.}
\label{tab:refct_per_class_radbert}
\scriptsize
\setlength{\tabcolsep}{1.8pt}
\renewcommand{\arraystretch}{1.12}
\begin{tabular}{@{}p{2.55cm}*{7}{>{\centering\arraybackslash}p{\dimexpr(\columnwidth-2.55cm-\tabcolsep)/8-2\tabcolsep\relax}}|>{\centering\arraybackslash}p{\dimexpr(\columnwidth-2.55cm-\tabcolsep)/8-2\tabcolsep\relax}@{}}
\toprule
Abnormality & \rotatebox{90}{CT-CLIP~\cite{hamamci2026generalist}} & \rotatebox{90}{Jolia-[CLS]~\cite{khlaut2026jolia}} & \rotatebox{90}{Pillar-0~\cite{agrawal2025pillar0}} & \rotatebox{90}{SPECTRE~\cite{claessens2026scaling}} & \rotatebox{90}{RadFinder\textsuperscript{\S}~\cite{ging2026learning}} & \rotatebox{90}{FlexiCT~\cite{li2026universal}} & \rotatebox{90}{COLIPRI~\cite{wald2026comprehensive}} & \rotatebox{90}{\method} \\
\midrule
Medical material & 57.6 & 54.3 & 64.2 & 59.3 & \underline{68.7} & 62.1 & 63.9 & \textbf{81.0} \\
Arterial wall calc. & 63.4 & 52.6 & 67.7 & 61.2 & 69.8 & 68.9 & \textbf{79.2} & \underline{75.8} \\
Cardiomegaly & 79.2 & 62.5 & 75.1 & 43.5 & 84.5 & \underline{84.9} & 81.6 & \textbf{87.8} \\
Pericardial effusion & 59.5 & 69.6 & 74.7 & 62.0 & 79.4 & \underline{82.8} & 75.0 & \textbf{83.1} \\
Coronary artery calc. & 62.3 & 55.2 & 67.6 & 52.4 & 66.2 & \underline{71.0} & 70.6 & \textbf{73.6} \\
Hiatal hernia & 60.3 & 42.8 & 57.9 & 47.8 & \underline{65.7} & 64.8 & 65.5 & \textbf{73.1} \\
Lymphadenopathy & 57.7 & 55.6 & 58.9 & 48.8 & 64.3 & \textbf{71.6} & 65.5 & \underline{67.6} \\
Emphysema & 60.6 & 60.5 & 61.8 & 61.1 & 73.3 & \underline{80.2} & 76.8 & \textbf{85.8} \\
Atelectasis & 55.9 & 62.6 & 70.5 & 69.0 & 68.5 & \textbf{74.0} & \underline{71.5} & 69.7 \\
Lung nodule & 56.1 & 42.1 & 48.1 & 50.5 & \underline{59.5} & 57.0 & 50.4 & \textbf{65.8} \\
Lung opacity & 52.4 & 59.4 & 64.5 & 55.5 & \underline{70.3} & 63.8 & 68.0 & \textbf{72.0} \\
Fibrotic sequela & 48.9 & 46.5 & 44.2 & 53.0 & 61.0 & 66.6 & \underline{67.3} & \textbf{71.0} \\
Pleural effusion & 82.3 & 82.2 & 92.1 & 77.1 & 94.8 & \textbf{96.7} & 95.8 & \underline{95.9} \\
Mosaic attenuation & \textbf{62.1} & 53.8 & 56.2 & 35.6 & 55.1 & 51.3 & \underline{56.4} & 54.2 \\
Peribronchial thick. & 54.6 & 60.0 & 58.8 & 65.5 & 70.0 & \textbf{75.2} & 68.5 & \underline{72.2} \\
Consolidation & 60.1 & 70.7 & 53.3 & 55.6 & 76.3 & \textbf{78.7} & \underline{78.4} & 77.0 \\
Bronchiectasis & 57.9 & 56.4 & 55.2 & 64.6 & 75.0 & \underline{75.6} & 72.8 & \textbf{78.4} \\
Interlob.\ septal thick. & 69.9 & 75.4 & \underline{78.5} & 57.6 & 77.5 & 77.2 & 76.5 & \textbf{79.8} \\
\midrule
Macro (18 classes) & 61.1 & 59.0 & 63.8 & 56.7 & 71.1 & \underline{72.3} & 71.3 & \textbf{75.8} \\
\bottomrule
\end{tabular}
\end{table}

\begin{table}[tb]
\centering
\caption{\textbf{Per-Abnormality AUROC on RefCT, RATE Labels} (\%) of prompt classification on RefCT (3{,}875 studies), labels mapped from the RATE answers. \textsuperscript{\S}RadFinder: public weights, trained without RefCT. Best in \textbf{bold}, second best \underline{underlined}.}
\label{tab:refct_per_class_rate}
\scriptsize
\setlength{\tabcolsep}{1.8pt}
\renewcommand{\arraystretch}{1.12}
\begin{tabular}{@{}p{2.55cm}*{7}{>{\centering\arraybackslash}p{\dimexpr(\columnwidth-2.55cm-\tabcolsep)/8-2\tabcolsep\relax}}|>{\centering\arraybackslash}p{\dimexpr(\columnwidth-2.55cm-\tabcolsep)/8-2\tabcolsep\relax}@{}}
\toprule
Abnormality & \rotatebox{90}{CT-CLIP~\cite{hamamci2026generalist}} & \rotatebox{90}{Jolia-[CLS]~\cite{khlaut2026jolia}} & \rotatebox{90}{Pillar-0~\cite{agrawal2025pillar0}} & \rotatebox{90}{SPECTRE~\cite{claessens2026scaling}} & \rotatebox{90}{RadFinder\textsuperscript{\S}~\cite{ging2026learning}} & \rotatebox{90}{FlexiCT~\cite{li2026universal}} & \rotatebox{90}{COLIPRI~\cite{wald2026comprehensive}} & \rotatebox{90}{\method} \\
\midrule
Medical material & 57.6 & 58.6 & 68.7 & 60.5 & \underline{70.5} & 61.5 & 62.9 & \textbf{82.0} \\
Arterial wall calc. & 67.1 & 53.9 & 70.7 & 59.0 & 71.9 & 72.6 & \textbf{79.7} & \underline{78.3} \\
Cardiomegaly & 72.0 & 66.7 & 68.3 & 51.0 & 80.5 & \underline{82.8} & 81.5 & \textbf{83.8} \\
Pericardial effusion & 58.5 & 69.5 & 72.7 & 60.8 & 77.8 & \underline{81.1} & 73.7 & \textbf{81.9} \\
Coronary artery calc. & 65.5 & 58.4 & 70.4 & 52.0 & 70.4 & 72.7 & \underline{76.3} & \textbf{77.3} \\
Hiatal hernia & 62.0 & 45.9 & 58.7 & 47.1 & 66.0 & \underline{73.5} & 70.3 & \textbf{78.7} \\
Lymphadenopathy & 59.7 & 54.5 & 58.6 & 48.1 & \underline{72.7} & \textbf{74.7} & 64.3 & 72.0 \\
Emphysema & 61.1 & 60.1 & 61.9 & 57.0 & 71.5 & \underline{78.4} & 75.9 & \textbf{84.1} \\
Atelectasis & 56.7 & 63.7 & 70.3 & 69.0 & 68.2 & \textbf{74.5} & \underline{72.5} & 69.1 \\
Lung nodule & 57.3 & 50.5 & 55.8 & 49.3 & \underline{64.9} & 63.1 & 57.9 & \textbf{71.7} \\
Lung opacity & 60.0 & 69.5 & 75.5 & 59.0 & \textbf{79.0} & 70.8 & 70.1 & \underline{78.5} \\
Fibrotic sequela & 60.5 & 61.9 & 62.6 & 62.8 & 61.5 & \textbf{69.5} & 64.7 & \underline{65.2} \\
Pleural effusion & 82.6 & 82.1 & 92.0 & 76.6 & 94.6 & \textbf{96.8} & \underline{96.2} & 95.9 \\
Mosaic attenuation & 59.0 & 68.5 & 49.0 & 31.2 & 64.7 & 79.2 & \underline{80.4} & \textbf{86.4} \\
Peribronchial thick. & 52.9 & 60.4 & 62.5 & 66.8 & 71.0 & \textbf{73.0} & 69.3 & \underline{72.1} \\
Consolidation & 59.0 & 69.8 & 52.0 & 53.9 & 75.2 & \underline{77.0} & \textbf{78.1} & 75.8 \\
Bronchiectasis & 57.7 & 56.6 & 56.9 & 63.5 & 74.1 & \underline{76.3} & 72.9 & \textbf{77.5} \\
Interlob.\ septal thick. & 70.6 & 76.5 & 77.9 & 56.6 & \underline{78.0} & 77.4 & 77.3 & \textbf{80.2} \\
\midrule
Macro (18 classes) & 62.2 & 62.6 & 65.8 & 56.9 & 72.9 & \underline{75.3} & 73.5 & \textbf{78.4} \\
\bottomrule
\end{tabular}
\end{table}

\begin{table}[tbp]
\centering
\caption{\textbf{Per-Question AUROC on RefCT} (\%) of prompt classification on RefCT (3{,}875 studies) for the 79 of the 93 RATE chest CT questions with at least ten positive studies (labels: RATE answers produced by the institution that holds the data; prompts of \cref{sec:suppl_labels}), grouped by RATE category; continued in \cref{tab:refct_rate93_b}. Pos.: positive studies. \textsuperscript{\S}RadFinder: public weights, trained without RefCT. Best in \textbf{bold}, second best \underline{underlined}.}
\label{tab:refct_rate93_a}
\scriptsize
\setlength{\tabcolsep}{1.6pt}
\renewcommand{\arraystretch}{0.92}
\begin{tabular}{@{}lrccccccc|c@{}}
\toprule
Question & Pos. & \rotatebox{90}{CT-CLIP~\cite{hamamci2026generalist}} & \rotatebox{90}{Jolia-[CLS]~\cite{khlaut2026jolia}} & \rotatebox{90}{Pillar-0~\cite{agrawal2025pillar0}} & \rotatebox{90}{SPECTRE~\cite{claessens2026scaling}} & \rotatebox{90}{RadFinder\textsuperscript{\S}~\cite{ging2026learning}} & \rotatebox{90}{FlexiCT~\cite{li2026universal}} & \rotatebox{90}{COLIPRI~\cite{wald2026comprehensive}} & \rotatebox{90}{\method} \\
\midrule
\multicolumn{10}{@{}l}{\textit{Heart}} \\
Coronary atherosclerosis & 1143 & 65.4 & 60.9 & 75.8 & 56.2 & 71.9 & 74.3 & \textbf{78.3} & \underline{77.7} \\
Coronary stents & 93 & 52.2 & 58.4 & 65.3 & 48.1 & 66.4 & \underline{77.0} & \textbf{83.1} & 75.7 \\
Coronary bypass grafts & 55 & 56.7 & 58.1 & 57.8 & 50.7 & 78.7 & \underline{89.5} & \textbf{89.6} & 89.4 \\
Cardiomegaly & 232 & 72.4 & 66.9 & 64.9 & 56.9 & 80.9 & \underline{82.0} & 80.7 & \textbf{83.8} \\
Dilated cardiomyop. & 11 & 74.7 & 52.3 & 74.2 & 59.7 & 75.3 & \underline{89.8} & 80.0 & \textbf{90.3} \\
Ischemic cardiomyop. & 16 & 73.3 & 61.0 & 70.2 & 57.5 & 69.4 & 75.1 & \underline{90.9} & \textbf{93.6} \\
Pulmonary hypertension & 81 & 68.9 & 55.5 & 65.3 & 73.8 & \underline{80.1} & 79.8 & 71.5 & \textbf{84.0} \\
Pericardial effusion & 486 & 59.6 & 67.2 & 68.4 & 65.6 & \underline{77.3} & 76.7 & 67.4 & \textbf{81.8} \\
Valve calcification & 410 & 61.8 & 60.4 & 61.5 & 52.1 & 70.0 & 76.5 & \underline{77.7} & \textbf{80.0} \\
Coronary soft plaque & 34 & 55.2 & 47.6 & \underline{64.9} & 41.6 & 45.1 & 64.5 & \textbf{65.2} & 60.2 \\
Aortic dissection & 154 & 57.8 & 68.0 & 54.8 & 60.1 & \underline{88.6} & \textbf{88.8} & 76.0 & 88.1 \\
\multicolumn{10}{@{}l}{\textit{Devices}} \\
Valve replacement & 138 & 54.1 & 57.2 & 62.7 & 59.0 & 82.5 & \textbf{92.9} & 84.1 & \underline{91.8} \\
Pacemaker / defibrillator & 176 & 61.9 & 77.1 & 62.4 & 58.6 & 84.2 & \textbf{95.4} & \underline{93.0} & 91.1 \\
Nasogastric tube & 31 & 82.6 & 70.2 & 55.5 & 88.3 & 93.4 & \textbf{98.1} & 94.5 & \underline{95.5} \\
Endotracheal tube & 49 & 62.5 & 77.0 & 76.5 & 35.7 & 92.3 & 95.4 & \underline{95.5} & \textbf{96.0} \\
Chest tube & 108 & 80.4 & 88.4 & 81.1 & 81.1 & 96.0 & \underline{98.4} & 88.2 & \textbf{98.8} \\
Central venous catheter & 605 & 53.4 & 64.9 & 62.6 & 50.4 & 73.4 & \textbf{89.3} & 85.3 & \underline{86.6} \\
\multicolumn{10}{@{}l}{\textit{Lungs}} \\
Atelectasis & 747 & 55.8 & 63.0 & 61.6 & 65.2 & \underline{68.5} & 66.6 & 63.9 & \textbf{70.4} \\
Consolidation & 1157 & 60.0 & 66.1 & 71.4 & 63.3 & 76.4 & \textbf{78.9} & 76.6 & \underline{78.0} \\
Centrilobular emphysema & 147 & 64.3 & 45.8 & 46.7 & 61.3 & 73.6 & \underline{78.9} & 70.8 & \textbf{85.7} \\
Paraseptal emphysema & 81 & 61.2 & 47.0 & 50.5 & 57.7 & \underline{76.8} & 75.6 & 74.4 & \textbf{83.1} \\
Cavitation & 74 & 53.6 & 65.7 & 60.8 & 80.1 & \underline{81.6} & 78.8 & 79.8 & \textbf{85.2} \\
Bulla / bleb & 160 & 54.2 & 50.0 & 50.0 & 46.8 & 65.7 & \underline{70.1} & 65.6 & \textbf{73.2} \\
Post-resection scar & 201 & 51.7 & 48.2 & 32.8 & 48.8 & 79.0 & 83.0 & \underline{83.4} & \textbf{85.7} \\
Lung calcification & 381 & 55.5 & 48.6 & 50.3 & 53.2 & \underline{61.0} & 56.9 & 59.3 & \textbf{65.2} \\
Ground-glass opacity & 642 & 59.5 & 70.8 & 68.0 & 47.0 & \underline{79.1} & 68.1 & 73.8 & \textbf{79.6} \\
Pulmonary edema & 106 & 78.2 & 82.5 & 88.2 & 80.8 & 91.8 & 86.8 & \underline{91.9} & \textbf{94.3} \\
COVID-19 & 22 & 69.8 & 83.3 & 78.8 & 16.1 & \textbf{90.8} & \underline{87.9} & 75.6 & 87.2 \\
Aspergillosis & 23 & 63.2 & 71.9 & 64.2 & 65.2 & \textbf{86.5} & 71.8 & 82.1 & \underline{85.6} \\
Aspiration pneumonia & 35 & 65.8 & 78.1 & 74.2 & 63.2 & 85.7 & 84.2 & \textbf{87.6} & \underline{87.6} \\
Crazy paving & 73 & 70.7 & 78.0 & 77.7 & 70.4 & \textbf{86.7} & 83.2 & 84.8 & \underline{86.5} \\
Sarcoidosis & 19 & 35.6 & 75.8 & 79.6 & 67.3 & \underline{89.0} & 77.1 & 80.5 & \textbf{90.5} \\
Radiation pneumonitis & 31 & 55.3 & 71.2 & 66.9 & 54.1 & 78.9 & 85.5 & \underline{86.5} & \textbf{89.0} \\
\multicolumn{10}{@{}l}{\textit{Lung nodules}} \\
Solid nodule & 1204 & 59.9 & 50.1 & 49.4 & 55.9 & \underline{68.2} & 57.5 & 65.4 & \textbf{72.8} \\
Lung mass & 725 & 51.2 & 61.5 & 70.0 & 66.8 & \underline{80.3} & 77.6 & 79.5 & \textbf{80.7} \\
Part-solid nodule & 85 & 51.2 & 55.4 & 54.8 & 56.8 & 54.0 & 56.9 & \textbf{59.7} & \underline{58.1} \\
Ground-glass nodule & 74 & 55.6 & 47.9 & 59.2 & 53.8 & 69.6 & \underline{69.7} & 64.4 & \textbf{70.1} \\
\multicolumn{10}{@{}l}{\textit{Bronchial tree}} \\
Bronchiectasis & 242 & 58.0 & 51.5 & 60.2 & 64.7 & 73.7 & \underline{75.1} & 71.5 & \textbf{77.4} \\
Peribronchial thickening & 202 & 54.7 & 59.9 & 58.7 & 63.7 & \underline{71.2} & 69.1 & 70.3 & \textbf{72.6} \\
Mucous plugging & 88 & 54.6 & 60.7 & 61.9 & 46.2 & 70.3 & \underline{70.4} & 63.2 & \textbf{73.1} \\
Tree-in-bud & 66 & 49.3 & 61.9 & 71.5 & 59.1 & \underline{84.8} & 83.2 & 79.1 & \textbf{90.0} \\
\bottomrule
\end{tabular}
\end{table}

\begin{table}[tbp]
\centering
\caption{\textbf{Per-Question AUROC on RefCT, Continued.} Continuation of \cref{tab:refct_rate93_a}.}
\label{tab:refct_rate93_b}
\scriptsize
\setlength{\tabcolsep}{1.6pt}
\renewcommand{\arraystretch}{0.92}
\begin{tabular}{@{}lrccccccc|c@{}}
\toprule
Question & Pos. & \rotatebox{90}{CT-CLIP~\cite{hamamci2026generalist}} & \rotatebox{90}{Jolia-[CLS]~\cite{khlaut2026jolia}} & \rotatebox{90}{Pillar-0~\cite{agrawal2025pillar0}} & \rotatebox{90}{SPECTRE~\cite{claessens2026scaling}} & \rotatebox{90}{RadFinder\textsuperscript{\S}~\cite{ging2026learning}} & \rotatebox{90}{FlexiCT~\cite{li2026universal}} & \rotatebox{90}{COLIPRI~\cite{wald2026comprehensive}} & \rotatebox{90}{\method} \\
\midrule
\multicolumn{10}{@{}l}{\textit{Interstitial lung disease}} \\
Reticulation & 353 & 57.2 & 59.9 & 61.1 & 61.2 & 69.7 & \textbf{70.7} & 70.1 & \underline{70.7} \\
Mosaic attenuation & 12 & 58.0 & 62.8 & 48.7 & 53.3 & 69.1 & 66.4 & \underline{76.0} & \textbf{86.2} \\
Honeycombing & 29 & 65.8 & 56.8 & 68.7 & 82.0 & \underline{97.7} & 97.0 & 96.7 & \textbf{98.6} \\
Interlobular septal thick. & 196 & 59.1 & 76.6 & 76.0 & 49.9 & \underline{79.1} & 68.1 & 70.8 & \textbf{80.0} \\
\multicolumn{10}{@{}l}{\textit{Pleura}} \\
Pleural effusion & 1018 & 82.4 & 82.4 & 92.2 & 81.4 & 94.7 & \textbf{96.5} & 92.0 & \underline{96.0} \\
Pleural thickening & 273 & 51.8 & 47.0 & 53.0 & 46.8 & 57.2 & 56.4 & \underline{59.3} & \textbf{62.5} \\
Hemothorax & 22 & 81.0 & 82.3 & 78.3 & 68.8 & \underline{90.1} & 89.6 & 87.7 & \textbf{91.3} \\
Pneumothorax & 127 & 75.2 & 75.7 & 51.1 & 79.0 & 94.5 & \underline{96.0} & 90.0 & \textbf{96.2} \\
Pleural plaques & 43 & 66.4 & 58.4 & 62.3 & 48.3 & 63.8 & \textbf{70.2} & \underline{68.8} & 67.4 \\
Empyema & 44 & 78.9 & 86.3 & 78.8 & 78.9 & 93.0 & \textbf{96.4} & \underline{95.5} & 93.7 \\
\multicolumn{10}{@{}l}{\textit{Mediastinum}} \\
Mediastinal mass & 151 & 52.8 & 58.0 & 62.7 & 56.5 & 74.7 & \underline{75.7} & 74.3 & \textbf{77.6} \\
Mediast./hilar lymphaden. & 1485 & 57.8 & 54.2 & 68.3 & 44.5 & \textbf{72.2} & 68.8 & 66.0 & \underline{70.8} \\
Hiatal hernia & 125 & 63.1 & 48.9 & 55.4 & 44.0 & 65.5 & \underline{72.0} & 71.0 & \textbf{78.5} \\
Pneumomediastinum & 47 & 67.4 & 75.1 & 62.8 & 78.0 & \underline{92.1} & 91.4 & 87.5 & \textbf{94.5} \\
\multicolumn{10}{@{}l}{\textit{Great vessels}} \\
Aortic aneurysm & 414 & 57.2 & 56.0 & 54.0 & 44.1 & 78.9 & 79.4 & \underline{79.7} & \textbf{87.8} \\
Aberrant subclavian artery & 17 & 41.7 & 34.5 & 53.4 & \underline{60.8} & \textbf{64.6} & 49.0 & 48.7 & 50.1 \\
Aortic atherosclerosis & 1037 & 65.1 & 55.2 & 67.0 & 60.8 & 69.3 & 69.4 & \textbf{76.3} & \underline{73.5} \\
Pulmonary embolism & 144 & 61.4 & 64.4 & 50.7 & 75.5 & \textbf{85.5} & 73.2 & 55.6 & \underline{81.5} \\
\multicolumn{10}{@{}l}{\textit{Bones}} \\
Rib / clavicle fracture & 386 & 59.8 & 56.9 & 60.8 & 52.3 & \underline{61.3} & 59.8 & 60.8 & \textbf{67.1} \\
Spine fracture & 187 & 62.0 & 59.6 & \underline{75.9} & 49.2 & 66.6 & 65.9 & 69.4 & \textbf{77.8} \\
Osteopenia & 408 & 57.5 & 46.8 & 48.1 & 48.9 & 59.8 & 57.6 & \underline{62.1} & \textbf{65.1} \\
Arthritis & 174 & 59.5 & 57.7 & 62.2 & 56.3 & 56.0 & 59.3 & \textbf{69.7} & \underline{66.7} \\
Sternotomy & 272 & 54.7 & 57.6 & 66.3 & 62.7 & 83.3 & 73.5 & \textbf{91.4} & \underline{91.3} \\
Osteolytic lesion & 141 & 58.9 & 60.4 & 60.5 & 50.4 & 69.2 & \underline{70.8} & 60.0 & \textbf{72.5} \\
Osteosclerotic lesion & 350 & 47.7 & 45.6 & 54.2 & 53.2 & 55.3 & \underline{58.3} & 57.0 & \textbf{59.2} \\
\multicolumn{10}{@{}l}{\textit{Breast}} \\
Breast mass & 46 & 55.1 & 32.9 & 41.1 & 47.2 & \underline{66.7} & 54.7 & 66.6 & \textbf{79.0} \\
Breast implant & 10 & 35.5 & 48.3 & 42.9 & 36.3 & \underline{79.3} & 78.7 & 78.6 & \textbf{83.3} \\
Axillary lymphadenopathy & 209 & 45.4 & 53.0 & 62.3 & 52.0 & 65.3 & \textbf{69.7} & 53.4 & \underline{69.3} \\
\multicolumn{10}{@{}l}{\textit{Neck}} \\
Goiter & 257 & 62.2 & 51.7 & 63.4 & 55.1 & \underline{66.4} & 58.6 & 66.3 & \textbf{70.5} \\
Thyroid nodule & 240 & 55.8 & 48.5 & 53.0 & 52.2 & \underline{63.2} & 47.7 & 62.2 & \textbf{66.7} \\
Neck lymphadenopathy & 76 & 45.1 & 54.8 & 58.9 & 49.0 & \underline{66.8} & \textbf{67.3} & 61.2 & 64.3 \\
Carotid atherosclerosis & 91 & 64.6 & 53.7 & 67.3 & 59.7 & 69.5 & 67.4 & \underline{74.5} & \textbf{75.4} \\
\multicolumn{10}{@{}l}{\textit{Upper abdomen}} \\
Liver mass & 295 & 49.3 & 57.7 & 54.5 & 48.3 & \underline{67.7} & 62.4 & 63.6 & \textbf{73.1} \\
Liver cyst & 293 & 44.5 & 58.4 & 51.8 & 52.2 & 61.6 & 65.1 & \underline{65.5} & \textbf{67.3} \\
Fatty liver & 107 & 48.4 & 50.1 & 41.9 & 49.6 & 64.2 & \textbf{78.4} & \underline{75.5} & 69.2 \\
Cirrhosis & 18 & 67.6 & 58.4 & 71.0 & 67.4 & \underline{82.2} & 72.7 & 75.5 & \textbf{89.8} \\
Chronic pancreatitis & 29 & 45.3 & 58.8 & 65.3 & 60.2 & 59.0 & 59.4 & \underline{75.3} & \textbf{76.3} \\
Splenomegaly & 92 & 46.6 & 65.2 & 57.5 & 68.4 & 79.3 & \underline{86.0} & 70.1 & \textbf{90.6} \\
\midrule
Macro (79 questions) &  & 59.4 & 60.7 & 62.5 & 58.1 & 75.0 & \underline{75.1} & 74.9 & \textbf{80.0} \\
\bottomrule
\end{tabular}
\end{table}

\subsection{\ucsf{} In-House: Photon-Counting CT Subset}
\label{sec:suppl_ucsf}
The \methodctr entries of \cref{tab:external,tab:ucsf_pcct} on this set come from the checkpoint trained with the 18 coarse prompts only (\cref{sec:suppl_design_ablations}).

The 135 photon-counting studies are those whose DICOM header names a Siemens NAEOTOM Alpha.
Photon-counting CT is not known to be represented in our training data: the scanners recorded in the CT-RATE metadata are conventional energy-integrating CT, and Merlin~\cite{blankemeier2026merlin} (2012-2018) and INSPECT~\cite{huang2023inspect} (2000-2021) were collected before or at its clinical introduction in 2021.
These studies therefore test the encoder on a scanner technology not known to be represented in training.

\Cref{tab:ucsf_pcct} splits \ucsf{} in-house into the 135 photon-counting studies and the other 312 (the 20 remaining dedicated chest CT, from GE and Philips scanners, and the 292 cropped scans).
The two subsets also differ in anatomical coverage, slice spacing and report completeness: all photon-counting studies have a slice spacing of at most 1.5\,mm and 3 of them have no impression, against 112 of the other 312. Their difference therefore cannot be attributed to the scanner technology alone.
One of our models gives the best value in all seven columns on the other studies and in four of the seven on the photon-counting studies; this subset is small, so the leading models differ there by only one or two studies.
\begin{table*}[t]
\centering
\caption{\textbf{\ucsf{} In-House Split by Scanner}: the 135 photon-counting CT studies and the 312 other studies. Retrieval is computed within each subset (135 or 312 candidates), so Recall@K is comparable between rows but not between the subsets or with \cref{tab:external}; AUC is comparable. T$\to$I / I$\to$T: text-to-image / image-to-text retrieval, Recall@K (\%); AUC: prompt classification, macro AUROC (\%), over 17 abnormalities on the photon-counting subset (peribronchial thickening has no positive study) and 18 on the other subset. Pillar-0 not reported, as in \cref{tab:external}. Last block: our models. Best in \textbf{bold}, second best \underline{underlined}.}
\label{tab:ucsf_pcct}
\scriptsize
\setlength{\tabcolsep}{2.5pt}
\begin{tabular}{@{}p{2.2cm}*{3}{>{\centering\arraybackslash}p{\dimexpr(\textwidth-2.45cm-70pt)/14-2\tabcolsep\relax}}@{\hspace{\dimexpr2\tabcolsep+14pt\relax}}*{3}{>{\centering\arraybackslash}p{\dimexpr(\textwidth-2.45cm-70pt)/14-2\tabcolsep\relax}}@{\hspace{\dimexpr2\tabcolsep+14pt\relax}}>{\centering\arraybackslash}p{\dimexpr(\textwidth-2.45cm-70pt)/14-2\tabcolsep\relax}@{\hspace{\dimexpr2\tabcolsep+14pt\relax}}*{3}{>{\centering\arraybackslash}p{\dimexpr(\textwidth-2.45cm-70pt)/14-2\tabcolsep\relax}}@{\hspace{\dimexpr2\tabcolsep+14pt\relax}}*{3}{>{\centering\arraybackslash}p{\dimexpr(\textwidth-2.45cm-70pt)/14-2\tabcolsep\relax}}@{\hspace{\dimexpr2\tabcolsep+14pt\relax}}>{\centering\arraybackslash}p{\dimexpr(\textwidth-2.45cm-70pt)/14-2\tabcolsep\relax}@{}}
\toprule
 & \multicolumn{7}{c}{Photon-counting CT (135)} & \multicolumn{7}{c}{Other CT (312)} \\
\cmidrule(lr){2-8}\cmidrule(lr){9-15}
 & \multicolumn{3}{c}{T$\to$I} & \multicolumn{3}{c}{I$\to$T} & & \multicolumn{3}{c}{T$\to$I} & \multicolumn{3}{c}{I$\to$T} & \\
\cmidrule(lr){2-4}\cmidrule(lr){5-7}\cmidrule(lr){9-11}\cmidrule(lr){12-14}
Method & R@5 & R@10 & R@50 & R@5 & R@10 & R@50 & AUC & R@5 & R@10 & R@50 & R@5 & R@10 & R@50 & AUC \\
\midrule
CT-CLIP~\cite{hamamci2026generalist} & 22.96 & 37.78 & 77.04 & 18.52 & 32.59 & 75.56 & 63.19 & 6.73 & 10.26 & 30.45 & 8.33 & 14.10 & 31.41 & 66.84 \\
Jolia-[CLS]~\cite{khlaut2026jolia} & 23.70 & 37.04 & 76.30 & 26.67 & 35.56 & 71.11 & 62.08 & 7.05 & 12.82 & 33.65 & 5.45 & 12.18 & 31.09 & 65.24 \\
SPECTRE~\cite{claessens2026scaling} & 32.59 & 48.89 & 81.48 & 33.33 & 40.74 & 81.48 & 56.33 & 11.22 & 15.06 & 45.19 & 8.65 & 15.38 & 43.59 & 47.77 \\
RadFinder~\cite{ging2026learning} & 60.00 & 68.89 & 94.81 & 57.78 & 71.85 & 94.81 & \textbf{79.44} & 29.49 & \underline{39.74} & 62.82 & 29.81 & 38.78 & 64.42 & \underline{81.42} \\
FlexiCT~\cite{li2026universal} & 66.67 & 72.59 & 97.04 & \underline{67.41} & \textbf{78.52} & \underline{97.04} & 76.92 & 27.88 & 37.50 & 63.46 & 25.64 & 32.69 & 61.22 & 79.72 \\
COLIPRI~\cite{wald2026comprehensive} & 63.70 & \textbf{78.52} & 97.04 & 63.70 & 75.56 & 94.81 & 74.33 & 26.60 & 35.90 & \underline{64.10} & 26.60 & 39.10 & 66.35 & 81.33 \\
\midrule
\methodctr & 57.04 & 67.41 & \textbf{98.52} & 53.33 & 69.63 & 96.30 & 77.17 & 19.55 & 29.81 & 57.05 & 23.72 & 33.01 & 56.09 & \textbf{84.72} \\
\methodct & \textbf{68.15} & 75.56 & \underline{97.78} & 66.67 & 76.30 & \textbf{97.78} & \underline{78.43} & \underline{30.13} & 38.14 & 62.82 & \underline{32.69} & \textbf{43.59} & \underline{66.67} & 80.50 \\
\method & \underline{67.41} & \underline{77.78} & 94.07 & \textbf{70.37} & \underline{77.04} & 96.30 & 77.48 & \textbf{33.33} & \textbf{40.38} & \textbf{68.27} & \textbf{33.97} & \underline{42.95} & \textbf{67.95} & 80.89 \\
\bottomrule
\end{tabular}
\end{table*}

\section{Report Generation}
\label{sec:suppl_report_gen}

\subsection{Setup}
\label{sec:suppl_report_gen_setup}
\parag{Data and Targets.}
The report generator is trained on the CT-report pairs of CT-RATE~\cite{hamamci2026generalist}, INSPECT~\cite{huang2023inspect} and Merlin~\cite{blankemeier2026merlin} (\cref{sec:training_data}) and evaluated on the CT-RATE validation volumes against the original Findings and Impression.
The training set differs from pretraining in two points: CT-RATE excludes the 752 volumes that the dataset lists as not covering the chest (46{,}394 of 47{,}146 volumes), and Merlin excludes 11 overlong reports, which leaves 80{,}590 volumes.
In the recipes with the abnormality list (\cref{tab:abl_report_generation}), the target of every CT-RATE report is prefixed with the list of its positive abnormalities among the 18 coarse classes, so that the model first predicts which abnormalities are present and then describes them in the report.
The list is removed before scoring.
Missing report sections receive no loss.

\parag{Prompt.}
The visual tokens come first, followed by one instruction that is shared by the three datasets: ``Generate the CT report for this scan. Use exactly this format:'', then the skeleton ``Findings: \{findings\} Impression: \{impression\}''.
In the recipes with the abnormality list, the instruction adds ``First list the positive findings, then write the report.'', and the skeleton starts with ``\textless answer\textgreater\{positive findings\}\textless/answer\textgreater''; the list names the positive classes in a fixed order, or ``None'' when there is none.

\parag{Baselines and Evaluation Protocols.}
We compare with the CT report generators of \cref{tab:report_generation} in two ways, depending on what is public.
Among the generators with public weights, we re-run CT-CHAT~\cite{hamamci2026generalist}, Astra~\cite{wang2026astra} and NV-Reason-CT~\cite{myronenko2026nvreason} with the authors' weights and official inference code, without retraining; \cref{tab:abl_report_generation,tab:report_generation_1564} give our evaluation.
The other methods cannot be run on our test set, as a complete public release of trained weights, inference code and preprocessing was not available to us~\cite{hamamci2024ct2rep,liu2026mimicking,tian2026diffvp,harsy2026nnfoundation,fang2026unleashing,liang2026beyond,mayelasserre2026generating,suprijadi2026resolution}; \cref{tab:report_generation} lists the paper numbers of these methods, and \cref{tab:report_generation_1564} repeats them with five further methods and the micro and weighted CE-F1.

Three reported results use additional information: Mimicking Rad.~\cite{liu2026mimicking} adds clinical metadata at test time, DiffVP~\cite{tian2026diffvp} is scored against region-level references with a normal reference CT pool and a classifier hint at test time, and Astra~\cite{wang2026astra} reports scores against its rewritten references.
Astra is trained on author-normalized reports, so its BLEU-4 and ROUGE-L against the original reports are low.
Its clinical content is reproduced: the paper reports a micro CE-F1 of 55.0, and we obtain 55.5 on the same 1{,}564 volumes.

\parag{Metrics.}
Because lexical overlap can disagree with human judgement and miss clinically important details~\cite{liu2024systematic,li2025srrgbench}, we score the clinical content with the clinical efficacy F1 (CE-F1) besides the wording with BLEU-4 and ROUGE-L, and apply one protocol to all reports.
Clinical efficacy uses the official RadBERT labeler (512-token truncation, threshold 0.5) and the F1 over the 18 abnormalities against the official labels.
Macro CE-F1, our main metric, averages the per-class F1, whereas micro CE-F1 pools true / false positives and false negatives over the classes.
The tables report macro CE-F1; a paper-reported value is marked when the paper or its released code states micro (\textsuperscript{m}) or states neither (\textsuperscript{u}).
BLEU-4 and ROUGE-L come from the COCO caption evaluation code~\cite{chen2015microsoft} on the lower-cased Findings + Impression without section headers, following the public implementation of AdaRAG-CT~\cite{liang2026beyond}.
As for retrieval, we compute the metrics on both CT-RATE pools (\cref{sec:metrics}): \cref{tab:abl_report_generation} and our row of \cref{tab:report_generation} report all 3{,}039 volumes, \cref{tab:abl_report_generation_1564} the 1{,}564 volumes with one reconstruction per scan, and \cref{tab:report_generation_1564} both.
These offline scores do not assess how reliably a model assists in interactive clinical use~\cite{du2026physassistbench}.

\parag{Training and Decoding.}
Besides the 3{,}375 visual tokens of the patch grid, the LLM receives the global image feature as one more token placed first (3{,}376 in total).
\Cref{tab:training_settings} lists the frozen-encoder recipe: the first stage trains the connector for one epoch, and the second trains the connector and LoRA adapters on the LLM for 10 epochs, with the image encoder frozen.
The two fine-tuning variants, the last two rows of \cref{tab:abl_report_generation}, differ from it only in the second stage.
With encoder fine-tuning, the second stage also trains all weights of the image encoder ($5\times10^{-5}$, layer-wise decay 0.9), besides the connector and the LLM LoRA as before.
With full LLM fine-tuning, it trains in addition the transformer layers of the LLM ($10^{-5}$; word embeddings and output layer frozen) in place of the LoRA adapters.
In both variants the second stage runs for 5 epochs (3{,}150 steps) of the same 10-epoch cosine schedule, on 64 MI250X GPUs instead of 32.
Reports are decoded greedily.

\subsection{Results on One Reconstruction per Scan}
\label{sec:suppl_report_generation_1564}
The main text reports report generation on all 3{,}039 CT-RATE~\cite{hamamci2026generalist} validation volumes. \Cref{tab:abl_report_generation_1564} gives the results of \cref{tab:abl_report_generation} on the 1{,}564 volumes with one reconstruction per scan, and \cref{tab:report_generation_1564} gives the paper numbers of all methods, with our evaluation of the three re-evaluated generators and \methodvlm on both pools. The ranking matches across pools; the macro CE-F1 moves at most 0.4.

\begin{table}[tb]
\centering
\caption{\textbf{Report Generation under Our Protocol} on the 1{,}564 CT-RATE validation volumes with one reconstruction per scan (companion of \cref{tab:abl_report_generation}). Rows and metrics as in \cref{tab:abl_report_generation}. \textsuperscript{\dag}As in \cref{tab:abl_report_generation}. Best in \textbf{bold}, second best \underline{underlined}.}
\label{tab:abl_report_generation_1564}
\footnotesize
\setlength{\tabcolsep}{3pt}
\resizebox{\columnwidth}{!}{%
\newcolumntype{H}{@{}>{\setbox0\hbox\bgroup}c<{\egroup}}
\begin{tabular}{@{}llccccHc@{}}
\toprule
 & & \multicolumn{3}{c}{CE} & & & \\
\cmidrule(lr){3-5}
Method & \shortstack{Post-\\training} & Precision & Recall & F1 & BLEU-4 & METEOR & ROUGE-L \\
\midrule
\multicolumn{8}{l}{\textit{Evaluated by us}} \\
CT-CHAT~\cite{hamamci2026generalist} & - & 39.1 & 14.4 & 17.0 & 21.7 & 19.9 & 35.1 \\
Astra\textsuperscript{\dag}~\cite{wang2026astra} & GRPO & 58.2 & 45.0 & 49.0 & 4.0 & 10.1 & 14.5 \\
NV-Reason-CT~\cite{myronenko2026nvreason} & GRPO & \textbf{67.3} & 58.7 & \textbf{62.3} & 12.3 & 16.9 & 22.0 \\
\midrule
\multicolumn{8}{l}{\textit{\methodvlm, supervised fine-tuning}} \\
Frozen image encoder & - & 57.1 & 50.8 & 53.6 & 23.4 & 22.6 & 34.4 \\
+ Abnormality list & - & 58.1 & 60.2 & 58.7 & 25.2 & 23.0 & 35.5 \\
+ Encoder fine-tuning & - & 58.5 & \underline{61.1} & 59.3 & \textbf{26.2} & \textbf{23.5} & \textbf{36.8} \\
+ Full LLM fine-tuning & - & \underline{58.9} & \textbf{62.5} & \underline{60.3} & \underline{25.9} & \textbf{23.5} & \underline{36.6} \\
\bottomrule
\end{tabular}}
\end{table}

\begin{table*}[tb]
\centering
\caption{\textbf{Report Generation on CT-RATE} (extends \cref{tab:report_generation} with the preprint date, the vision encoder, the LLM and the micro and weighted CE-F1). Upper block: numbers reported in the papers, for the methods of \cref{tab:report_generation} and five further methods (\textsuperscript{\dag}). Middle and lower blocks: our evaluation on all 3{,}039 validation volumes and on the 1{,}564 volumes (one reconstruction per scan); last row of each: our model. Preprint: month of the first arXiv version, or of the conference version if there is none. F: Findings; I: Impression; Region: region-level findings. n/r: not reported. \textsuperscript{u}Not stated in the paper (macro or micro for CE-F1, n-gram order for BLEU). \textsuperscript{a}Additional test-time inputs or modified reference reports (\cref{sec:suppl_report_gen_setup}). \textsuperscript{b}Computed from the per-class F1. \textsuperscript{c}Trained on author-normalized reports and scored here against the original reports (\cref{sec:suppl_report_gen_setup}). \textsuperscript{d}Llama 3.1 8B configuration of the CT-CHAT paper, which reports BLEU-1 but no BLEU-4. \textsuperscript{e}Frozen image encoder; generates Findings only and is evaluated on the official validation set without its head CT scans, so its text metrics are not comparable with those of the other rows. Best in \textbf{bold}, second best \underline{underlined} within each of our blocks.}
\label{tab:report_generation_1564}
\footnotesize
\setlength{\tabcolsep}{2.3pt}
\newcolumntype{H}{@{}>{\setbox0\hbox\bgroup}c<{\egroup}}
\begin{tabular}{@{}lclllllccHccc@{}}
\toprule
 & & & & & & & & & & \multicolumn{3}{c}{CE-F1} \\
\cmidrule(l){11-13}
Method & Preprint & Vision encoder & LLM & \shortstack{Post-\\training} & \shortstack{Eval.\\volumes} & \shortstack{Report\\format} & BLEU-4 & ROUGE-L & METEOR & macro & micro & weighted \\
\midrule
\multicolumn{13}{@{}l}{\textit{Reported in the papers}} \\
CT2Rep~\cite{hamamci2024ct2rep} & 2024.03 & 3D ViT & Transformer decoder & - & n/r & F & 36.9 & 45.9 & 29.5 & 53.4 & - & - \\
CT-CHAT\textsuperscript{d}~\cite{hamamci2026generalist} & 2024.03 & CT-CLIP ViT & Llama-3.1-8B & - & $\approx$3k & F+I & - & 33.4 & 21.7 & 18.4 & - & - \\
Mimicking Rad.\textsuperscript{a}~\cite{liu2026mimicking} & 2026.09 & CT-ViT & 2$\times$Llama-3.2-3B & GRPO & 1{,}564 & F & 30.5 & 39.6 & 48.1 & 41.5\textsuperscript{u} & - & - \\
DiffVP\textsuperscript{a}~\cite{tian2026diffvp} & 2026.03 & ResNet-18 & LLaMA-2-7B & - & 1{,}564 & Region & 34.3 & 32.3 & 47.4 & - & 42.1 & - \\
nnFoundation-ViT~\cite{harsy2026nnfoundation} & 2026.09 & Primus & Qwen2.5-VL-3B & - & n/r & n/r & 31.7\textsuperscript{u} & - & - & 43.7\textsuperscript{u} & - & - \\
AbSteer~\cite{fang2026unleashing} & 2026.03 & InternViT (2D) & InternVL3 & DPO & 3{,}039 & n/r & 23.6 & 40.5 & 44.1 & 47.7 & 54.6 & 52.8 \\
AdaRAG-CT~\cite{liang2026beyond} & 2026.03 & CT-CLIP + ViSD & Llama-3.1-8B & - & 2{,}987 & F+I & 24.2 & 35.4 & 24.6 & 41.5\textsuperscript{b} & - & 48.0 \\
CLarGen~\cite{mayelasserre2026generating} & 2026.05 & HLIP & MedGemma-27B & - & n/r & F+I & 20.8 & 29.8 & 33.5 & 48.6 & - & - \\
Astra\textsuperscript{a}~\cite{wang2026astra} & 2026.05 & Merlin ResNet & Qwen2.5-VL-7B & GRPO & 1{,}564 & F & 25.0 & 44.1 & 24.0 & - & 55.0 & - \\
Res.\ Meets Red.~\cite{suprijadi2026resolution} & 2026.08 & Curia (2D) & Gemma-3-4B & - & 1{,}564 & F & 20.3 & 28.0 & 23.5 & 49.5 & - & - \\
NV-Reason-CT~\cite{myronenko2026nvreason} & 2026.09 & Primus (COLIPRI) & Qwen3.5-4B & GRPO & 3{,}002 & F+I & 11.5 & 21.4 & 19.2 & 59.2 & - & - \\
RAD3D-Prefix\textsuperscript{\dag}~\cite{sharma2026revisiting} & 2026.06 & CT-CLIP ViT & 1B & - & 3{,}039 & F & 27.8 & 41.9 & 46.9 & - & - & - \\
BTB3D\textsuperscript{\dag}~\cite{hamamci2025better} & 2025.10 & BTB3D tokenizer & Llama-3.1-8B & - & 1{,}304 pat. & F+I & 21.3 & - & 22.3 & 25.8 & - & - \\
U-VLM\textsuperscript{\dag}~\cite{shi2026uvlm} & 2026.02 & nnU-Net ResEnc & 0.1B decoder & - & n/r & n/r & 25.6 & - & - & 41.4 & - & - \\
Ker-VLJEPA-3B\textsuperscript{\dag}~\cite{bumgardner2026curriculum} & 2026.03 & LeJEPA ViT-L (2D) & 3B & - & 2{,}984 & F & - & - & - & 42.9 & - & - \\
COLIPRI-CRM\textsuperscript{\dag e}~\cite{wald2026comprehensive} & 2025.10 & Primus & Qwen2.5 (1B) & - & n/r & F & 45.2 & 55.2 & 57.8 & 44.9 & 51.0 & - \\
\midrule
\multicolumn{13}{@{}l}{\textit{Evaluated by us on all 3{,}039 validation volumes (as in \cref{tab:abl_report_generation})}} \\
CT-CHAT~\cite{hamamci2026generalist} & 2024.03 & CT-CLIP ViT & Llama-3.1-8B & - & 3{,}039 & F+I & \underline{21.4} & \underline{34.9} & 19.8 & 16.7 & 26.3 & 22.5 \\
Astra\textsuperscript{c}~\cite{wang2026astra} & 2026.05 & Merlin ResNet & Qwen2.5-VL-7B & GRPO & 3{,}039 & F & 4.1 & 14.7 & 10.2 & 48.7 & 55.0 & 53.2 \\
NV-Reason-CT~\cite{myronenko2026nvreason} & 2026.09 & Primus (COLIPRI) & Qwen3.5-4B & GRPO & 3{,}039 & F+I & 12.4 & 22.0 & 16.9 & \textbf{62.7} & \textbf{66.5} & \textbf{66.0} \\
\methodvlm & - & ULTRA & Qwen3.5-9B & - & 3{,}039 & F+I & \textbf{25.7} & \textbf{36.5} & 23.5 & \underline{60.2} & \underline{63.3} & \underline{63.0} \\
\midrule
\multicolumn{13}{@{}l}{\textit{Evaluated by us on 1{,}564 validation volumes (one reconstruction per scan)}} \\
CT-CHAT~\cite{hamamci2026generalist} & 2024.03 & CT-CLIP ViT & Llama-3.1-8B & - & 1{,}564 & F+I & \underline{21.7} & \underline{35.1} & 19.9 & 17.0 & 26.3 & 22.6 \\
Astra\textsuperscript{c}~\cite{wang2026astra} & 2026.05 & Merlin ResNet & Qwen2.5-VL-7B & GRPO & 1{,}564 & F & 4.0 & 14.5 & 10.1 & 49.0 & 55.5 & 53.6 \\
NV-Reason-CT~\cite{myronenko2026nvreason} & 2026.09 & Primus (COLIPRI) & Qwen3.5-4B & GRPO & 1{,}564 & F+I & 12.3 & 22.0 & 16.9 & \textbf{62.3} & \textbf{66.2} & \textbf{65.7} \\
\methodvlm & - & ULTRA & Qwen3.5-9B & - & 1{,}564 & F+I & \textbf{25.9} & \textbf{36.6} & 23.5 & \underline{60.3} & \underline{63.2} & \underline{63.0} \\
\bottomrule
\end{tabular}
\end{table*}

\subsection{Abnormality Information in Image Features and Generated Reports}
\label{sec:suppl_readout}
\begin{table}[tb]
\centering
\caption{\textbf{Abnormality Information in Image Features and Generated Reports} for the 18 CT-RATE abnormalities, from the \method image encoder (1{,}564 validation scans; macro AUROC and macro F1, \%). Upper block: probes trained on the 18 labels of the training split, with the encoder frozen except in the row marked fine-tuned, where all encoder parameters are trained with the probe. Lower block: prompt classification by the pretrained \method, and the reports generated by \methodvlm; frozen / fine-tuned refers to the image encoder. Generated report: F1 only, as the labeler gives near-binary scores. Details in \cref{sec:suppl_readout}.}
\label{tab:readout}
\footnotesize
\setlength{\tabcolsep}{3pt}
\begin{tabular}{@{}llcc@{}}
\toprule
Method & Input & AUROC & F1 \\
\midrule
\multicolumn{4}{@{}l}{\textit{Probes trained on the 18 labels}} \\
Linear probe & global, pre-projection & 88.2 & 62.3 \\
Attention probe & 3{,}375 pooled tokens & 88.0 & 61.6 \\
Attention probe & 27{,}000 patch tokens & 88.2 & 62.1 \\
Attention probe (fine-tuned) & 27{,}000 patch tokens & 87.4 & 61.2 \\
\midrule
\multicolumn{4}{@{}l}{\textit{\method and \methodvlm}} \\
Prompt classification & global, post-projection & 87.5 & 59.5 \\
Report (frozen) & 3{,}376 visual tokens & - & 58.7 \\
Report (fine-tuned) & 3{,}376 visual tokens & - & 60.3 \\
\bottomrule
\end{tabular}
\end{table}

We assess how much information on the 18 CT-RATE~\cite{hamamci2026generalist} abnormalities the pretrained \method image encoder carries, and how much of it the reports generated by \methodvlm convey (\cref{tab:readout}).

\parag{Probes and Model Predictions.}
Three probes are trained on the 18 labels of the CT-RATE training split with the encoder frozen.
The linear probe uses the global feature of \cref{sec:method_report_generation}, taken before the projection head.
The two attention probes have one learned query per abnormality and attend either to all 27{,}000 patch tokens or to these tokens averaged in $2\times2\times2$ blocks (3{,}375 tokens, the grid of the visual tokens of the LLM).
As a check, a fourth run trains the attention probe on all patch tokens together with all encoder parameters (fine-tuned in \cref{tab:readout}).
The probe thresholds are selected per abnormality on a held-out tenth of the training patients.

We compare the probes with the prompt classification of \method (protocol of \cref{tab:main}; positive when the image is closer to the positive prompt) and with the RadBERT labels of the reports generated by \methodvlm (\cref{tab:abl_report_generation_1564}).
All rows are scored on the same 1{,}564 validation scans (\cref{tab:report_generation_1564}).
The probes are trained on the scans whose labels the prompt loss used, so we compare validation numbers only; the probe F1 uses the selected thresholds, and the report F1 those of the labeler.

\parag{Global Feature versus Patch Tokens.}
The attention probes do not outperform the linear probe on the global feature: all three reach about 62 macro F1 and 88 AUROC.
The fine-tuned run does not improve the results either (61.2 F1 and 87.4 AUROC).
The training loss keeps falling while the held-out AUROC stops improving, and the same labels already supervised the prompt loss in pretraining, which points to overfitting rather than to new features.

\parag{Transfer to Generated Reports.}
The probes on the frozen encoder give an estimate of the ceiling of report generation with this encoder frozen, as a report can only state what can be read from the image features.
With the image encoder frozen and the abnormality list, the reports generated by \methodvlm reach 58.7 macro F1, 3.6 points below the linear probe.
Fine-tuning the image encoder and the LLM raises this to 60.3, still below the probes (\cref{tab:abl_report_generation_1564}).
NV-Reason-CT~\cite{myronenko2026nvreason}, which fine-tunes the whole model end to end and adds reasoning traces and GRPO, reaches 62.3 on the same scans (\cref{tab:report_generation_1564}).
These results motivate improving the image representations.

\subsection{Example Generated Reports}
\label{sec:suppl_report_examples}
\definecolor{rgok}{RGB}{11,107,46}
\definecolor{rgbad}{RGB}{164,0,29}
\providecommand{\rgok}[1]{\textcolor{rgok}{#1}}
\providecommand{\rgbad}[1]{\textcolor{rgbad}{\textit{#1}}}
\providecommand{\rgcase}[1]{\multicolumn{3}{@{}l@{}}{\textbf{#1}}\\[1pt]}
\providecommand{\rglabels}[1]{{\color{gray}Labels: #1 abnormalities}\newline}
\providecommand{\rgcount}[3]{{\color{gray}RadBERT: #1 found, #2 false, #3 missed}\newline}
\begin{figure*}[p]
\centering
\scriptsize
\setlength{\tabcolsep}{4pt}
\renewcommand{\arraystretch}{1.05}
\begin{tabular}{@{}p{0.32\textwidth}p{0.32\textwidth}p{0.32\textwidth}@{}}
\toprule
\textbf{Reference report} & \textbf{\methodvlm} & \textbf{NV-Reason-CT~\cite{myronenko2026nvreason}} \\
\midrule
\rgcase{(a) valid\_685\_a\_1, selected.}
\rglabels{10}
\ldots{} \textbf{Heart size increased.} \ldots{} \textbf{Sliding type hiatal hernia} is observed at the lower end of the esophagus. \textbf{Lymph nodes with short axes below 1 cm} \ldots{} \textbf{Subcentimetric effusion was observed in both pleural spaces.} \textbf{Ground glass densities}, \textbf{peribronchial thickenings} in both lungs and low density ground glass \textbf{consolidation area} were observed in the right lung middle lobe lateral segment. \ldots{} \textbf{pleuroparenchymal fibrotic bands} \ldots{} \textbf{band atelectatic changes} \ldots{} \textbf{A pleural-based nodule measuring 15x11mm} \ldots
&
\rgcount{8}{0}{2}
\rgok{CTO slightly increased in favor of the heart.} \ldots{} \rgok{several lymph nodes are observed} \ldots{} \rgok{there are ground-glass-like density increases} \ldots{} \rgok{and a consolidative parenchyma area with air bronchograms in the middle lobe.} \rgok{There are pleuroparenchymal sequelae changes in the middle lobe.} \rgok{Thickening of the peribronchovascular sheath is observed.} \rgok{There is a smear-like pleural effusion in the right lung.} \ldots{} \rgok{There is a 3 mm diameter nodule in the lingular segment.} \ldots{} \rgbad{a decrease in density consistent with hepatosteatosis is observed in the liver.} \ldots
&
\rgcount{4}{3}{6}
\rgbad{There are diffuse emphysematous changes in both lungs.} \rgok{Ground-glass areas are observed in the middle lobe and lower lobe of the right lung} \ldots{} \rgok{There are tiny nodules in both lungs.} \ldots{} \rgbad{No pleural effusion or pneumothorax.} \ldots{} \rgok{There are small lymph nodes in the mediastinum and hilar regions.} \ldots{} \rgbad{Heart contour and size are normal.} \ldots{} \rgbad{There are atheromatous plaques in the coronary arteries.} \ldots{} \rgbad{There are atheromatous plaques in the aorta.} \ldots{} \rgok{There is a sliding type hiatal hernia at the lower end of the esophagus.}
\\[2pt]\midrule
\rgcase{(b) valid\_301\_a\_1, selected.}
\rglabels{10}
\ldots{} \textbf{Pericardial effusion reaching 1 cm thickness} was observed. \ldots{} \textbf{A sliding type hiatal hernia} was observed at the esophagogastric junction. \textbf{Port chamber} is observed in the left hemithorax. \ldots{} \textbf{A few calcified lymph nodes} that did not reach the mediastinal pathological dimension were observed. \ldots{} \textbf{A pleural effusion} \ldots{} reached approximately 2 cm in the bilateral thickest part. \textbf{Interlobular septal prominence and ground-glass appearance} \ldots{} \textbf{consolidations} \ldots{} \textbf{fibroatelectatic changes} \ldots{} \textbf{Multiple parenchymal nodules} \ldots{} \textbf{Lesions compatible with metastasis} were observed in the T6, T10-T12 and L1 vertebrae, and in the right clavicle.
&
\rgcount{9}{3}{1}
\rgok{A port chamber is observed in the subcutaneous adipose tissue in the left hemithorax.} \ldots{} \rgok{Minimal pericardial effusion is observed.} \ldots{} \rgbad{Millimetric atheroma plaque is observed in the aorta.} \rgok{There are multiple lymph nodes in the mediastinum and hilar regions} \ldots{} \rgok{Sliding type hiatal hernia is observed at the esophagogastric junction.} \rgok{Bilateral minimal pleural effusion} \ldots{} \rgok{Diffuse interlobular septal thickening}, \rgbad{peribronchial thickening} and \rgok{ground-glass appearance} are observed in both lungs. In addition, \rgok{consolidations are observed} \ldots{} \rgok{There are millimetric nodules in both lungs.} \ldots{} \rgbad{No lytic-destructive lesions were detected in the bone structures} \ldots
&
\rgcount{4}{1}{6}
\rgok{Port chamber in the subcutaneous adipose tissue in the left hemithorax.} \ldots{} \rgok{Consolidation areas are present in both lungs} \ldots{} \rgok{Bilateral interlobular septal thickening is present} \ldots{} \rgok{Linear atelectasis is present in both lungs.} \ldots{} \rgok{Bilateral pleural effusion, more prominent on the right.} \ldots{} \rgok{Minimal pericardial effusion.} \ldots{} \rgbad{No esophageal abnormality.} \ldots{} \rgbad{No lytic-destructive thoracic osseous lesion} \ldots
\\[2pt]\midrule
\rgcase{(c) valid\_1227\_a\_1, random.}
\rglabels{2}
\ldots{} \textbf{The cardiothoracic index increased in favor of the heart.} \ldots{} \textbf{More prominent mosaic attenuation is observed in the lower lobes of both lung parenchyma} \ldots{} a \textbf{hypodense nodular lesion compatible with a 11 mm diameter (segment 2) cyst in the lateral segment of the liver left lobe.} \ldots{} \textbf{left-facing scoliotic angulation} is observed. \ldots
&
\rgcount{1}{3}{1}
Mediastinal main vascular structures, \rgbad{heart contour, size are normal.} \ldots{} \rgok{There are mosaic density differences in both lungs, more prominent in the lower lobes.} \rgbad{There are sequelae fibrotic changes in the upper lobe apex.} \rgbad{A millimetric calcific nodule was observed in the upper lobe of the right lung.} \rgbad{A 27 mm cortical hypodense lesion was observed in the middle part of the left kidney (cyst?).} \rgok{S-shaped scoliosis was observed in the thoracic vertebrae.} \ldots{} \rgbad{Hiatal hernia.}
&
\rgcount{2}{2}{0}
\rgok{Mosaic attenuation is observed in both lung parenchyma.} \rgbad{Pleuroparenchymal sequelae densities are observed in the apex of both lungs.} No mass, nodule, or infiltration was detected in both lungs. \ldots{} Tiny right upper paratracheal lymph node is observed. No pathological lymphadenopathy was detected in the mediastinum. \ldots{} \rgok{Heart size is slightly increased.} \ldots
\\[2pt]\midrule
\rgcase{(d) valid\_364\_a\_1, random.}
\rglabels{6}
\ldots{} \textbf{Pulmonary trunk calibration is 30 mm. It is wider than normal.} \ldots{} \textbf{The aortic arch calibration is 33 mm. It is wider than normal.} \ldots{} \textbf{lymph nodes in the mediastinum, the largest of which is in the subcarinal area and with dimensions of 23x11 mm} \ldots{} \textbf{diffuse nodular lesions consistent with metastasis} are observed in both lungs. In this ground, there are \textbf{frosted glass-style density increments that tend to coalesce and consolidate} from place to place. \ldots{} \textbf{Band-like fibroatelectatic density increases} in both lungs \ldots{} There is a \textbf{pleural effusion measuring 14 mm on the right and 9 mm on the left} \ldots{} \textbf{findings consistent with metastasis in the bone structure} \ldots
&
\rgcount{3}{2}{3}
\ldots{} \rgbad{Thoracic aorta diameter is normal.} \rgbad{Pericardial effusion, which was 12 mm in the previous examination, was measured up to 5 mm in the current study.} \ldots{} \rgok{there are several lymph nodes with a short axis measuring up to 10 mm.} \ldots{} \rgok{space-occupying lesions are observed in the parenchyma, which tend to merge with each other in multiple numbers and dimensions.} \ldots{} \rgok{there are diffuse ground glass densities in both lungs} \ldots{} \rgok{There is a small amount of pleural effusion in both hemithorax.} \rgok{There are atelectatic changes in the lower lobes of both lungs.} \ldots
&
\rgcount{1}{0}{5}
\rgok{Multiple mass lesions consistent with metastasis are present in both lung parenchyma} \ldots{} \rgok{Bilateral pleural effusions, more prominent on the right.} \ldots{} \rgbad{No enlarged lymph nodes in prevascular, pre-paratracheal, subcarinal, bilateral hilar, or axillary regions.} \ldots{} \rgbad{Normal caliber thoracic aorta.} \ldots{} \rgbad{Bone structures in the study area are unremarkable.} \ldots
\\
\bottomrule
\end{tabular}
\caption{\textbf{Example Generated Reports on CT-RATE.} Excerpts of the reference report and of the reports of \methodvlm and NV-Reason-CT~\cite{myronenko2026nvreason} for four validation scans (\cref{sec:suppl_report_examples}); normal sentences are omitted (\ldots). (a, b) are selected and (c, d) drawn at random. Bold: abnormal findings in the reference report; \textcolor{rgok}{green}: statements consistent with the reference report; \textcolor{rgbad}{\textit{red italic}}: statements absent from or contradicting it (highlighting LLM-assisted, against the reference report). Counts: RadBERT labels of the generated report against the official labels.}
\label{fig:report_examples}
\end{figure*}

\Cref{fig:report_examples} compares the reports of \methodvlm and NV-Reason-CT~\cite{myronenko2026nvreason} with the reference report on four CT-RATE~\cite{hamamci2026generalist} validation scans, one reconstruction per scan.
Cases (a) and (b) are selected favorable examples, scans with 10 labeled abnormalities of which \methodvlm finds 8 and 9; (c) and (d) are drawn at random from all 1{,}564 scans.
In line with its higher recall and lower precision (\cref{tab:abl_report_generation}), \methodvlm states more abnormalities but also more statements that the reference report does not support, such as a measurement from an earlier examination in (d).

\section{Ablations}
\label{sec:suppl_ablation}

This section details the ablations of the main text.
\Cref{tab:abl_full_ctrate} (\cref{sec:suppl_ablation_full}) is the complete record: it lists every ablation run with all CT-RATE and external metrics, including runs left out of the smaller tables.
The other tables show parts of it: \cref{tab:abl_recipe} (main text) ablates the 3D encoder, the abnormality prompts and the components of the training recipe, \cref{tab:xray_sharing} (main text) the sharing of the two towers in X-ray co-training, and \cref{tab:abl_minus} removes one data source from \method.
The last block of \cref{tab:abl_full_ctrate} adds one component at a time to an earlier full-volume recipe, including visual LoRA vs.\ full fine-tuning.
\Cref{tab:xray_sharing_early} is separate: it compares shared and separate visual projection heads in X-ray co-training with an earlier recipe.

\subsection{Design Ablations}
\label{sec:suppl_design_ablations}
\parag{3D Encodings Compared.}
The encodings of \cref{tab:abl_recipe,tab:training_cost_step} compare full-volume, slice-based and window-based encoding under the same input and backbone; the slice-based and window-based ones follow the designs of prior CT encoders (\cref{tab:encoder_comparison}).
All of them share the input of $480{\times}480{\times}240$ voxels, the 3D patch embedding of $16{\times}16{\times}8$ voxels and therefore the $30{\times}30{\times}30$ token grid, and the DINOv3 ViT-L blocks with LoRA.
They differ in which tokens attend to each other and in how the token features are aggregated.

\textit{Full volume.} \methodbase applies PlaneCycle~\cite{yu2026planecycle} to the whole grid, with blocks that cycle through the three orthogonal planes (\cref{sec:encoder}), and takes the mean class token concatenated with the mean patch token as the volume feature.

\textit{2D slices, full axial plane.} Each of the 30 axial token planes, which covers 8 resampled slices (12\,mm) because of the shared 3D patch embedding, passes through the 24 blocks as an independent 2D image, without exchange between planes.
\textit{Fusion transformer} pools each plane into one vector, its class token concatenated with its mean patch token, and fuses the 30 vectors along depth with a four-layer transformer trained from scratch.
\textit{Averaged, no fusion} instead averages the class tokens and the patch tokens over all planes and concatenates the two, exactly as \methodbase does, so the two differ only in the attention between planes.

\textit{Split into windows, fused by a second transformer.} The grid is split into 27 windows of $10{\times}10{\times}10$ tokens ($160{\times}160{\times}80$ voxels). Each window is encoded separately and pooled into one vector, and the 27 vectors are fused by a four-layer transformer of the same design as above.
Within a window, the tokens attend within their axial plane (\textit{2D slices}), over the whole window (\textit{3D attention}) or with \textit{PlaneCycle}.

Every attention sequence also carries one class token and four register tokens, hence the sequence lengths of 905, 105 and 1{,}005 in \cref{tab:training_cost_step}.

\begin{table}[tb]
\centering
\caption{\textbf{Ablation of the Training Data} of \method: each row removes one data source. Metrics as in \cref{tab:main,tab:external}. Best in \textbf{bold}.}
\label{tab:abl_minus}
\footnotesize
\setlength{\tabcolsep}{2.5pt}
\renewcommand{\arraystretch}{0.9}
\begin{tabular}{l*{7}{c}}
\toprule
 & \multicolumn{3}{c}{CT-RATE} & \begin{tabular}{@{}c@{}}RAD-\\ChestCT\end{tabular} & \multicolumn{3}{c}{CancerVerse} \\
\cmidrule(lr){2-4}\cmidrule(lr){5-5}\cmidrule(lr){6-8}
Model & R@5 & R@10 & AUC & AUC & R@5 & R@10 & AUC \\
\midrule
\method & \textbf{56.71} & \textbf{65.09} & \textbf{87.45} & \textbf{79.81} & \textbf{23.01} & \textbf{31.55} & 78.16 \\
\midrule
w/o X-ray           & 52.81 & 62.15 & 87.21 & 79.47 & 20.41 & 26.76 & 79.50 \\
w/o INSPECT         & 55.24 & 63.94 & 87.05 & 79.12 & 16.26 & 22.37 & 75.94 \\
w/o Merlin          & 55.69 & 64.19 & \textbf{87.45} & 79.28 & 19.36 & 26.53 & \textbf{79.98} \\
\bottomrule
\end{tabular}
\end{table}

\begin{table}[tb]
\centering
\caption{\textbf{Shared or Separate Visual Projection Heads} in X-ray co-training, in an earlier recipe without report sections, cycle-3 PlaneCycle, visual LoRA and false-negative reduction, trained for 20 epochs; the encoders are shared in both rows. CT-RATE text-to-image Recall@K over all 3{,}039 reconstructions at epoch 15; not comparable with \cref{tab:abl_recipe}.}
\label{tab:xray_sharing_early}
\footnotesize
\renewcommand{\arraystretch}{1.15}
\setlength{\tabcolsep}{4pt}
\begin{tabular}{@{}p{3.2cm}*{4}{>{\centering\arraybackslash}p{\dimexpr(\columnwidth-3.2cm-\tabcolsep)/4-2\tabcolsep\relax}}@{}}
\toprule
Visual projection head & R@5 & R@10 & R@50 & R@100 \\
\midrule
Shared & 38.14 & 50.25 & 74.27 & 82.40 \\
One per modality & 37.97 & 48.67 & 72.95 & 81.87 \\
\bottomrule
\end{tabular}
\end{table}

\methodctr in \cref{tab:main,tab:external,tab:abl_recipe} is trained with both the 18 coarse and the 93 fine-grained abnormality prompts.
The exception is its RefCT~\cite{ging2026learning} and \ucsf{} in-house entries in \cref{tab:external}, which come from the checkpoint trained with the 18 coarse prompts only.
On the seven metrics of \cref{tab:abl_recipe}, adding the 93 fine-grained prompts raises the results by 0.2 to 1.4 points; the model with both prompt sets was not evaluated on RefCT or \ucsf{} in-house.

\begin{table*}[tb]
\centering
\caption{\textbf{CT Vision-Language Pretraining Designs in Detail}, extending \cref{tab:encoder_comparison} (shared columns as defined there); training data in \cref{tab:main}, details in \cref{sec:suppl_encoder_tokens}. Sizes are those of VLP training, as $x{\times}y{\times}z$ with $z$ the axial axis. Preprint: first arXiv version (yy.mm; v2 for COLIPRI); Pre-VLP training: training before VLP within each pipeline (-: no additional training; CT SSL: CT self-supervised learning); Spacing: resampled voxel spacing; Regions per vol.: regions encoded per volume in training ($N$: scan-dependent); Encoder input: CT region encoded per pass, before any fusion; Patch size: patch embedding size; Token grid and Patch tokens: patch tokens per axis and in total for one encoder input, without class and register tokens. \textsuperscript{\dag}Initialized from SPECTRE~\cite{claessens2026scaling} (two prior CT training stages).}
\label{tab:encoder_tokens}
\scriptsize
\setlength{\tabcolsep}{2.5pt}
\resizebox{\textwidth}{!}{%
\begin{tabular}{@{}lccccccccccccr@{}}
\toprule
 & & 2D FM & Training & Pre-VLP & Fusion & Regions & Spacing & \multicolumn{2}{c}{Encoder input} & Patch size & Token & Patch \\
\cmidrule(lr){9-10}
Method & Preprint & init. & stages & training & encoder & per vol. & (mm) & (mm) & (voxels) & (voxels) & grid & tokens \\
\midrule
CT-CLIP~\cite{hamamci2026generalist} & 24.03 & \xm & 1 & - & \cm & 24 & $0.75{\times}0.75{\times}1.5$ & $360{\times}360{\times}15$ & $480{\times}480{\times}10$ & $20{\times}20{\times}10$ & $24{\times}24{\times}1$ & 576 \\
Jolia~\cite{khlaut2026jolia} & 26.06 & \xm & 1 & - & \xm & 1 & $1.5{\times}1.5{\times}1.5$ & $288{\times}288{\times}288$ & $192{\times}192{\times}192$ & $6{\times}6{\times}6$ & $32{\times}32{\times}32$ & 32{,}768 \\
Pillar-0~\cite{agrawal2025pillar0} & 25.11 & \xm & 2 & ImageNet & \xm & 1 & $1.25{\times}1.25{\times}1.25$ & $320{\times}320{\times}320$ & $256{\times}256{\times}256$ & $8{\times}8{\times}4$ & $32{\times}32{\times}64$ & 65{,}536 \\
SPECTRE~\cite{claessens2026scaling} & 25.11 & \xm & 2 & CT SSL & \cm & 36 & $0.75{\times}0.75{\times}1.5$ & $96{\times}96{\times}96$ & $128{\times}128{\times}64$ & $16{\times}16{\times}8$ & $8{\times}8{\times}8$ & 512 \\
RadFinder~\cite{ging2026learning} & 26.03 & \xm & 1\textsuperscript{\dag} & -\textsuperscript{\dag} & \cm & $N$ & $0.75{\times}0.75{\times}3.0$ & $96{\times}96{\times}96$ & $128{\times}128{\times}32$ & $16{\times}16{\times}4$ & $8{\times}8{\times}8$ & 512 \\
FlexiCT~\cite{li2026universal} & 26.05 & \xm & 3 & 2-stage CT SSL & \xm & 1 & $1.5{\times}1.5{\times}1.5$ & $240{\times}240{\times}240$ & $160{\times}160{\times}160$ & $8{\times}8{\times}8$ & $20{\times}20{\times}20$ & 8{,}000 \\
COLIPRI~\cite{wald2026comprehensive} & 26.01\textsuperscript{v2} & \xm & 2 & CT SSL & \xm & 1 & $2.0{\times}2.0{\times}2.0$ & $320{\times}320{\times}320$ & $160{\times}160{\times}160$ & $8{\times}8{\times}8$ & $20{\times}20{\times}20$ & 8{,}000 \\
\midrule
\method{} (ours) & - & \cm & 1 & - & \xm & 1 & $0.75{\times}0.75{\times}1.5$ & $360{\times}360{\times}360$ & $480{\times}480{\times}240$ & $16{\times}16{\times}8$ & $30{\times}30{\times}30$ & 27{,}000 \\
\bottomrule
\end{tabular}}
\end{table*}

\subsection{3D Encoder Designs}
\label{sec:suppl_encoder_tokens}
\Cref{tab:encoder_tokens} extends \cref{tab:encoder_comparison} with input geometry and pretraining details.

Among the compared models, only \method directly initializes its image encoder from a released 2D foundation model, DINOv3.
Pillar-0~\cite{agrawal2025pillar0} starts from its own ImageNet classifier, and RadFinder~\cite{ging2026learning} trains only alignment but starts from the trained SPECTRE~\cite{claessens2026scaling}, a 3D CT model.
FlexiCT~\cite{li2026universal} states that it is ``initialized from DINOv3 weights pretrained on ImageNet''; its custom ViT architecture differs from the released DINOv3 models, so their weights cannot be loaded directly, and we do not count it.

The encoder input is the region that the image encoder takes in one forward pass, before any fusion: for a model with a fusion encoder, it is one slice group or window, not the full volume.
One region per volume means no splitting and no fusion: the whole input, which may itself be a crop or a downsampled volume, is encoded in one forward pass.
RadFinder uses as many windows as fit the scan, so $N$ varies.
Patch tokens are counted for one encoder input; this is not the sequence length of a single attention operation (\cref{sec:suppl_cost}).

The sizes in \cref{tab:encoder_tokens} are those of training.
For evaluation, we follow each model's released inference code, which generally uses a center crop of the training size.
Three models define a different evaluation input in their own code or paper: COLIPRI~\cite{wald2026comprehensive} trains on $160^3$ voxels but evaluates on $192^3$, FlexiCT trains on random crops resized to $160^3$ at 1.5\,mm spacing but evaluates on a $160^3$ center crop at 2\,mm, and SPECTRE~\cite{claessens2026scaling} is evaluated at $0.5\times0.5\times1.0$\,mm as in its paper (\cref{sec:suppl_reproduction}).

\subsection{CT Self-Supervision before Alignment}
\label{sec:suppl_ct_ssl}
In an earlier window-based recipe, aligning DINOv3 with the reports directly outperforms adding a self-supervised stage first, on every reported retrieval metric, with and without X-ray co-training (\cref{tab:ct_ssl_early}).

\parag{Experimental Setup.}
The data are CT-RATE~\cite{hamamci2026generalist} only, without the non-chest (mainly head) scans listed by the dataset; the evaluation excludes them as well, giving 1{,}552 validation scans with their first reconstruction.
Each CT volume ($384\times384\times256$ voxels) is split into 36 windows of $128\times128\times64$ voxels.
Each window is encoded by DINOv3 ViT-L lifted to 3D with PlaneCycle~\cite{yu2026planecycle}, whose 3D patch embedding ($16\times16\times8$ voxels) is inflated from the 2D one by averaging it over depth, and a four-layer transformer fuses the window features.

\parag{Self-Supervision versus Direct Alignment.}
In each setting we compare two runs that both start from the lifted DINOv3.
The direct run aligns it with the reports right away, following the direct alignment of \method; its 3D patch embedding is the one inflated from 2D, not yet trained on CT.
The SSL run first adds a CT self-supervised stage and starts the alignment from the teacher weights of that stage.

In the self-supervised stage, the lifted encoder and its 3D patch embedding are trained on the CT-RATE volumes for 50 epochs with the DINO, iBOT and KoLeo objectives, using 2 global crops of $128\times128\times64$ and 8 local crops of $48\times48\times24$ voxels per volume and an EMA teacher.
Because the released DINOv3 weights do not include the self-supervised projection heads, new DINO and iBOT heads are initialized randomly and trained with the encoder frozen for the first epoch; the 3D patch embedding is then trained with half the learning rate.

Both runs are aligned with the reports by SigLIP with a global batch of 128 CT-report pairs, a Qwen3-Embedding-0.6B text encoder with LoRA, full fine-tuning of the image encoder with layer-wise learning-rate decay 0.9, and a peak learning rate of $10^{-4}$ with cosine decay, the image encoder frozen during the warm-up; there is no report augmentation and no abnormality prompt.
Besides the initialization, the runs differ in the length of the alignment: 100 epochs with a 10-epoch warm-up after the self-supervised stage, and 50 epochs with a 5-epoch warm-up from DINOv3.
Compared with the final recipe (\cref{sec:suppl_pretraining}), the direct run thus encodes a smaller volume in windows with a fusion transformer rather than the full volume in one pass, fine-tunes all encoder weights rather than LoRA adapters, and uses no report augmentation, so its recall is not comparable with that of \cref{tab:abl_recipe}.

\parag{X-ray Co-training.}
The CT + X-ray setting adds the X-ray-report pairs of MIMIC-CXR~\cite{johnson2019mimic}, ReXGradient~\cite{zhang2025rexgradient} and CheXpert Plus~\cite{chambon2024chexpert} to both stages; everything else is as in the CT setting.
In the self-supervised stage, each step takes one CT and one X-ray batch, computes the self-supervised losses of each modality with its own heads, and sums them with weights 1 and 0.25; no loss relates an X-ray to a CT volume, as the two come from different patients.
The alignment adds the X-ray SigLIP loss (batch 1{,}024, weight 0.25).
In this earlier recipe, adding X-rays does not improve retrieval on CT-RATE; the gains of \cref{sec:xray_supervision} are obtained with the final recipe (\cref{tab:xray_sharing}).

As the alignment lengths differ, this is not a single-variable ablation.
The result shows that a CT self-supervised stage is not necessary for this recipe, not that CT self-supervision is unhelpful in general.

\begin{table*}[tb]
\centering
\caption{\textbf{CT Self-Supervision from DINOv3 before Alignment}, in an earlier window-based recipe (\cref{sec:suppl_ct_ssl}). All runs start from DINOv3 lifted with PlaneCycle; SSL data: data of the self-supervised stage before the alignment (-: no self-supervised stage, as in \method); CLIP data: data of the image-report alignment. CT-RATE validation, first reconstruction of each scan without non-chest scans (1{,}552 scans), native spacing. T$\to$I / I$\to$T: Recall@K (\%). Best in \textbf{bold} within each pair of rows with the same CLIP data.}
\label{tab:ct_ssl_early}
\footnotesize
\setlength{\tabcolsep}{7pt}
\renewcommand{\arraystretch}{1.05}
\begin{tabular}{@{}ll*{4}{c}@{\hspace{\dimexpr2\tabcolsep+8pt\relax}}*{4}{c}@{}}
\toprule
 & & \multicolumn{4}{c}{T$\to$I} & \multicolumn{4}{c}{I$\to$T} \\
\cmidrule(lr){3-6}\cmidrule(lr){7-10}
SSL data & CLIP data & R@5 & R@10 & R@50 & R@100 & R@5 & R@10 & R@50 & R@100 \\
\midrule
CT & CT & 13.34 & 18.88 & 41.82 & 53.61 & 10.89 & 16.24 & 37.44 & 48.84 \\
- & CT & \textbf{25.32} & \textbf{33.18} & \textbf{59.02} & \textbf{70.62} & \textbf{22.10} & \textbf{30.54} & \textbf{55.09} & \textbf{67.07} \\
\midrule
CT + X-ray & CT + X-ray & 14.05 & 20.04 & 40.53 & 51.48 & 10.70 & 16.24 & 35.37 & 46.33 \\
- & CT + X-ray & \textbf{24.42} & \textbf{33.96} & \textbf{57.15} & \textbf{67.65} & \textbf{21.20} & \textbf{30.09} & \textbf{54.38} & \textbf{64.18} \\
\bottomrule
\end{tabular}
\end{table*}

\subsection{Full Ablation Results}
\label{sec:suppl_ablation_full}
\Cref{tab:abl_full_ctrate} adds further metrics to the ablation tables (\cref{tab:abl_recipe,tab:abl_minus,tab:xray_sharing}).
In its last block, visual LoRA, the 3-plane cycle and FN reduction each raise text-to-image R@10 on CT-RATE~\cite{hamamci2026generalist} and CancerVerse-Chest when added to the earlier Base.
The larger ViT-H+ raises CancerVerse-Chest retrieval but lowers the AUROC on all three datasets, in a single run.

\begin{table*}[tb]
\centering
\caption{\textbf{Full Results of All Ablation Runs}, including those left out of \cref{tab:abl_recipe,tab:abl_minus,tab:xray_sharing}: CT-RATE (1{,}564 validation scans; columns as in \cref{tab:main}, plus R@100), RAD-ChestCT (AUC as in \cref{tab:external}) and CancerVerse-Chest (text-to-image as in \cref{tab:external}, plus R@1 and R@100; AUC with RadBERT labels). The first row of each of the first two blocks is its reference; indented rows modify the row above. Last block: an earlier recipe (CT-RATE alone, no abnormality prompts, peak learning rate $5\times10^{-5}$) whose Base runs PlaneCycle over the full volume with report rewrites and full fine-tuning, without section sampling, dual dropout, FN reduction, visual LoRA and the 3-plane cycle (HW$\to$DW$\to$DH instead of HW$\to$DW$\to$DH$\to$HW); + ViT-H+ uses DINOv3 ViT-H+ instead of ViT-L on top of visual LoRA.}
\label{tab:abl_full_ctrate}\label{tab:abl_recipe_early}
\scriptsize
\setlength{\tabcolsep}{2pt}
\resizebox{\textwidth}{!}{%
\begin{tabular}{l*{18}{c}}
\toprule
 & \multicolumn{11}{c}{CT-RATE} & \begin{tabular}{@{}c@{}}RAD-\\ChestCT\end{tabular} & \multicolumn{6}{c}{CancerVerse-Chest} \\
\cmidrule(lr){2-12}\cmidrule(lr){13-13}\cmidrule(lr){14-19}
 & \multicolumn{5}{c}{T$\to$I} & \multicolumn{5}{c}{I$\to$T} & & & \multicolumn{5}{c}{T$\to$I} & \\
\cmidrule(lr){2-6}\cmidrule(lr){7-11}\cmidrule(lr){14-18}
Run & R@1 & R@5 & R@10 & R@50 & R@100 & R@1 & R@5 & R@10 & R@50 & R@100 & AUC & AUC & R@1 & R@5 & R@10 & R@50 & R@100 & AUC  \\
\midrule
\multicolumn{19}{l}{\textit{Training data, one source removed from \method (\cref{tab:abl_minus})}} \\
\method & 33.25 & 56.71 & 65.09 & 83.12 & 90.47 & 31.65 & 56.20 & 65.03 & 83.31 & 90.41 & 87.45 & 79.81 & 8.72 & 23.01 & 31.55 & 53.93 & 64.43 & 78.16 \\
w/o X-ray pairs (\methodct) & 29.48 & 52.81 & 62.15 & 81.97 & 89.07 & 28.01 & 51.15 & 61.38 & 81.78 & 89.83 & 87.21 & 79.47 & 7.35 & 20.41 & 26.76 & 49.18 & 60.46 & 79.50 \\
w/o INSPECT & 31.97 & 55.24 & 63.94 & 82.61 & 89.51 & 31.52 & 55.05 & 63.62 & 82.93 & 90.09 & 87.05 & 79.12 & 6.21 & 16.26 & 22.37 & 41.83 & 53.65 & 75.94 \\
w/o Merlin & 30.31 & 55.69 & 64.19 & 83.38 & 89.71 & 32.74 & 54.99 & 64.64 & 83.06 & 90.15 & 87.45 & 79.28 & 7.21 & 19.36 & 26.53 & 48.68 & 59.45 & 79.98 \\
\midrule
\multicolumn{19}{l}{\textit{Design, changes from \methodbase (\cref{tab:abl_recipe})}} \\
\methodbase & 24.55 & 48.40 & 59.14 & 81.52 & 87.66 & 24.94 & 48.21 & 58.31 & 80.69 & 88.24 & 73.03 & 65.90 & 2.74 & 8.22 & 13.47 & 32.10 & 43.29 & 66.62 \\
Random init. & 4.41 & 13.81 & 20.59 & 45.59 & 58.76 & 4.86 & 14.51 & 20.91 & 45.20 & 58.50 & 63.68 & 58.23 & 0.23 & 1.83 & 3.47 & 12.65 & 20.00 & 56.84 \\
2D slices, averaged & 23.47 & 48.27 & 58.63 & 80.88 & 88.75 & 25.06 & 47.51 & 59.21 & 80.95 & 88.75 & 69.06 & 62.77 & 2.47 & 8.22 & 12.60 & 31.10 & 41.92 & 61.96 \\
2D slices + fusion & 22.89 & 48.98 & 59.85 & 81.97 & 88.94 & 24.68 & 48.66 & 60.10 & 81.78 & 88.68 & 72.88 & 63.24 & 2.97 & 7.44 & 12.42 & 31.10 & 43.79 & 62.18 \\
2D slices in windows + fusion & 19.05 & 42.65 & 54.35 & 77.69 & 86.32 & 19.37 & 42.01 & 52.75 & 77.37 & 85.74 & 69.38 & 63.38 & 2.37 & 8.58 & 12.97 & 28.40 & 39.68 & 63.18 \\
3D windows + fusion & 21.04 & 45.01 & 55.37 & 78.39 & 87.47 & 21.23 & 43.73 & 55.12 & 78.90 & 87.08 & 69.78 & 64.40 & 2.88 & 9.00 & 13.01 & 30.59 & 40.50 & 64.78 \\
\quad Full fine-tuning & 18.03 & 40.03 & 52.05 & 76.53 & 86.13 & 17.97 & 39.77 & 51.34 & 76.41 & 85.61 & 68.41 & 64.37 & 1.87 & 7.40 & 10.96 & 27.72 & 38.81 & 65.81 \\
PC windows + fusion & 20.52 & 46.23 & 56.39 & 79.48 & 87.34 & 21.61 & 44.63 & 54.92 & 79.54 & 87.08 & 71.61 & 63.38 & 2.42 & 7.81 & 12.15 & 29.00 & 40.37 & 64.52 \\
w/o report rewrites & 22.38 & 45.52 & 55.95 & 79.03 & 87.66 & 21.16 & 45.08 & 55.56 & 78.64 & 87.21 & 68.88 & 60.50 & 1.51 & 5.94 & 9.32 & 25.84 & 37.08 & 61.95 \\
\quad w/o section dropout & 16.82 & 37.08 & 49.30 & 75.13 & 84.27 & 15.47 & 38.11 & 48.91 & 74.30 & 83.31 & 65.47 & 59.14 & 1.28 & 4.16 & 6.67 & 19.86 & 29.54 & 57.17 \\
Full fine-tuning & 21.42 & 46.29 & 57.54 & 79.99 & 89.07 & 22.57 & 45.65 & 57.80 & 80.05 & 88.68 & 72.68 & 64.98 & 1.69 & 6.62 & 10.96 & 28.77 & 40.14 & 66.68 \\
w/o FN reduction & 22.89 & 47.31 & 57.03 & 79.60 & 88.04 & 22.70 & 46.61 & 57.48 & 79.48 & 87.60 & 70.53 & 64.31 & 2.24 & 8.08 & 12.92 & 30.55 & 41.64 & 63.93 \\
+ 18 coarse prompts & 23.15 & 49.49 & 59.59 & 81.33 & 88.87 & 24.17 & 47.63 & 59.40 & 81.07 & 89.32 & 85.91 & 77.11 & 2.37 & 7.76 & 13.01 & 30.55 & 43.29 & 74.83 \\
\quad + 93 fine prompts (\methodctr) & 25.32 & 49.81 & 59.78 & 80.43 & 88.68 & 26.09 & 48.66 & 59.46 & 79.73 & 88.43 & 86.25 & 78.22 & 2.65 & 8.81 & 14.43 & 32.97 & 44.84 & 75.27 \\
\midrule
\multicolumn{19}{l}{\textit{X-ray co-training, from \methodbase (\cref{tab:xray_sharing})}} \\
Both towers shared & 29.03 & 53.39 & 63.75 & 83.12 & 89.26 & 29.60 & 53.45 & 62.92 & 82.67 & 89.83 & 70.50 & 65.69 & 4.20 & 11.74 & 17.63 & 37.53 & 47.81 & 61.66 \\
w/o shared image tower & 26.60 & 51.47 & 61.70 & 82.48 & 89.00 & 26.73 & 50.32 & 62.53 & 82.16 & 89.58 & 74.14 & 67.74 & 3.06 & 8.77 & 14.66 & 31.69 & 43.84 & 64.29 \\
w/o shared text tower & 25.19 & 49.62 & 59.21 & 79.86 & 88.36 & 24.55 & 48.40 & 57.61 & 79.92 & 88.49 & 72.88 & 67.59 & 2.60 & 10.18 & 14.52 & 34.89 & 45.98 & 65.66 \\
\midrule
\multicolumn{19}{l}{\textit{Earlier full-volume recipe, one component added at a time to its Base}} \\
Base & 18.48 & 42.01 & 53.39 & 77.75 & 87.15 & 20.14 & 42.20 & 54.41 & 77.75 & 87.15 & 71.60 & 63.97 & 2.10 & 6.71 & 10.46 & 26.85 & 38.22 & 65.89 \\
+ visual LoRA & 20.97 & 45.14 & 56.07 & 80.12 & 88.36 & 21.29 & 43.99 & 55.12 & 79.80 & 87.66 & 71.86 & 64.14 & 2.05 & 7.76 & 11.83 & 29.82 & 41.10 & 66.46 \\
\quad + ViT-H+ & 21.99 & 45.20 & 56.14 & 79.03 & 88.75 & 21.16 & 44.69 & 56.52 & 79.35 & 87.98 & 70.02 & 62.92 & 2.51 & 9.27 & 13.70 & 31.46 & 41.51 & 63.28 \\
+ 3-plane cycle & 19.63 & 43.16 & 54.60 & 78.64 & 87.02 & 19.88 & 41.82 & 52.69 & 77.94 & 86.83 & 73.15 & 65.48 & 2.05 & 6.76 & 11.00 & 26.89 & 37.44 & 65.31 \\
+ FN reduction & 20.91 & 44.44 & 56.14 & 81.20 & 88.17 & 20.59 & 44.31 & 55.18 & 81.65 & 89.19 & 72.66 & 65.88 & 2.42 & 7.85 & 11.92 & 29.22 & 40.87 & 66.72 \\
\bottomrule
\end{tabular}}
\end{table*}

\section{Analysis of Prompt Classification}
\label{sec:suppl_prompt_analysis}

\subsection{Per-Abnormality Effect of X-ray Co-training}
\label{sec:suppl_zs_per_class}
This subsection examines the per-abnormality effects of X-ray co-training (\cref{sec:xray_supervision}) on the 18 CT-RATE abnormalities and the fine-grained RATE questions (\cref{tab:zs_per_class_final,tab:rate93_per_question,tab:zs_per_class_noprompt}).
With abnormality prompts, X-ray co-training benefits most findings that look similar in both modalities and, unexpectedly, most CT-specific findings, but can hurt findings that share a name and look different across modalities.
Without these prompts, X-ray co-training lowers prompt classification for most abnormalities, especially CT-specific ones.
A linear probe on the image embeddings is unchanged by X-rays (\cref{tab:linear_probe}), so this drop likely reflects a bias in the prompt directions rather than a loss of abnormality information in the image features (\cref{sec:suppl_probe}).
With the prompts, the CT-specific group turns from a loss into a gain.

\begin{table}[tb]
\centering
\caption{\textbf{Per-Abnormality Classification} on the 1{,}564 CT-RATE scans (mean over epochs 20-30), grouped by whether the abnormality has an X-ray label and, if so, whether it looks similar on X-ray and CT, as judged radiologically (\cref{sec:suppl_zs_per_class}). X-ray: supervised by a coarse (14 CheXpert observations) or fine-grained (49 RATE questions) X-ray label; Reports: share of the 549K X-ray training reports stating the abnormality as present (\cref{sec:suppl_zs_per_class}). AUROC (\%) of \methodct; $\Delta$: AUROC change from \methodct when X-rays are added, for \method and for \method{} + tag, a variant whose X-ray prompts of lung nodule and emphysema state the modality; Ep.: epochs, of the 11 from 20 to 30, in which \method is above \methodct; shaded if $|\Delta|\geq1$.}
\label{tab:zs_per_class_final}
\footnotesize
\setlength{\tabcolsep}{1.6pt}
\resizebox{\columnwidth}{!}{%
\begin{tabular}{@{}l c c r c r c r@{}}
\toprule
 & \multicolumn{3}{c}{X-ray} & AUROC & \multicolumn{3}{c}{$\Delta$ AUROC} \\
\cmidrule(lr){2-4}\cmidrule(lr){6-8}
Abnormality & Coarse & Fine & Reports & \methodct & \method & Ep. & + tag \\
\midrule
\multicolumn{8}{@{}l}{\textit{Has an X-ray label, looks similar on X-ray (8)}} \\
Hiatal hernia & - & \cm & 0.9\% & 81.14 & \cellcolor{posgain!25}+2.10 & 11 & \cellcolor{posgain!17}+1.45 \\
Medical material & \cm & \cm & 52.2\% & 94.71 & \cellcolor{posgain!13}+1.06 & 11 & +0.83 \\
Cardiomegaly & \cm & \cm & 15.6\% & 93.22 & +0.85 & 11 & +0.59 \\
Atelectasis & \cm & \cm & 28.1\% & 81.17 & +0.39 & 10 & +0.45 \\
Lung opacity & \cm & \cm & 28.3\% & 88.18 & +0.37 & 10 & +0.34 \\
Arterial wall calc. & - & \cm & 3.0\% & 94.06 & +0.30 & 10 & +0.44 \\
Pleural effusion & \cm & \cm & 32.8\% & 97.77 & $-$0.01 & 7 & +0.02 \\
Consolidation & \cm & \cm & 11.7\% & 90.12 & $-$0.20 & 4 & +0.41 \\
\arrayrulecolor{black!30}\cmidrule(lr){1-8}\arrayrulecolor{black}
\quad Group mean & & & & & +0.61 & 11 & +0.56 \\
\midrule
\multicolumn{8}{@{}l}{\textit{Has an X-ray label, looks different on X-ray (3)}~\cite{henschke1999elcap,klein1992emphysema,padley1991hrct}} \\
Fibrotic sequela & - & \cm & 4.1\% & 75.47 & +0.15 & 5 & $-$0.05 \\
Emphysema & - & \cm & 2.6\% & 82.88 & \cellcolor{negdrop!15}$-$1.24 & 0 & $-$0.68 \\
Lung nodule & \cm & \cm & 3.2\% & 78.88 & \cellcolor{negdrop!29}$-$2.40 & 0 & $-$0.21 \\
\arrayrulecolor{black!30}\cmidrule(lr){1-8}\arrayrulecolor{black}
\quad Group mean & & & & & $-$1.16 & 0 & $-$0.31 \\
\midrule
\multicolumn{8}{@{}l}{\textit{CT-specific, no X-ray label, rarely reported (7)}} \\
Lymphadenopathy & - & - & 0.7\% & 76.28 & \cellcolor{posgain!23}+1.92 & 11 & \cellcolor{posgain!20}+1.70 \\
Bronchiectasis & - & - & 0.3\% & 83.41 & \cellcolor{posgain!12}+1.00 & 9 & +0.47 \\
Peribronchial thick. & - & - & 1.5\% & 82.41 & +0.63 & 8 & +0.50 \\
Mosaic attenuation & - & - & $<$0.1\% & 91.53 & +0.44 & 9 & +0.09 \\
Interlob. septal thick. & - & - & 0.2\% & 89.37 & +0.21 & 9 & +0.12 \\
Coronary artery calc. & - & - & $<$0.1\% & 94.22 & +0.16 & 9 & +0.33 \\
Pericardial effusion & - & - & 0.4\% & 92.02 & $-$0.29 & 4 & $-$0.76 \\
\arrayrulecolor{black!30}\cmidrule(lr){1-8}\arrayrulecolor{black}
\quad Group mean & & & & & +0.58 & 11 & +0.35 \\
\midrule
Macro (18 classes) & & & & 87.05 & +0.30 & 10 & +0.33 \\
\bottomrule
\end{tabular}}
\end{table}

\begin{table}[tbp]
\centering
\caption{\textbf{Per-Question Classification AUROC} (\%) on the RATE chest CT questions with at least ten positive scans among the 1{,}564 CT-RATE validation scans (55 of 93), for \methodct (no X-ray), \method and \method{} + modality tag; mean over epochs 20-30, grouped as in \cref{tab:zs_per_class_final}. Labels extracted from the validation reports as in \cref{sec:suppl_labels}. $\Delta$ = difference from \methodct, shaded if $|\Delta|\geq1$.}
\label{tab:rate93_per_question}
\scriptsize
\setlength{\tabcolsep}{2.5pt}
\renewcommand{\arraystretch}{0.93}
\begin{tabular}{l c rr rr}
\toprule
 & ULTRA- & \multicolumn{2}{c}{\method} & \multicolumn{2}{c}{\method} \\
Question & CT & & & \multicolumn{2}{c}{+ modality tag} \\
\cmidrule(lr){3-4}\cmidrule(lr){5-6}
 & & & $\Delta$ & & $\Delta$ \\
\midrule
\multicolumn{6}{l}{\textit{Has an X-ray label, looks similar on X-ray (17)}} \\
Spine fracture & 73.99 & 78.00 & \cellcolor{posgain!45}+4.01 & 76.97 & \cellcolor{posgain!36}+2.97 \\
Rib / clavicle fracture & 86.39 & 88.90 & \cellcolor{posgain!30}+2.52 & 87.50 & \cellcolor{posgain!13}+1.11 \\
Hiatal hernia & 81.48 & 83.65 & \cellcolor{posgain!26}+2.16 & 82.89 & \cellcolor{posgain!17}+1.41 \\
Lung calcification & 74.03 & 75.82 & \cellcolor{posgain!21}+1.79 & 76.22 & \cellcolor{posgain!26}+2.18 \\
Lung mass & 87.31 & 88.97 & \cellcolor{posgain!20}+1.66 & 88.96 & \cellcolor{posgain!20}+1.64 \\
Cardiomegaly & 93.39 & 94.28 & +0.89 & 94.04 & +0.65 \\
Sternotomy & 98.39 & 99.00 & +0.62 & 99.12 & +0.74 \\
Pleural plaques & 94.28 & 94.74 & +0.45 & 94.57 & +0.28 \\
Atelectasis & 82.39 & 82.80 & +0.41 & 82.73 & +0.34 \\
Central venous catheter & 98.76 & 99.12 & +0.36 & 99.21 & +0.45 \\
Pulmonary edema & 96.87 & 97.22 & +0.36 & 97.15 & +0.28 \\
Pacemaker / defibrillator & 99.58 & 99.89 & +0.31 & 99.88 & +0.30 \\
Aortic atherosclerosis & 93.37 & 93.67 & +0.30 & 93.89 & +0.53 \\
Consolidation & 93.28 & 93.26 & $-$0.03 & 93.14 & $-$0.15 \\
Pleural effusion & 98.69 & 98.53 & $-$0.16 & 98.59 & $-$0.10 \\
Cavitation & 88.62 & 88.10 & $-$0.53 & 88.06 & $-$0.56 \\
Pleural thickening & 87.15 & 86.38 & $-$0.76 & 86.69 & $-$0.45 \\
\arrayrulecolor{black!30}\cmidrule(lr){1-6}\arrayrulecolor{black}
\quad Group mean & & & +0.84 & & +0.68 \\
\midrule
\multicolumn{6}{l}{\textit{Has an X-ray label, looks different on X-ray (5)}} \\
Solid nodule & 75.23 & 75.09 & $-$0.15 & 75.29 & +0.05 \\
Ground-glass nodule & 76.59 & 76.44 & $-$0.15 & 76.81 & +0.22 \\
Centrilobular emphysema & 91.23 & 90.56 & $-$0.67 & 90.90 & $-$0.33 \\
Reticulation & 71.36 & 70.42 & $-$0.94 & 70.32 & \cellcolor{negdrop!13}$-$1.05 \\
Paraseptal emphysema & 93.95 & 92.68 & \cellcolor{negdrop!15}$-$1.27 & 93.52 & $-$0.43 \\
\arrayrulecolor{black!30}\cmidrule(lr){1-6}\arrayrulecolor{black}
\quad Group mean & & & $-$0.64 & & $-$0.31 \\
\midrule
\multicolumn{6}{l}{\textit{CT-specific, no X-ray label (33)}} \\
Axillary nodes & 91.12 & 96.73 & \cellcolor{posgain!45}+5.61 & 95.92 & \cellcolor{posgain!45}+4.80 \\
Mediastinal mass & 77.05 & 81.08 & \cellcolor{posgain!45}+4.03 & 82.58 & \cellcolor{posgain!45}+5.53 \\
Aortic aneurysm & 80.08 & 83.70 & \cellcolor{posgain!43}+3.62 & 82.35 & \cellcolor{posgain!27}+2.27 \\
Coronary stent & 92.65 & 94.72 & \cellcolor{posgain!25}+2.07 & 94.35 & \cellcolor{posgain!20}+1.70 \\
Osteosclerotic lesion & 79.95 & 81.52 & \cellcolor{posgain!19}+1.57 & 82.65 & \cellcolor{posgain!32}+2.70 \\
Valve calcification & 84.45 & 85.81 & \cellcolor{posgain!16}+1.36 & 84.43 & $-$0.02 \\
Coronary bypass graft & 96.90 & 97.89 & +0.99 & 97.91 & \cellcolor{posgain!12}+1.01 \\
Bulla / bleb & 90.01 & 90.85 & +0.84 & 91.45 & \cellcolor{posgain!17}+1.44 \\
Bronchiectasis & 83.40 & 84.21 & +0.81 & 83.62 & +0.23 \\
Mucous plugging & 89.78 & 90.54 & +0.76 & 90.41 & +0.63 \\
Tree-in-bud & 92.12 & 92.85 & +0.73 & 92.94 & +0.82 \\
Ground-glass opacity & 88.59 & 89.27 & +0.68 & 89.17 & +0.58 \\
Peribronchial thick. & 82.25 & 82.87 & +0.62 & 82.47 & +0.22 \\
Mediastinal / hilar nodes & 90.24 & 90.82 & +0.58 & 90.72 & +0.49 \\
Liver mass & 90.12 & 90.66 & +0.54 & 90.33 & +0.21 \\
Pulmonary hypertension & 91.62 & 92.13 & +0.51 & 92.14 & +0.52 \\
Coronary atherosclerosis & 94.18 & 94.52 & +0.34 & 94.67 & +0.49 \\
Crazy paving & 87.34 & 87.65 & +0.31 & 87.72 & +0.38 \\
Valve replacement & 97.81 & 98.10 & +0.29 & 98.08 & +0.27 \\
Mosaic attenuation & 91.55 & 91.81 & +0.26 & 91.45 & $-$0.10 \\
Fatty liver & 89.69 & 89.93 & +0.24 & 90.33 & +0.64 \\
Thyroid nodule & 73.92 & 74.13 & +0.21 & 72.44 & \cellcolor{negdrop!18}$-$1.47 \\
COVID-19 & 93.44 & 93.64 & +0.20 & 93.63 & +0.19 \\
Pericardial effusion & 91.18 & 91.19 & +0.01 & 90.66 & $-$0.52 \\
Osteopenia & 84.77 & 84.73 & $-$0.03 & 84.31 & $-$0.46 \\
Splenomegaly & 90.81 & 90.76 & $-$0.05 & 90.56 & $-$0.25 \\
Interlob. septal thick. & 90.60 & 90.33 & $-$0.27 & 90.16 & $-$0.44 \\
Carotid atherosclerosis & 90.85 & 90.14 & $-$0.70 & 90.12 & $-$0.73 \\
Coronary soft plaque & 79.41 & 78.62 & $-$0.79 & 78.04 & \cellcolor{negdrop!16}$-$1.37 \\
Goiter & 85.27 & 84.24 & \cellcolor{negdrop!12}$-$1.03 & 83.31 & \cellcolor{negdrop!24}$-$1.96 \\
Breast mass & 78.68 & 77.49 & \cellcolor{negdrop!14}$-$1.19 & 77.97 & $-$0.72 \\
Liver cyst & 89.32 & 88.08 & \cellcolor{negdrop!15}$-$1.24 & 87.56 & \cellcolor{negdrop!21}$-$1.76 \\
Osteolytic lesion & 95.03 & 92.85 & \cellcolor{negdrop!26}$-$2.18 & 93.11 & \cellcolor{negdrop!23}$-$1.92 \\
\arrayrulecolor{black!30}\cmidrule(lr){1-6}\arrayrulecolor{black}
\quad Group mean & & & +0.60 & & +0.41 \\
\midrule
Macro (55 questions) & 88.01 & 88.57 & +0.56 & 88.44 & +0.43 \\
\bottomrule
\end{tabular}
\end{table}

\begin{table}[tb]
\centering
\caption{\textbf{Per-Abnormality Classification without Abnormality Prompts.} As \cref{tab:zs_per_class_final}, for \methodbase (\methodctr without abnormality prompts) and \methodbase with X-ray co-training (both towers shared, \cref{tab:xray_sharing}). The CT data are CT-RATE only. Without abnormality prompts, X-ray co-training lowers the macro AUROC by 2.51 points, most for the CT-specific abnormalities; with the prompts, it raises the macro AUROC by 0.30 (\cref{tab:zs_per_class_final}). \Cref{sec:suppl_probe} analyzes the drop.}
\label{tab:zs_per_class_noprompt}
\footnotesize
\setlength{\tabcolsep}{3.5pt}
\begin{tabular}{l rrrc}
\toprule
Abnormality & \methodbase & +\,X-ray & $\Delta$ & Higher \\
\midrule
\multicolumn{5}{l}{\textit{Has an X-ray label, looks similar on X-ray (8)}} \\
Medical material & 63.74 & 70.08 & \cellcolor{posgain!45}+6.33 & 11/11 \\
Lung opacity & 76.93 & 79.99 & \cellcolor{posgain!37}+3.06 & 11/11 \\
Hiatal hernia & 53.01 & 55.53 & \cellcolor{posgain!30}+2.52 & 8/11 \\
Pleural effusion & 93.05 & 93.82 & +0.77 & 7/11 \\
Cardiomegaly & 83.88 & 81.87 & \cellcolor{negdrop!24}$-$2.01 & 1/11 \\
Consolidation & 80.89 & 76.99 & \cellcolor{negdrop!45}$-$3.90 & 0/11 \\
Atelectasis & 71.26 & 66.01 & \cellcolor{negdrop!45}$-$5.25 & 0/11 \\
Arterial wall calc. & 84.19 & 77.60 & \cellcolor{negdrop!45}$-$6.60 & 0/11 \\
\arrayrulecolor{black!30}\cmidrule(lr){1-5}\arrayrulecolor{black}
\quad Group mean & & & $-$0.63 & 2/11 \\
\midrule
\multicolumn{5}{l}{\textit{Has an X-ray label, looks different on X-ray (3)}} \\
Fibrotic sequela & 58.52 & 59.42 & +0.90 & 8/11 \\
Emphysema & 71.25 & 71.18 & $-$0.07 & 5/11 \\
Lung nodule & 65.50 & 64.68 & $-$0.82 & 4/11 \\
\arrayrulecolor{black!30}\cmidrule(lr){1-5}\arrayrulecolor{black}
\quad Group mean & & & +0.00 & 5/11 \\
\midrule
\multicolumn{5}{l}{\textit{CT-specific, no X-ray label, rarely reported (7)}} \\
Pericardial effusion & 79.10 & 80.06 & +0.96 & 8/11 \\
Coronary artery calc. & 84.43 & 81.07 & \cellcolor{negdrop!40}$-$3.36 & 0/11 \\
Bronchiectasis & 71.14 & 67.42 & \cellcolor{negdrop!45}$-$3.72 & 0/11 \\
Mosaic attenuation & 73.51 & 69.25 & \cellcolor{negdrop!45}$-$4.26 & 0/11 \\
Lymphadenopathy & 69.77 & 64.82 & \cellcolor{negdrop!45}$-$4.95 & 0/11 \\
Peribronchial thick. & 71.65 & 65.50 & \cellcolor{negdrop!45}$-$6.15 & 0/11 \\
Interlob. septal thick. & 71.30 & 52.67 & \cellcolor{negdrop!45}$-$18.64 & 0/11 \\
\arrayrulecolor{black!30}\cmidrule(lr){1-5}\arrayrulecolor{black}
\quad Group mean & & & $-$5.73 & 0/11 \\
\midrule
Macro (18 classes) & 73.51 & 71.00 & $-$2.51 & 0/11 \\
\bottomrule
\end{tabular}
\end{table}

\paragraph{Overview of the Analysis.}
We group the 18 abnormalities by whether they have an X-ray label and, if so, whether they look similar on X-ray and CT (\cref{tab:zs_per_class_final}).
The CT abnormality prompts already lift the macro AUROC above 87.
On average, X-rays still raise the abnormalities that have an X-ray label and look similar on X-ray and CT (+0.61) and, unexpectedly, the CT-specific group (+0.58).
The abnormalities that share a name with an X-ray label but look different on X-ray and CT drop on average ($-$1.16) and offset these gains.
We hypothesize that the drop comes from the prompts: the CT and X-ray prompts name the same finding without stating the modality, so the X-ray images may pull the shared prompt direction towards the X-ray appearance.
Tagging the X-ray prompts of the two abnormalities that drop most, lung nodule and emphysema, with their modality shrinks the drop of the group from $-$1.16 to $-$0.31, but the other two groups then gain slightly less, so we keep the tag out of the final recipe; the fine-grained RATE questions show the same pattern (\cref{tab:rate93_per_question}).
A term shared by CT and X-ray but looking different in the two thus needs particular care.

\parag{Grouping of the Abnormalities.}
We group the 18 CT-RATE abnormalities by whether they have a corresponding X-ray supervision label and, if so, whether their appearance is similar on CT and X-ray (\cref{tab:zs_per_class_final}).
Seven have no corresponding X-ray label and are stated as present in at most 1.5\% of the X-ray training reports; we refer to these as CT-specific.
Of the remaining eleven, eight have similar appearances across modalities and three have different appearances.
Correspondence is based on the finding rather than identical terminology: for example, medical material corresponds to support devices on X-ray.
The three with different appearances are lung nodule, emphysema and fibrotic sequela.
Small lung nodules are often invisible on X-ray~\cite{henschke1999elcap}; emphysema shows as hyperinflation on X-ray but as low-attenuation regions on CT~\cite{klein1992emphysema}; and fibrotic sequela refers to focal scarring in the CT label but diffuse fibrosis in the X-ray question~\cite{padley1991hrct}.

\parag{Computing the Share of X-ray Reports.}
The Reports column of \cref{tab:zs_per_class_final} gives the fraction of X-ray training reports that state each CT abnormality as present, which shows how often X-ray reports describe it.
The analysis uses the reports of the 549{,}278 studies in the official training splits of MIMIC-CXR~\cite{johnson2019mimic}, CheXpert Plus~\cite{chambon2024chexpert} and ReXGradient~\cite{zhang2025rexgradient}, before the image filtering of \cref{sec:suppl_datasets} that leaves 548{,}740 studies (\cref{tab:training_datasets}).
For each report, we combine Findings and Impression and split the text into sentences.
Abnormalities are identified using case-insensitive keywords and their variants, such as \textit{nodule}, \textit{nodules} and \textit{nodular} for lung nodule.
A matching sentence is counted as positive unless a negation cue, such as \textit{no}, \textit{without} or \textit{resolved}, precedes the keyword in the same sentence.
Each report is counted once per abnormality if at least one sentence is positive.
This heuristic does not distinguish uncertain findings or capture every phrasing, but it provides an approximate measure of how rarely X-ray reports describe the CT abnormalities.

Report frequency alone does not explain the classification drops.
Despite similarly low frequencies in X-ray reports (0.9-3.2\%), hiatal hernia and arterial wall calcification improve with X-ray co-training, whereas emphysema and lung nodule decline (\cref{tab:zs_per_class_final}).

\parag{A Modality Tag on the X-ray Prompts.}
We hypothesize that modality-agnostic prompts contribute to the classification drops.
CT and X-ray share the text encoder, but their prompts name findings without specifying the modality.
For findings that look different across modalities, the larger X-ray training set may shift the shared prompt embeddings towards the X-ray appearance.
To test this, we add ``Chest radiograph:'' to the X-ray prompts for lung nodule and emphysema, leaving all other prompts unchanged (\method{} + modality tag, \cref{tab:zs_per_class_final}).
The mean drop in the different-appearance group shrinks from $-$1.16 to $-$0.31, consistent with this explanation.
However, the other two groups gain slightly less and the macro AUROC remains similar, so the modality tag is an exploratory test rather than part of the final recipe.

\parag{Fine-Grained RATE Questions.}
The fine-grained RATE questions show the same group-level pattern (\cref{tab:rate93_per_question}): X-ray co-training improves most questions in the similar-appearance group (13 of 17) and the CT-specific group (24 of 33), but lowers all five in the different-appearance group.
The analysis includes the 55 of the 93 questions with at least ten positive validation scans (\cref{sec:suppl_labels}).
Adding the modality tag turns the small declines in the two nodule questions into gains and reduces the declines in both emphysema questions.
Reticulation, a net-like interstitial pattern, remains largely unchanged because its X-ray prompt was not tagged.
As in the 18-class analysis, the other groups gain slightly less with the tag, leaving the macro AUROC similar.

\parag{Without Abnormality Prompts.}
Without abnormality prompts, X-ray co-training lowers the macro AUROC by 2.51 points, with the largest decline in CT-specific abnormalities (\cref{tab:zs_per_class_noprompt}).
Abnormality supervision turns this group's decline into a gain (\cref{tab:zs_per_class_final}).
In the variants trained on CT-RATE alone, linear-probe performance remains nearly unchanged with X-ray co-training, both with and without prompts (\cref{tab:linear_probe}).
This is consistent with a bias in the prompt directions rather than a loss of abnormality information in the image embeddings (\cref{sec:suppl_probe}).

\subsection{Decline of the Prompt AUROC over Training}
\label{sec:suppl_probe}
\begin{figure*}[tb]
\centering
\includegraphics[width=1\textwidth]{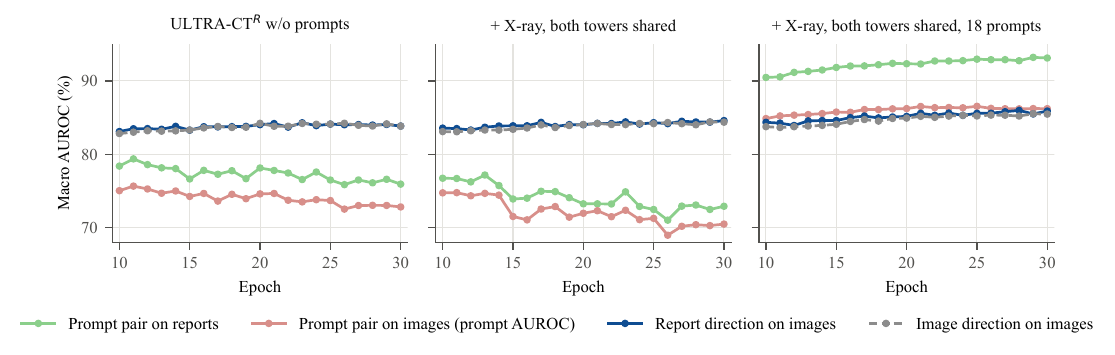}
\caption{\textbf{AUROC along Four Directions over Training.} Macro AUROC over 18 abnormalities on 1{,}564 CT-RATE validation scans after every training epoch, scoring each abnormality along four directions: the prompt pair (positive minus negative prompt embedding) applied to the reports or to the images, and the report or image direction (mean embedding of positive minus negative scans) applied to the images. Left: the reference of \cref{tab:abl_recipe} (\methodctr without abnormality prompts); middle: the same with X-ray co-training, both towers shared; right: the same with the 18 abnormality prompts. Epochs 10-30.}
\label{fig:auroc_drop_epochs}
\end{figure*}

\begin{figure*}[tb]
\centering
\includegraphics[width=.9\textwidth]{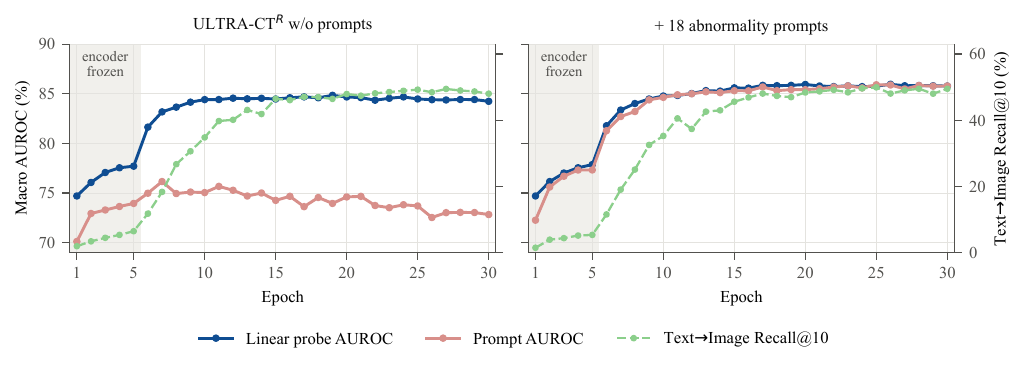}
\caption{\textbf{Linear Probe and Prompt-Based Macro AUROC} over 18 abnormalities (1{,}564 scans, left axis) and Text$\to$Image R@10 (3{,}039 reconstructions, right axis) after every training epoch. Left: \methodbase (\cref{tab:abl_recipe}); right: the same with the 18 abnormality prompts. Shaded: epochs in which the visual encoder is frozen.}
\label{fig:linear_probe_epochs}
\end{figure*}

\begin{table}[tb]
\centering
\caption{\textbf{Prompt-Based Classification versus a Linear Probe} (Prompt, LP) on the image embedding for the 18 CT-RATE abnormalities: macro AUROC (\%) on 1{,}564 validation scans, mean over epochs 10-30. \methodbase: \methodctr without abnormality prompts (\cref{tab:abl_recipe}). With abnormality prompts: the first two rows add the 18 coarse prompts to the matching rows above, everything else unchanged.}
\label{tab:linear_probe}
\footnotesize
\setlength{\tabcolsep}{5pt}
\begin{tabular}{@{}lccc@{}}
\toprule
Run & Prompt & LP & LP $-$ Prompt \\
\midrule
\methodbase            & 74.07 & 84.52 & 10.45 \\
\midrule
\multicolumn{4}{@{}l}{\textit{X-ray co-training, towers shared}} \\
Both towers shared & 72.07 & 84.56 & 12.49 \\
w/o shared image tower & 74.01 & 84.47 & 10.46 \\
w/o shared text tower & 73.96 & 84.68 & 10.72 \\
\midrule
\multicolumn{4}{@{}l}{\textit{With abnormality prompts}} \\
CT only               & 85.46 & 85.61 & 0.15 \\
CT + X-ray, both shared & 85.99 & 85.96 & $-$0.03 \\
\method               & \textbf{87.07} & \textbf{86.61} & $-$0.47 \\
\bottomrule
\end{tabular}
\end{table}

Without abnormality prompts, the prompt-based classification AUROC falls during training and falls further when X-ray co-training shares both towers, while retrieval improves throughout (\cref{tab:linear_probe,fig:auroc_drop_epochs}).
The prompt AUROC scores each image embedding by its projection onto the difference of the positive and negative prompt embeddings of an abnormality, so a drop can have three causes: the image embedding loses the finding; images and reports stop agreeing on it; or the prompt sentences stop agreeing with how the reports express it.
We test them in this order on the 1{,}564 CT-RATE~\cite{hamamci2026generalist} validation scans, using the image embedding used for retrieval.
The results point to the third cause: the image embedding keeps the findings and stays aligned with the reports, but the prompt sentences drift away from how the reports express the findings, a drift that the prompt loss prevents.

\parag{Abnormality Information in Image Embeddings.}
The image embedding keeps the findings: a linear probe on it stays stable while the prompt AUROC drops.
For each abnormality we fit an $\ell_2$-regularized logistic regression on the image embedding with 5-fold cross-validation grouped by patient; the regularization strength is chosen by an inner patient-grouped cross-validation, and the AUROC is computed on the pooled out-of-fold predictions.
Each fold trains on about 1{,}250 scans, so the probe compares our runs with each other but not with probes trained on the CT-RATE~\cite{hamamci2026generalist} training split.
Without abnormality prompts the mean probe AUROC over epochs 10-30 lies between 84.5 and 84.7 for all four runs, while the prompt AUROC lies between 72.1 and 74.1, more than 10 points lower (\cref{tab:linear_probe}).
Sharing both towers with X-ray lowers the prompt AUROC by 2.00 relative to CT only but leaves the probe unchanged ($+0.04$ over epochs 10-30).
The information on the findings is thus still in the image embedding; what has become worse is the prompt score that reads it out.

\parag{Prompt-Report Misalignment.}
To find where the drop arises, we use the reports of the same scans and ask two questions (\cref{fig:auroc_drop_epochs}).
First, do the prompts still separate the reports themselves?
We score each report embedding along the prompt direction, the positive minus the negative prompt embedding of an abnormality, as for the images (\textit{prompt pair on reports}).
Without abnormality prompts, this AUROC falls over training by as much as the prompt AUROC on the images (78.4 at epoch 10 and 75.9 at epoch 30 for CT only), so the drop is not specific to the images.

Second, does a direction built from the reports still separate the images?
The report direction is the mean report embedding of the positive minus that of the negative scans; the image direction is its counterpart on the image embeddings.
Images scored along the report direction are separated as well as along the image direction, and this score rises slightly over training and is unaffected by X-ray.
The images and the reports thus still agree; the drop arises between the prompt sentences and the reports.

\parag{Effect of Abnormality Supervision.}
Runs trained with the prompt loss, which supervises the same 18 labels on the training split, keep the prompts aligned with the reports: the prompt pair on the reports is above 90 and keeps rising (\cref{fig:auroc_drop_epochs}, right), and the prompt AUROC reaches the probe level (\cref{tab:linear_probe}).

\parag{Classification Is Learned before Retrieval.}
\Cref{fig:linear_probe_epochs} follows the probe, the prompt AUROC and retrieval at every epoch, without and with the 18 abnormality prompts and everything else unchanged.
In both runs the probe reaches 84.2-84.5 at epoch 9, four epochs after the visual encoder starts training, and then changes by about one point, whereas R@10 still rises by 13-15 points until epochs 20-25.
Without the prompt loss, the prompt AUROC stays 7-12 points below the probe; with it, the prompt AUROC tracks the probe within one point from epoch 6.
Classifying the 18 abnormalities is thus learned early; retrieval, which must tell individual scans apart, needs the remaining training.

\parag{Scope and Limitations.}
All numbers are on the 512-dimensional image embedding.
These directions are computed on the same scans they score (one direction per abnormality), so they are not an independent evaluation, and co-occurring findings affect the prompt pair, these directions and the probe alike.
With both encoders shared, the prompt AUROC steps down at epoch 15 (74.4 to 71.5) within one uninterrupted training job, without a change of schedule; we cannot separate this step from run-to-run variation.

\makeatletter
\@whilenum\value{page}<\getpagerefnumber{fig:auroc_drop_epochs}\relax\do{\null\newpage}
\makeatother
\section{Ethics Statement}
\label{sec:suppl_ethics}
All public datasets used for training (CT-RATE~\cite{hamamci2026generalist}, INSPECT~\cite{huang2023inspect}, Merlin~\cite{blankemeier2026merlin}, MIMIC-CXR~\cite{johnson2019mimic}, CheXpert Plus~\cite{chambon2024chexpert} and ReXGradient~\cite{zhang2025rexgradient}) and for evaluation (RAD-ChestCT~\cite{draelos2021machine} and CancerVerse~\cite{li2026cancerverse}) are de-identified and used under their licenses and data use agreements.
The two private test sets, RefCT~\cite{ging2026learning} and \ucsf{} in-house, were evaluated at the institutions that hold them, with our code and weights; no data were transferred for this study.
Their use was approved by the institutional review boards of the respective institutions, with the requirement for informed consent waived for this retrospective study.

\FloatBarrier
\section*{References}
{
    \small
    \renewcommand{\bibsection}{}
    \makeatletter\let\BR@starttoc\relax\makeatother
    \renewcommand*{\backref}[1]{}\renewcommand*{\backrefalt}[4]{}
    \putbib[hintbib/string,hintbib/reference]
}
\end{bibunit}

\fi %

\end{document}